\documentclass{biometrika}

\usepackage{amsmath}

\usepackage{subfig}
\usepackage{bm}
\RequirePackage[colorlinks,linkcolor=blue,citecolor=blue,urlcolor=blue]{hyperref}
\usepackage{comment}
\usepackage{newtxtext}
\usepackage[subscriptcorrection]{newtxmath}
\usepackage[dvipsnames]{xcolor}

\definecolor{revpurple}{RGB}{110,40,160}

\graphicspath{{./art/}}

\usepackage[plain,noend]{algorithm2e}

\makeatletter
\renewcommand{\algocf@captiontext}[2]{#1\algocf@typo. \AlCapFnt{}#2} 
\def\@algocf@capt@plain{top}
\renewcommand{\algocf@makecaption}[2]{%
  \addtolength{\hsize}{\algomargin}%
  \sbox\@tempboxa{\algocf@captiontext{#1}{#2}}%
  \ifdim\wd\@tempboxa >\hsize
    \hskip .5\algomargin%
    \parbox[t]{\hsize}{\algocf@captiontext{#1}{#2}}
  \else%
    \global\@minipagefalse%
    \hbox to\hsize{\box\@tempboxa}
  \fi%
  \addtolength{\hsize}{-\algomargin}%
}
\makeatother

\def\T{{ \mathrm{\scriptscriptstyle T} }}

\begin{document}

\jname{Biometrika}
\jyear{2026}
\jvol{xx}
\jnum{x}
\cyear{2026}


\markboth{Huang et~al.}{Adaptive banding and tapering estimation}

\title{Adaptive banding and tapering estimation for high-dimensional covariance matrices under operator norm}

\author{Hsueh-Han Huang}
\affil{Institute of Statistical Science, Academia Sinica,\\ Taipei 11529, Taiwan
\email{link4917@stat.sinica.edu.tw}}

\author{Ching-Kang Ing}
\affil{Institute of Statistics and Data Science, National Tsing Hua University,\\ Hsinchu 30013, Taiwan \email{cking@stat.nthu.edu.tw}}

\author{\and Ruey S. Tsay}
\affil{Booth School of Business, University of Chicago,\\ Chicago, IL 60637, USA \\ and Institute of Statistics and Data Science, \\ National Tsing Hua University, Hsinchu 30013, Taiwan 
\email{ruey.tsay@chicagobooth.edu}}

\maketitle

\begin{abstract}
Banding and tapering are widely used to estimate high-dimensional covariance matrices with bandable structures. However, selecting their bandwidths from the data while retaining minimax optimality under the operator norm is challenging. 
For general bandable covariance matrices,
we develop a two-index information criterion for bandwidth selection and
show that the resulting banding and tapering estimators adaptively attain the minimax rate.
For Toeplitz covariance matrices, we adapt
the criterion to the distinct
bias--variance
structure induced by the Toeplitz constraint
and obtain adaptive minimax rates for estimating both the covariance matrix and its inverse, even from a single realization.
In both settings, our results
hold under conditions that allow short-range temporal dependence across observations.
We use simulations to compare the proposed methods with competing approaches and two applications to illustrate their use in forecasting temperature anomalies and sea surface temperatures.
\end{abstract}

\begin{keywords}
Adaptive estimation; Banding; Bandable matrix; Information criterion; Tapering; Temporal dependence; Toeplitz matrix.
\end{keywords}

\section{Introduction}\label{sec:1}
Consider observations $\{\mathbf{x}_1,\ldots,\mathbf{x}_n\}$, where each $\mathbf{x}_t$ is a
$p$-dimensional random vector with a common mean $\bm{\mu}$ and a common covariance matrix
$\bm{\Sigma}=(\sigma_{ij})_{p\times p}$. A central problem in multivariate analysis is the estimation of the unknown $\bm{\Sigma}$, as it underpins various statistical procedures including principal component analysis, linear discriminant analysis, and regression. 
In high-dimensional settings where the dimension $p$ is comparable to or exceeds the sample size $n$, the classical sample covariance matrix,
\begin{equation}\label{nmle}
\hat{\bm{\Sigma}}=(\hat{\sigma}_{ij})_{p\times p}=\frac{1}{n}\sum_{t=1}^{n}(\mathbf{x}_t-\bar{\mathbf{x}})(\mathbf{x}_t-\bar{\mathbf{x}})^\T, \quad \bar{\mathbf{x}} = \frac{1}{n}\sum_{t=1}^{n}\mathbf{x}_t,
\end{equation}
need not be consistent
under the operator norm (cf. \cite{Bai1993}; \cite{Johnstone2001}). To circumvent this challenge, modern literature often imposes structural constraints on $\bm{\Sigma}$, enabling consistent estimation through various regularization techniques.
The structures considered include bandable matrices
(\cite{Bickel2008}; \cite{Cai2010}; \cite{TonyCai2012}; \cite{Yi2013}; \cite{Qiu2015}; \cite{Bien2016}; \cite{Li2016}), banded matrices (\cite{Zhu2025}), and Toeplitz structures (\cite{Wu2009}; \cite{Xiao2012}; \cite{Cai2013}; \cite{Yang2021}; \cite{Klockmann2024}).
Other examples include
sparse matrices without a natural ordering (\cite{Karoui08}; \cite{Bickel2008a}; \cite{Rothman2009}; \cite{Cai2011}; \cite{Lam2009}; \cite{Cai2012}; \cite{Qiu2019}; \cite{Shu2019}), sparse matrices associated with graphs (\cite{Bien2019}), and spiked covariance models (\cite{Berthet2013}; \cite{Cai2015}; \cite{Donoho2018}). Comprehensive overviews are provided in \citet{TonyCai2016} and \citet{Lam2020}.

In this article, we focus on bandable covariance matrices, which arise naturally when the variables have a meaningful ordering, as in time series and spatial applications.
Consider the following variant of the bandable class introduced by
\cite{Bickel2008},
\begin{equation}\label{bandable}
\begin{split}
     \mathcal{F}_{\alpha}=\mathcal{F}_{\alpha}(M_0,M_1)= & \{\bm{\Sigma}:\bm{\Sigma}\succ0,\ \max\limits_{i}\sum_{j}\{|\sigma_{ij}|:|i-j|>k\}\leq M_1k^{-\alpha} \\
     & \mathrm{for\ all\ }k\ge 1,\mathrm{\ and\ }\lambda_{\max}(\bm{\Sigma})\leq M_0\},
\end{split}
\end{equation}
where $\bm{\Sigma} \succ 0$ 
denotes positive definiteness,
$\lambda_{\max}(\bm{\Sigma})$ is the maximum eigenvalue of 
$\bm{\Sigma}$, and
$\alpha > 0$, $M_0 > 0$, and $M_1 > 0$ are unknown constants. 
Two principal regularization methods for
estimating $\bm{\Sigma}\in \mathcal{F}_{\alpha}$ are the banding estimator of \cite{Bickel2008},
\begin{equation}\label{banding}
B_{k}(\hat{\bm{\Sigma}})=(\hat{\sigma}_{ij}\mathbf{1}(|i-j|\leq k))_{p\times p},
\end{equation}
and the tapering estimator of \cite{Cai2010},
\begin{equation}\label{tapering}
T_{k}(\hat{\bm{\Sigma}})=(w^{(k)}_{ij}\hat{\sigma}_{ij})_{p\times p},
\end{equation}
where
\begin{equation}\label{tapering.weight}
w^{(k)}_{ij}=
\begin{cases}
    1, & \mbox{if } |i-j|\leq k/2, \\
    2(1-\frac{|i-j|}{k}), & \mbox{if } k/2<|i-j|\leq k, \\
    0, & \mbox{otherwise}.
\end{cases}
\end{equation}
Both estimators exploit the off-diagonal decay in
$\mathcal{F}_\alpha$
through simple banded structures and have been widely used in applications; see, for example,
\citet{Bickel2011}, \citet{Furrer2006}, \citet{Kaufman2008}, \citet{Li2017}, and \citet{Wang2014}.

A fundamental challenge for these estimators is adaptively selecting the bandwidth parameter $k$.
In particular, \cite{Cai2010} and \cite{Xiao2014} established
that choosing $k$ of order $n^{1/(2\alpha+1)}$ achieves the
minimax-optimal convergence rate under the operator norm for
the tapering and banding estimators, respectively. However,
this oracle choice of $k$ depends on the unknown smoothness
parameter $\alpha$.
To select $k$ in a data-driven manner, \cite{Bickel2008} proposed a resampling scheme,
while \cite{Xiao2014} introduced an information criterion based on Frobenius-norm risk approximations. 
Neither paper establishes that the resulting estimator adaptively attains the minimax rate under the operator norm.
Recently, \citet{SunChenQiu2026} developed a Goldenshluger--Lepski procedure for multi-bandable tensor covariance matrices under independent observations, which yields adaptive results for banding and tapering in the vector case. 
Their guarantee takes the form of an oracle inequality over a restricted set of candidate bandwidths, which does not establish minimax optimality for all combinations of \(\alpha>0\) and dimensional growth satisfying \(\log p=o(n)\); see $\S$\,\ref{sec:2} for a detailed comparison.

The first contribution of this article is the development of a two-index information criterion for adaptive bandwidth selection in banding and tapering estimators. 
Motivated by an oracle information criterion, the proposed criterion uses pairwise comparisons to select a bandwidth. 
Let $\hat{\bm{\Sigma}}_{\hat{k}_n}$ denote the banding or tapering estimator with the bandwidth $\hat{k}_n$ selected via the proposed criterion.
Under the assumptions of Theorem~\ref{th.B}, we show that
\begin{equation}\label{t.B.1}
\sup\limits_{\bm{\Sigma}\in\mathcal{F}_{\alpha}(M_0,M_1)}E\lVert\hat{\bm{\Sigma}}_{\hat{k}_n}-\bm{\Sigma}\rVert^2=O\left(\min\left\{n^{-2\alpha/(2\alpha+1)}+\frac{\log p}{n},\ \frac{p}{n}\right\}\right),
\end{equation}
where $p\to\infty$ and $\log p/n=o(1)$ as $n\to\infty$.
Thus, both estimators attain the minimax-optimal rate over
\(\mathcal F_\alpha\) established by \cite{Cai2010}, without
requiring knowledge of \(\alpha\). To our knowledge, this is
the first such guarantee for classical banding and tapering
estimators covering every fixed \(\alpha>0\) with
\(\log p=o(n)\).
Although the minimax rate depends on the dimension \(p\), the
complexity penalty in the proposed criterion does not explicitly
involve \(p\). This feature distinguishes our criterion from the
related two-index rule proposed by \cite{Liu2020} for precision
matrices with bandable Cholesky factors. Their rule, motivated by
Lepski's method for adaptive estimation \citep{Lepskii1991},
includes a \((\log p)/n\) term in the threshold for the squared
discrepancy between estimators. We compare the two rules in
$\S$\,\ref{sec:2}.

The second contribution concerns adaptive estimation of Toeplitz covariance matrices. For banding and tapering estimators under Toeplitz structure, the optimal bandwidths established by
\citet{Cai2013}
likewise depend on an unknown covariance decay rate.
\citet{Wu2009} proposed a cross-validation procedure for the single-realization case $n=1$, but its adaptive optimality remains theoretically unresolved. We adapt the two-index criterion to this setting and establish adaptive minimax optimality under the operator norm for Toeplitz covariance matrices and their inverses. The results cover both $n=1$ and $n>1$,
showing that the two-index selection principle continues to yield adaptive optimality under the distinct bias--variance structure induced by the Toeplitz constraint.

The third contribution is to show that the adaptive minimax rates in both settings continue to hold under concentration conditions that allow short-range temporal dependence across observations.
In Remark \ref{rm.3.1},
we verify these conditions for a class of linear processes with sub-Gaussian innovations.
The temperature forecasting application in 
$\S$\,\ref{sec:6.1}
illustrates the relevance of allowing for such dependence.

Beyond standard banding and tapering, several alternative methods
have been developed for bandable or Toeplitz covariance matrices.
\cite{TonyCai2012}, for example, introduced a block-thresholding
estimator that is adaptively minimax optimal over the bandable
classes they studied. Its blockwise structure, however, may be
less well suited to smooth covariance decay, as suggested by its
finite-sample performance in $\S$\,\ref{sec:5}.
\citet{Bien2016} proposed a convex banding estimator whose
adaptive operator-norm bound matches the minimax lower bound
for a semi-banded class up to a logarithmic factor. This result
requires a signal-strength condition that need not hold over
\(\mathcal F_\alpha\).
For Toeplitz covariance matrices, \cite{Klockmann2024} recently
developed a positive-definite estimator based on nonparametric
estimation of the spectral density. Their minimax rate guarantee
relies on tuning parameters that depend on the unknown smoothness
of the spectral density.

The remainder of the paper is organized as follows. $\S$\,\ref{sec:2} develops the proposed two-index information criterion and elucidates the mechanism underlying adaptive bandwidth selection. $\S$\,\ref{sec:3} establishes adaptive optimality for bandable covariance matrices, while $\S$\,\ref{sec:4} develops the corresponding theory for Toeplitz covariance matrices and their inverses. $\S$\,\ref{sec:5} presents simulation studies, and $\S$\,\ref{sec:6} illustrates the proposed methods through applications to global surface temperature data. Technical proofs and additional discussions are provided in the Supplementary Material.

Throughout this paper, $\hat{\bm{\Sigma}}_k$ denotes the banded or tapered sample covariance matrix with bandwidth $k$, as defined in \eqref{banding} and \eqref{tapering}. Let $\bm{\Sigma}_k$ be the corresponding population version of $\hat{\bm{\Sigma}}_k$, obtained by replacing $\hat{\sigma}_{ij}$ in \eqref{banding} or \eqref{tapering} with ${\sigma}_{ij}$.  
Let $C$ and $c$ denote generic positive constants whose values may vary from line to line but are independent of $n$ and $p$. We use $\lVert\cdot\rVert$ and $\lVert\cdot\rVert_F$ to denote the operator and Frobenius matrix norms, respectively. For $z \in \mathbb{R}$, let $\lfloor z\rfloor$ denote the largest integer not exceeding $z$, and let $\mathbf{1}(\cdot)$ denote the indicator function. For sequences of positive numbers $\{a_n\}$ and $\{b_n\}$, we write $a_n \asymp b_n$ if $c \leq a_n/b_n \leq C$. 

\section{Adaptive bandwidth selection: fundamental challenges and a two-index solution}\label{sec:2}

For a deterministic bandwidth $1\le k\le K_n$, the risk of
$\hat{\bm{\Sigma}}_k$ for $\bm{\Sigma}\in\mathcal F_\alpha$
satisfies
\begin{equation}\label{opt4}
E\lVert \hat{\bm{\Sigma}}_k-\bm{\Sigma}\rVert^2 \leq C E\lVert \hat{\bm{\Sigma}}_k-\bm{\Sigma}_k\rVert^2 + C\lVert \bm{\Sigma}_k-\bm{\Sigma}\rVert^2 = O\left( \frac{k+\log p}{n} + k^{-2\alpha} \right);
\end{equation}
see \cite{Cai2010} and \cite{Xiao2014}.
Balancing $k/n$ against $k^{-2\alpha}$ in \eqref{opt4} gives
$k\asymp n^{1/(2\alpha+1)}$. The minimax rate under squared
operator-norm loss is
\begin{equation}\label{opt5}
\min\left\{
n^{-2\alpha/(2\alpha+1)}+\frac{\log p}{n},\ \frac{p}{n}
\right\},
\end{equation}
as established in Theorem~1 of \citet{Cai2010}.
When $p<n^{1/(2\alpha+1)}$, a bandwidth of order $p$
suffices to eliminate the approximation bias and attain
the rate $p/n$.
However, the oracle choice of $k$ is of limited practical use
because $\alpha$ is unknown, necessitating a data-driven
procedure for adaptive estimation.
\citet{TonyCai2012} developed a block-thresholding estimator
that achieves adaptivity under the operator norm without
selecting a bandwidth.

A main difficulty in adaptive bandwidth selection for banding and tapering estimators under the operator norm is extending the bias--variance tradeoff from the optimal case $k \asymp n^{1/(2\alpha + 1)}$ to a data-driven one.
As indicated in \eqref{opt4}, the risk
$E\lVert\hat{\bm{\Sigma}}_k-\bm{\Sigma}\rVert^2$
is bounded by a constant times the sum of the mean squared
stochastic error
$E\lVert\hat{\bm{\Sigma}}_k-\bm{\Sigma}_k\rVert^2$
and the squared approximation bias
$\lVert\bm{\Sigma}_k-\bm{\Sigma}\rVert^2$.
A natural empirical proxy for the squared bias is
$\lVert\hat{\bm{\Sigma}}_k-\breve{\bm{\Sigma}}\rVert^2$,
where $\breve{\bm{\Sigma}}$ is a surrogate for $\bm{\Sigma}$,
such as the sample covariance matrix $\hat{\bm{\Sigma}}$
or the banded or tapered estimator $\hat{\bm{\Sigma}}_{K_n}$
with sufficiently large bandwidth $K_n$.
The bound on the mean squared stochastic error contains a
bandwidth-dependent term $k/n$ and an additive term
$(\log p)/n$ common to all bandwidths.
This motivates the single-index criterion:
\begin{equation}\label{obj 1}
\mathrm{IC}(k)=\lVert \hat{\bm{\Sigma}}_k - \breve{\bm{\Sigma}} \rVert^2 
+ c\frac{k}{n}, \quad c>0,
\end{equation}
with the bandwidth chosen to minimize \eqref{obj 1}.
Comparing the criterion at two candidate bandwidths involves
the difference
\begin{equation}\label{error diff}
\lVert \hat{\bm{\Sigma}}_{k_1} - \breve{\bm{\Sigma}} \rVert^2 - 
\lVert \hat{\bm{\Sigma}}_{k_2} - \breve{\bm{\Sigma}} \rVert^2.
\end{equation}
The surrogate $\breve{\bm{\Sigma}}$ does not generally cancel
in \eqref{error diff}. When it poorly approximates
$\bm{\Sigma}$ under the operator norm, it is unclear whether
minimizing \eqref{obj 1} preserves the desired bias--variance
tradeoff.

To identify the bias--variance mechanism that an effective data-driven criterion should preserve, we first consider the following infeasible oracle criterion, which assumes that
$\bm{\Sigma}$ is known,
\begin{equation}\label{ic oracle 1}
\mathrm{IC}_\star(k)=\lVert \hat{\bm{\Sigma}}_k - \bm{\Sigma} \rVert^2 + c_B\frac{k}{n},\quad 0 \leq k \leq K_n,
\end{equation}
where $c_B>0$ is a constant independent of $n$, 
and $K_n$ is a prescribed upper bound. Define 
\begin{equation}\label{B.ktilde}
k^\star_n = \arg\min_{0 \leq k \leq K_n} \mathrm{IC}_\star(k),
\end{equation}
the bandwidth selected by \eqref{ic oracle 1}.
If there are several minimizers, let $k_n^\star$ be the smallest.
Under the conditions of Theorem \ref{th.B} in $\S$\,\ref{sec:3}, it holds that
\begin{equation}\label{pr.B.1}
\sup_{\bm{\Sigma}\in\mathcal{F}_{\alpha}(M_0,M_1)}E\lVert\hat{\bm{\Sigma}}_{k^\star_n}-\bm{\Sigma}\rVert^2
=O\left(\min\left\{n^{-2\alpha/(2\alpha+1)}+\frac{\log p}{n},\ \frac{p}{n}\right\}\right).
\end{equation}
Thus, $\mathrm{IC}_\star$ provides an oracle benchmark for bandwidth selection, explicitly balancing estimation accuracy against model complexity.
For a proof of \eqref{pr.B.1}, see
$\S$\,\ref{S2} of the Supplementary Material. 
The key step is to control both the squared approximation bias
$\lVert\bm{\Sigma}_{k_n^\star}-\bm{\Sigma}\rVert^2$
and the squared stochastic error
$\lVert\hat{\bm{\Sigma}}_{k_n^\star}
       -\bm{\Sigma}_{k_n^\star}\rVert^2$
at the random oracle bandwidth $k_n^\star$ on an event
whose probability tends to one.
Here, $\bm{\Sigma}_{k_n^\star}$ is the population
approximation evaluated at this random bandwidth.
This parallels the notion 
of a semi-population approximation in high-dimensional model selection, 
where the submodel $\hat J$ is selected from the data, while the corresponding approximation $y(\hat J)$
is defined at the population level; see, e.g., \cite{buhlmann2006boosting} and \cite{Ing2011}.

\begin{figure}
\centering
\includegraphics[scale=0.1]{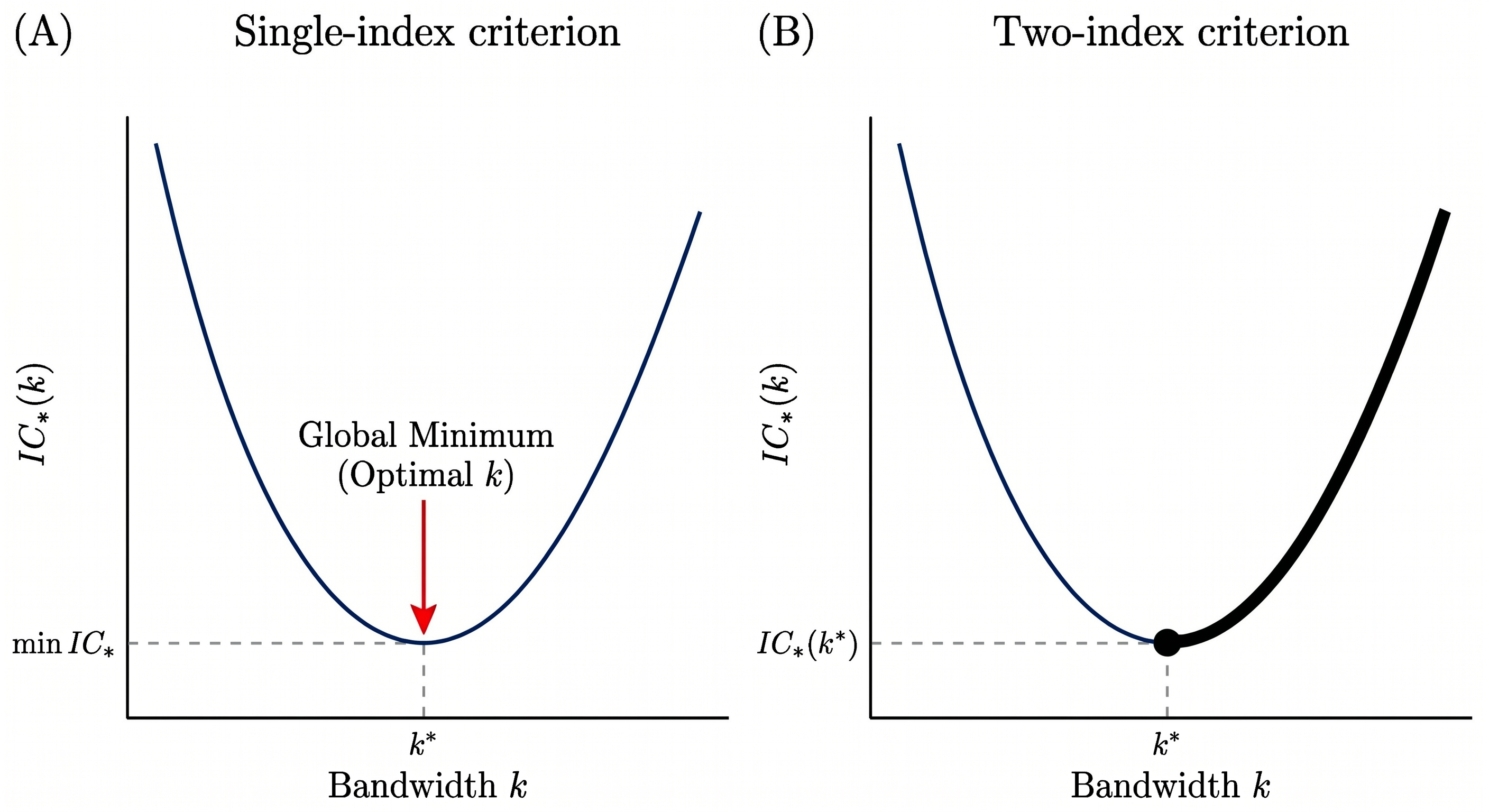} 
\caption{(A) Direct minimization identifies the smallest global
minimizer of $\mathrm{IC}_\star$. (B) Equivalently, the black
dot marks the smallest $k$ for which no larger candidate
bandwidth gives a lower value of $\mathrm{IC}_\star$.}
\label{fig2.1}
\end{figure}

Motivated by \eqref{pr.B.1}, we seek a feasible criterion that preserves the 
bandwidth-selection mechanism of $\mathrm{IC}_{\star}$ without requiring 
knowledge of $\bm{\Sigma}$. Rather than replacing $\bm{\Sigma}$ by a 
surrogate, which leads to the difficulty in \eqref{error diff}, we proceed from a 
different angle. When contrasting two candidate bandwidths $k_1$ and $k_2$, 
instead of considering
\begin{equation}\label{error diff 2}
\lVert \hat{\bm{\Sigma}}_{k_1} - \bm{\Sigma} \rVert^2 - 
\lVert \hat{\bm{\Sigma}}_{k_2} - \bm{\Sigma} \rVert^2,
\end{equation}
we take the difference between $\hat{\bm{\Sigma}}_{k_2}-\bm{\Sigma}$ and
$\hat{\bm{\Sigma}}_{k_1}-\bm{\Sigma}$ directly {\it within} the operator norm,
\begin{equation}\label{error diff 3}
\lVert (\hat{\bm{\Sigma}}_{k_2} - \bm{\Sigma}) - 
(\hat{\bm{\Sigma}}_{k_1} - \bm{\Sigma}) \rVert^2 = 
\lVert \hat{\bm{\Sigma}}_{k_2} - \hat{\bm{\Sigma}}_{k_1} \rVert^2.
\end{equation}
The unknown $\bm{\Sigma}$ therefore cancels entirely, and the same 
cancellation occurs if it is replaced by any surrogate 
$\breve{\bm{\Sigma}}$, circumventing the difficulty associated with its 
presence in the single-index comparison. This motivates the following 
two-index criterion as a feasible counterpart of $\mathrm{IC}_{\star}$,
\begin{equation}\label{BiC}
\mathrm{IC}_B(k_1,k_2)=c_B\frac{(k_2+1)}{n}-
\lVert\hat{\bm{\Sigma}}_{k_2}-\hat{\bm{\Sigma}}_{k_1}\rVert^2,
\end{equation}
with the selected bandwidth defined by
\begin{equation}\label{B.khat}
\hat{k}_n=\min\left\{0\leq k_1\leq K_n:\min\limits_{k_1\leq k_2\leq K_n}
\mathrm{IC}_B(k_1,k_2)\geq0\right\}.
\end{equation}
While $\mathrm{IC}_{\star}$ selects a bandwidth by direct minimization, 
an equivalent characterization is to select the smallest $k_1$ such that
\[
\mathrm{IC}_{\star}(k_2)\geq \mathrm{IC}_{\star}(k_1)
\qquad \text{for all } k_1\leq k_2 \le K_n;
\]
see Fig.~\ref{fig2.1}. The criterion $\mathrm{IC}_B$ provides 
a feasible analogue of this characterization, preserving the bias--variance 
mechanism that determines the oracle bandwidth; its adaptivity is formally 
established in Theorem~\ref{th.B}.

A notable feature of $\mathrm{IC}_B$ is that its penalty $c_B\{(k_2+1)/n\}$ contains neither $\log p$ nor any other term explicitly involving $p$, even though the minimax rate \eqref{opt5} depends on $p$.
This suggests that, for bandwidth selection, 
the high-dimensional bandable covariance estimation problem exhibits a 
complexity penalty analogous to that in low-dimensional model selection.
Direct comparison of the oracle penalties gives
$c_B(k_2-k_1)/n$.
In \eqref{BiC}, we use $c_B(k_2+1)/n$,
which suffices for adaptive minimax optimality even though
squaring the deviation bound in \eqref{l.3.1.1} gives an additional
term of order $(\log p)/n$.
See the proof of Theorem~\ref{th.B} in
$\S$\,\ref{S2} of the Supplementary Material.
The use of $k_2+1$ rather than $k_2$ reflects the convention that 
$k=0$ corresponds to the diagonal estimator, which has complexity one. 
Theoretical and practical considerations for $c_B$ and $K_n$ are given in 
Theorem~\ref{th.B} and $\S$\,\ref{sec:5.1}, respectively.
In $\S$\,\ref{sec:4}, we further adapt the two-index principle to Toeplitz covariance matrices,
whose distinct bias--variance structure motivates a different
penalty and leads to corresponding adaptive optimality results.

It is also instructive to contrast the above development with adaptive bandwidth selection under the Frobenius norm. The entrywise decomposability of the Frobenius norm permits the population risk to be represented in terms of quantities that can be estimated individually, leading to feasible information criteria for bandwidth selection; see \citet{Yi2013}, 
\citet{Qiu2015}, and \citet{Li2016}. The operator norm lacks this decomposability, so the influence of an unknown covariance surrogate cannot generally be eliminated in the same manner.
This distinction provides another perspective on why a
two-index construction is useful in the present setting.
Further details are given in $\S$\,\ref{sec:3.3} of the Supplementary Material.

We remark that, in the context of precision matrix estimation with bandable Cholesky factors, \cite{Liu2020} proposed a local cropping estimator together with a similar two-index rule for adaptive bandwidth selection under the operator norm. Their rule is motivated by Lepski's method for nonparametric function estimation \citep{Lepskii1991}, which achieves adaptation through pairwise comparisons of estimators against stochastic-error thresholds.
In our notation, their threshold for the squared operator-norm
discrepancy between two estimators is of order
$(\log p+k_2)/n$.
Although our criterion has a similar two-index form, its derivation and interpretation are different: it originates from the oracle information criterion
$\mathrm{IC}_\star$ and preserves the bias--variance mechanism that determines the oracle bandwidth. This perspective leads to the penalty $c_B(k_2+1)/n$, without the $\log p/n$ component appearing in the Lepski-type threshold, and reveals a direct connection between two-index bandwidth selection and classical information-criterion principles. The underlying estimation problems are also different: the local cropping approach of
\cite{Liu2020} relies on blockwise inversion and expansion for precision matrices, whereas our framework concerns banding and tapering estimators for covariance matrices, with correspondingly different bias--variance structures.

More recently, \citet{SunChenQiu2026} proposed a Goldenshluger--Lepski procedure for adaptive estimation of multi-bandable tensor covariance matrices under independent observations. 
When
specialized to vector data, their procedure selects a bandwidth for
banding or tapering from
\[
\mathcal K_{n,p}
=
\left\{
k\in\mathbb N:
1\le k\le p,\quad k<\frac{n}{\log p}
\right\}.
\]
For the polynomial decay condition defining $\mathcal F_\alpha$,
their Theorem~5 yields an oracle inequality of the form
\[
\sup_{\bm{\Sigma}\in\mathcal F_\alpha}
E\bigl\|
\hat{\bm{\Sigma}}_{\hat k_{\mathrm{GL}}}-\bm{\Sigma}
\bigr\|^2
\le
C\inf_{k\in\mathcal K_{n,p}}
\left\{
k^{-2\alpha}\mathbf 1\{k<p\}+\frac{k}{n}
\right\}
+
C\frac{\log p}{n},
\]
where $\hat k_{\mathrm{GL}}$ denotes their selected bandwidth
and the estimator is indexed according to their bandwidth
convention.
The restriction on the candidate set affects the dimensional regimes
over which this inequality yields adaptive minimax optimality.
For example, when $\alpha=1/4$ and $\log p\asymp n^{1/2}$, the
candidate bandwidths satisfy $k<n/\log p\asymp n^{1/2}$, whereas
the usual oracle bandwidth is of order $n^{2/3}$. Consequently,
\[
\inf_{k\in\mathcal K_{n,p}}
\left\{
k^{-1/2}+\frac{k}{n}
\right\}
+
\frac{\log p}{n}
\asymp n^{-1/4},
\]
which is slower than the minimax rate
\[
n^{-2\alpha/(2\alpha+1)}+\frac{\log p}{n}
\asymp n^{-1/3}
\]
attained by our estimator under the assumptions of Theorem~\ref{th.B} in $\S$\,\ref{sec:3}.
Thus, their stated oracle inequality does not establish adaptive
minimax optimality in this regime. This comparison concerns the
theoretical guarantees and does not assert that their estimator
necessarily has a slower convergence rate.

Finally, most existing theory for high-dimensional covariance estimation with bandable or Toeplitz structures assumes independence or is restricted to a single realization, whereas our adaptivity results for $\mathrm{IC}_B$
allow for weak temporal dependence under Assumptions~(A1) and (A2); see Remark \ref{rm.3.1}. This extension accommodates dependent-data settings commonly encountered in time series and spatial applications.

\section{Adaptive minimax rates for banding and tapering}\label{sec:3}
We now establish the adaptive minimax properties of the proposed bandwidth selector, allowing $\{\mathbf{x}_t
\}$ to exhibit temporal dependence.
To this end, we impose the following two distributional assumptions.
The constants in (A1) and (A2) are uniform in $n$, $p$ and
the data distributions over which the risk bounds are asserted.
\\
\noindent
\textbf{(A1)} There exist positive constants $C_1$, $C_2$ and $\tilde C_2$ such that, for any nonzero 
constant matrix $\mathbf{M}$ and all $s>0$,
\begin{equation}\label{A2}
\begin{aligned}
  &\operatorname{pr}\Biggl(\,\Biggl|\frac{1}{n}\sum_{t=1}^{n}
     \Bigl[(\mathbf{x}_t-\bm{\mu})^{\T}\mathbf{M}(\mathbf{x}_t-\bm{\mu})
     -E\bigl\{(\mathbf{x}_t-\bm{\mu})^{\T}\mathbf{M}(\mathbf{x}_t-\bm{\mu})\bigr\}\Bigr]
     \Biggr|>s\Biggr)\\
  &\qquad\le C_1\exp\Biggl[-n\min\biggl\{\frac{C_2\,s^{2}}{\|\mathbf{M}\|_F^{2}},
     \frac{\tilde C_2\,s}{\|\mathbf{M}\|}\biggr\}\Biggr].
\end{aligned}
\end{equation}

\noindent
\textbf{(A2)} There exist positive constants $C_1'$ and $C_2'$ such that, for any
nonzero constant vector $\mathbf{a}$ and all $s>0$,
\begin{equation}\label{A2-2}
  \operatorname{pr}\Biggl(\Biggl|\frac{1}{n}\sum_{t=1}^{n}
  \mathbf{a}^{\T}(\mathbf{x}_t-\bm{\mu})\Biggr|>s\Biggr)
  \le C_1'\exp\biggl(-C_2'\,\frac{n\,s^{2}}{\|\mathbf{a}\|^{2}}\biggr).
\end{equation}

The sample covariance matrix defined in \eqref{nmle} can be rewritten as
\begin{equation}\label{nmle rewrite}
\begin{aligned}
\hat{\bm{\Sigma}}={}&\frac{1}{n}\sum_{t=1}^{n}(\mathbf{x}_t-\bm{\mu})(\mathbf{x}_t-\bm{\mu})^\T-\biggl\{\frac1n\sum_{t=1}^n(\mathbf{x}_t-\bm{\mu})\biggr\}
  \biggl\{\frac1n\sum_{t=1}^n(\mathbf{x}_t-\bm{\mu})\biggr\}^\T
  :=S_1-S_2.
\end{aligned}
\end{equation}
Assumptions (A1) and (A2) accordingly provide the basis for deriving concentration bounds for the banded or tapered versions of $S_1$ and $S_2$, respectively. See the proof of Lemma \ref{lm.3.1} given in $\S$\,\ref{sec:proof Lemmas} of the Supplementary Material. In the following remark, we demonstrate that these two assumptions can be verified for
a class of weakly dependent linear processes.

\begin{remark}\label{rm.3.1}
Assume the data admit the linear spatiotemporal model considered in \citet{Shu2019}, 
\begin{equation}\label{shu and nan 0}
    \mathbf{x}_{pn}-E(\mathbf{x}_{pn})=\mathbf{H}\mathbf{e},
\end{equation}
where $\mathbf{x}_{pn}=(\mathbf{x}_1^\T,\ldots,\mathbf{x}_n^\T)^\T$, $\mathbf{H}$ is a $pn\times m$ real deterministic matrix with $m$ possibly infinite, and $\mathbf{e}=(e_1,\ldots,e_m)^\T$ with $e_1,\ldots,e_m$ independent, mean-zero, unit-variance random variables. Here, $\text{cov}(\mathbf{x}_{pn})=\mathbf{H}\mathbf{H}^\T$ consists of blocks $\text{cov}(\mathbf{x}_s,\mathbf{x}_t)$, which are the autocovariance matrices of $\{\mathbf{x}_t\}$. In particular, $\lVert\mathbf{H}\rVert=\lVert\text{cov}(\mathbf{x}_{pn})\rVert^{1/2}$.  
If there exist positive constants $C_3$ and $C_4$, not depending on $n$ and $p$, such that
\begin{equation}\label{shu and nan 1}
\sup_{1\leq i\leq m}E(|e_i|^r)^{1/r}\leq C_3r^{1/2}\quad\textrm{for all}\ r\geq1,
\end{equation}
and
\begin{equation}\label{shu and nan 2}
\lVert\mathbf{H}\rVert\leq C_4,
\end{equation}
then (A1) and (A2) hold. For (A1), see
Proposition~\ref{prop.S4.2} in $\S$\,\ref{sec:S rm3.1} of the
Supplementary Material. For (A2), the average in \eqref{A2-2}
equals $\mathbf{b}^\T\mathbf{e}$, where
$\mathbf{b}=n^{-1}\mathbf{H}^\T(\mathbf{1}_n\otimes\mathbf{a})$
and $\mathbf{1}_n$ is the vector of $n$ ones. By
\eqref{shu and nan 2}, $\|\mathbf{b}\|\le C_4\|\mathbf{a}\|/\sqrt n$.
Thus (A2) follows from independence and the uniform sub-Gaussian
bound implied by \eqref{shu and nan 1}.

For example, causal vector autoregressive moving average (VARMA)
processes whose innovation components are independent across
coordinates and time, with mean zero and unit variance, admit
the representation \eqref{shu and nan 0}
\citep[Example~2]{Shu2019}. For a stationary process with
autocovariance matrices
$\bm{\Gamma}(h)=\operatorname{cov}(\mathbf{x}_{t+h},\mathbf{x}_t)$,
the short-range dependence condition
$\sum_{h=-\infty}^{\infty}\|\bm{\Gamma}(h)\|\le C_4^2$
implies \eqref{shu and nan 2}. More generally, a uniform bound
on the operator norm of the spectral density matrix over
frequencies and dimensions suffices for \eqref{shu and nan 2}
to hold for some $C_4$ \citep[Proposition~2.3]{Basu2015}.
\end{remark}

When $\{\mathbf{x}_t\}$ is i.i.d., concentration bounds like (A1) and (A2)
have also been used
to handle $S_1$ and $S_2$ in \eqref{nmle rewrite}
when establishing the non-adaptive
minimax rate for banding and tapering
estimators. See (5.2) and (5.3) of \citet{Xiao2014}, and the proof of Lemma 3 and Remark 1 of \citet{Cai2010}.
The following lemma bounds the stochastic
error in pairwise comparisons of banding or tapering estimators uniformly over the candidate
bandwidths.

\begin{lemma}\label{lm.3.1}
\textit{Assume (A1) and (A2),
\begin{equation}\label{np}
p\to\infty\ \ \textrm{and}\ \ \frac{\log p}{n}=o(1),\ \ \textrm{as}\ \ n\to\infty,
\end{equation}
and $K_n=o(n)$. Then, for any $\xi_1>0$, there exists $c_1^\star=c_1^\star(\xi_1)>0$ such that for all sufficiently 
large $n$,
\begin{equation}\label{l.3.1.1}
\mathrm{pr}\left(\bigcap_{-1\leq k_1\leq k_2\leq K_n}\left\{\lVert(\hat{\bm{\Sigma}}_{k_2}-\hat{\bm{\Sigma}}_{k_1})-(\bm{\Sigma}_{k_2}-\bm{\Sigma}_{k_1})\rVert\leq c_1^\star\bigg({\frac{k_2+1+\log p}{n}}\bigg)^{1/2}\right\}\right)\geq 1-p^{-\xi_1},
\end{equation}
where 
$\hat{\bm{\Sigma}}_{-1}$ and $\bm{\Sigma}_{-1}$ are defined as zero matrices.}
\end{lemma}

\begin{remark}
Under the assumptions of Lemma~\ref{lm.3.1}, fix a deterministic
pair $(k_1,k_2)$ in \eqref{l.3.1.1} and write
\[
D=(\hat{\bm{\Sigma}}_{k_2}-\hat{\bm{\Sigma}}_{k_1})
  -(\bm{\Sigma}_{k_2}-\bm{\Sigma}_{k_1}).
\]
Then, 
\[
E\|D\|^2 \le C\frac{k_2+1+\log p}{n},
\]
with $C$ independent of $k_1$ and $k_2$. To see this, let $G$
denote the event in \eqref{l.3.1.1} with $\xi_1=4$. On $G$,
$\|D\|^2\le C(k_2+1+\log p)/n$. To bound the contribution
from $G^c$, observe that $D$ has at most $2p(k_2+1)$ nonzero
entries. By (A1) and (A2), each has fourth moment bounded by
$C/n^2$. Hence, as in \eqref{pt.B.part3.3} of the Supplementary
Material,
\[
(E\|D\|^4)^{1/2}
\le (E\|D\|_F^4)^{1/2}
\le \sum_{i,j}(E|D_{ij}|^4)^{1/2}
\le \frac{Cp(k_2+1)}{n}.
\]
Since $\operatorname{pr}(G^c)\le p^{-4}$, the Cauchy--Schwarz
inequality gives
\[
E\bigl[\|D\|^2\mathbf{1}_{G^c}\bigr]
\le (E\|D\|^4)^{1/2}\operatorname{pr}(G^c)^{1/2}
\le \frac{C(k_2+1)}{np},
\]
which proves the stated bound. Taking $k_1=-1$ recovers the
variance bound for a single estimator, as established by
\citet{Cai2010} and \citet{Xiao2014} for i.i.d.\ data.
\end{remark}

Equipped with Lemma \ref{lm.3.1}, we are now in a position to present the main theorem.

\begin{theorem}\label{th.B}
\textit{Assume (A1), (A2), and \eqref{np}. Suppose that the $c_B$ and $K_n$ defined in \eqref{BiC} and \eqref{B.khat} satisfy 
\begin{equation}\label{Kn}
\max\{n^{\nu}, \log p\} = o(K_n) \quad \text{and} \quad K_n = o(n)
\end{equation}
for all $\nu \in (0,1)$, and
\begin{equation}\label{c B}
c_B>\{c_1^\star(\theta_1)\}^2,
\end{equation}
where $\theta_1=2+\epsilon$ for some $\epsilon>0$, and $c_1^\star$ is the constant specified in Lemma \ref{lm.3.1}. Then, the banding (or tapering) estimator $\hat{\bm{\Sigma}}_{\hat{k}_n}$ with the adaptive bandwidth $\hat{k}_n$ satisfies \eqref{t.B.1}.
}
\end{theorem}

Theorem~\ref{th.B} shows that banding and tapering estimators
with the bandwidth selected by $\mathrm{IC}_B$ attain the
minimax-optimal rate over $\mathcal{F}_\alpha$ under the operator
norm, simultaneously for every fixed $\alpha>0$ and without
knowledge of $\alpha$. The first part of \eqref{Kn} ensures that
the candidate range includes bandwidths of the usual oracle
order $n^{1/(2\alpha+1)}$ for all sufficiently large $n$, while
$\log p=o(K_n)$ is used in the proof for variance control when
$\log p\ge n^{1/(2\alpha+1)}$. See the proof of
Theorem~\ref{th.B} in the Supplementary Material for details.
Condition \eqref{c B} provides a sufficient lower bound on $c_B$,
and a discussion of its practical choice is given in
$\S$\,\ref{sec:5.penalty}.

\section{Adaptation to Toeplitz structures}\label{sec:4}
\subsection{Estimation of the covariance matrix}\label{sec:4.1}

This section illustrates how the two-index framework adapts to Toeplitz structures to achieve adaptive covariance estimation for banding and tapering under the operator norm.
The observations $\{\mathbf{x}_t\}$ may be temporally dependent, while sharing the common covariance matrix $\bm{\Sigma}$ specified in $\S$\,\ref{sec:1}.
Moreover, suppose that $\bm{\Sigma} = (\sigma_{ij})_{p \times p}$ is a Toeplitz matrix such that $\sigma_{ij} = \sigma_{|i-j|}$ for $1 \le i, j \le p$.
Following \cite{Cai2013}, we consider two classes of Toeplitz matrices. The first class is defined by the rate of decay of the covariance sequence $\{\sigma_m:m\geq0\}$ generating $\bm{\Sigma}$,
\begin{equation}\label{Toeplitz class 1}
\mathcal{G}_{1,\alpha}(\bar{M})=\{\bm{\Sigma}:\bm{\Sigma}\succ0,\ |\sigma_{m}|\leq \bar{M}(m+1)^{-\alpha-1}\},
\end{equation}
where $0<\alpha,\bar{M}<\infty$. For an absolutely summable covariance sequence $\{\sigma_m\}$, the corresponding spectral density function $f$ is defined as
\begin{equation*}
f(x) = \frac{1}{2\pi} \left[ \sigma_0 + 2 \sum_{m=1}^{\infty} \sigma_m \cos(mx) \right], \quad x \in [-\pi, \pi].
\end{equation*}
The second class is defined through the smoothness of the spectral density.
For any finite $\alpha > 0$, let $\alpha = \bar{\alpha} + \eta$, where $\bar{\alpha}$ is the largest integer strictly less than $\alpha$ and $0 < \eta \leq 1$. Given $0<\bar{M}_0, \bar{M}_1 < \infty$, define
\begin{equation}\label{Toeplitz class 2}
\mathcal{G}_{2,\alpha}(\bar{M}_0,\bar{M}_1)=\{\bm{\Sigma}(f):\bm{\Sigma}\succ0,\ \lVert f\rVert_{\infty}\leq \bar{M}_0\ \textrm{and}\ \lVert f^{(\bar{\alpha})}(\cdot+h)-f^{(\bar{\alpha})}(\cdot)\rVert_{\infty}\leq \bar{M}_1|h|^{\eta}\},
\end{equation}
where the smoothness bound holds for every real $h$, with $f$ extended periodically, and $\bm{\Sigma}(f)$ is the Toeplitz matrix uniquely determined by the Fourier coefficients of $f$. The relationships among these Toeplitz classes and the general bandable class $\mathcal{F}_\alpha$ defined in \eqref{bandable} are characterized by the following inclusions. For any $\bar{M} > 0$ and non-integer $\alpha > 0$, $\mathcal{G}_{1,\alpha}(\bar{M}) \subset \mathcal{G}_{2,\alpha}(\bar{M}_0, \bar{M}_1)$ for some constants $\bar{M}_0, \bar{M}_1$. Conversely, for $\alpha>1$ and any $\bar{M}_0, \bar{M}_1>0$, there exists $\bar{M}$ such that $\mathcal{G}_{2,\alpha}(\bar{M}_0, \bar{M}_1) \subset \mathcal{G}_{1,\alpha-1}(\bar{M})$. See $\S$\,5 of \cite{Cai2013} for more details. Furthermore, it is straightforward to show that for any $\bar{M}>0$, there exist $M_0$ and $M_1$
such that
$\mathcal{G}_{1,\alpha}(\bar{M}) \subset \mathcal{F}_{\alpha}({M}_0, {M}_1)$.

Throughout this section we assume that the mean is known to be zero and write $\hat{\sigma}_{ij}=n^{-1}\sum_{t=1}^n x_{ti}x_{tj}$. When the covariance matrix $\bm{\Sigma}$ is known to be Toeplitz, a natural refinement of the sample covariance estimator $\hat{\bm{\Sigma}}$ is to average the entries along its diagonals. Specifically, for $0 \leq m \leq p-1$, we define the averaged lag-$m$ covariance as
\begin{equation}\label{sample covariance refinement}
\tilde{\sigma}_m = \frac{1}{p-m} \sum_{j-i=m} \hat{\sigma}_{ij},
\end{equation}
and construct the corresponding Toeplitz estimator
$\tilde{\bm{\Sigma}} = (\tilde{\sigma}_{ij})_{p \times p}$ such that $\tilde{\sigma}_{ij} = \tilde{\sigma}_{|i-j|}$.

Analogously to \eqref{banding} and \eqref{tapering}, we define the banding and tapering estimators of $\bm{\Sigma}$ based on $\tilde{\bm{\Sigma}}$ as $B_k(\tilde{\bm{\Sigma}}) = (\tilde{\sigma}_{ij}\mathbf{1}(|i-j|\leq k))_{p\times p}$ and $T_k(\tilde{\bm{\Sigma}}) = (w^{(k)}_{ij}\tilde{\sigma}_{ij})_{p \times p}$, respectively, with the weights $w^{(k)}_{ij}$ as specified in \eqref{tapering.weight}. In the sequel, $\tilde{\bm{\Sigma}}_k$ denotes either $B_k(\tilde{\bm{\Sigma}})$ or $T_k(\tilde{\bm{\Sigma}})$. To determine the optimal bandwidth for $\tilde{\bm{\Sigma}}_k$, we specialize the two-index information criterion \eqref{BiC} to the Toeplitz setting by considering
\begin{equation}\label{BiC.T}
\mathrm{IC}_T(k_1,k_2)=c_T(k_2+1)\frac{\log (np)}{np}-\lVert\tilde{\bm{\Sigma}}_{k_2}-\tilde{\bm{\Sigma}}_{k_1}\rVert^2,
\end{equation}
for some constant $c_T>0$. The selected bandwidth is then defined as
\begin{equation}\label{B.khat.T}
\tilde{k}_{n,p}=\min\left\{0\leq k_1\leq \tilde{K}_{n,p}:\min\limits_{k_1\leq k_2\leq \tilde{K}_{n,p}}\mathrm{IC}_T(k_1,k_2)\geq0\right\},
\end{equation}
where $\tilde{K}_{n,p}$ is a prescribed upper bound.
The penalty adjustment in \eqref{BiC.T} relative to \eqref{BiC} reflects the Toeplitz deviation bound in Lemma~\ref{lm.T.1}.
Let $\bm{\Sigma}_k=E(\tilde{\bm{\Sigma}}_{k})$, which coincides with the $\bm{\Sigma}_k$ used in $\S$\,\ref{sec:2} and \ref{sec:3}.
The following lemma, parallel to Lemma \ref{lm.3.1},
provides a deviation bound for the differences in $\tilde{\bm{\Sigma}}_k$ across bandwidths.

\begin{lemma}\label{lm.T.1}
\textit{Assume (A1), $p\to\infty$, and
\begin{equation}\label{Kn.T0}
\tilde{K}_{n,p}\leq\lfloor p/2\rfloor\quad\text{and}\quad \tilde{K}_{n,p}\log(np)=o(np).
\end{equation}
Then, for any $\xi_2>0$, there exists $c_2^\star=c_2^\star(\xi_2)>0$ such that for all sufficiently large $np$,
\begin{equation}\label{l.T.1}
\mathrm{pr}\left(\bigcap_{-1\leq k_1\leq k_2\leq \tilde{K}_{n,p}}\left\{\lVert(\tilde{\bm{\Sigma}}_{k_2}-\tilde{\bm{\Sigma}}_{k_1})-(\bm{\Sigma}_{k_2}-\bm{\Sigma}_{k_1})\rVert\leq c_2^\star\bigg(\frac{(k_2-k_1)\log (np)}{np}\bigg)^{1/2}\right\}\right)\geq 1-(np)^{-\xi_2},
\end{equation}
where $\tilde{\bm{\Sigma}}_{-1}$ and $\bm{\Sigma}_{-1}$ are defined as zero matrices.}
\end{lemma}

When both lemmas apply and $\log(np)=o(p)$, the deviation bound in \eqref{l.T.1} is sharper than that in \eqref{l.3.1.1}.
In the special case $k_1=-1$, \eqref{l.T.1} can be used to recover the variance bound for a single estimator $\tilde{\bm{\Sigma}}_k$ established in \citet{Cai2013}.
Lemma~\ref{lm.T.1} covers both the case $n\to\infty$ and the case of fixed $n$:
Condition~\eqref{Kn.T0} holds if \eqref{np} holds and $\tilde K_{n,p}\le\lfloor p/2\rfloor$,
or, for all sufficiently large $p$, if $n$ is fixed and $\tilde K_{n,p}=o(p/\log p)$.

The uniform bound in Lemma \ref{lm.T.1} enables us to establish the following result for the adaptive bandwidth $\tilde{k}_{n,p}$ selected by \eqref{B.khat.T}.

\begin{theorem}\label{th.T}
\textit{Assume (A1) and that either (i) \eqref{np} and $\tilde{K}_{n,p} \leq \lfloor p/2 \rfloor$ hold, or (ii) $p \to \infty$ and $\tilde{K}_{n,p} = o(p / \log p)$ hold. Suppose that
\begin{equation}\label{Kn.T}
\left(\frac{np}{\log(np)}\right)^{1/(2\alpha+1)}
\leq \tilde K_{n,p},
\end{equation}
and $c_T$ in \eqref{BiC.T} satisfies
\begin{equation}\label{c T}
c_T>\{c_2^\star(\theta_2)\}^2,
\end{equation}
where $\theta_2=2+\epsilon$ for some $\epsilon>0$. Then, for the banding or tapering estimator $\tilde{\bm{\Sigma}}_{\tilde{k}_{n,p}}$,
\begin{equation}\label{t.T.1}
\sup\limits_{\bm{\Sigma}\in\mathcal{G}_{1,\alpha}(\bar{M})}E\lVert\tilde{\bm{\Sigma}}_{\tilde{k}_{n,p}}-\bm{\Sigma}\rVert^2=O\left(\bigg(\frac{\log(np)}{np}\bigg)^{\frac{2\alpha}{2\alpha+1}}\right).
\end{equation}
Moreover, when $\tilde{\bm{\Sigma}}_{\tilde{k}_{n,p}}$ is the tapering estimator, the same rate holds over $\mathcal{G}_{2,\alpha}$,
\begin{equation}\label{t.T.2}
\sup\limits_{\bm{\Sigma}\in\mathcal{G}_{2,\alpha}(\bar{M}_0,\bar{M}_1)}E\lVert\tilde{\bm{\Sigma}}_{\tilde{k}_{n,p}}-\bm{\Sigma}\rVert^2=O\left(\bigg(\frac{\log(np)}{np}\bigg)^{\frac{2\alpha}{2\alpha+1}}\right).
\end{equation}
}
\end{theorem}

Condition \eqref{Kn.T} guarantees that the candidate range
$\{0,1,\ldots,\tilde{K}_{n,p}\}$ contains a bandwidth of the optimal
order $(np/\log(np))^{1/(2\alpha+1)}$ (see Theorems~2 and~4 of
\cite{Cai2013}).
In case~(i) of Theorem~\ref{th.T}, taking
$\tilde K_{n,p}=\lfloor p/2\rfloor$ in \eqref{Kn.T} gives
condition~(7) of \citet{Cai2013}, up to integer rounding.
In case~(ii) with $n$ fixed, \eqref{Kn.T} holds with
$\tilde K_{n,p}=\lfloor p/(\log p)^2\rfloor$ for every fixed $\alpha>0$.

In case~(i), the convergence rate in the Toeplitz setting is
faster than the rate in \eqref{t.B.1}, an improvement attributed to
the sharper deviation bound in Lemma~\ref{lm.T.1}. The bias bound is
of order $k^{-\alpha}$ in both settings (see the proofs of
Theorems~\ref{th.B} and~\ref{th.T} in the Supplementary Material).
The rates in \eqref{t.T.1} and \eqref{t.T.2} match the minimax
optimal rates established in \citet{Cai2013} under the i.i.d.\
Gaussian assumption. Their bandwidths for banding and tapering
depend on the smoothness parameter $\alpha$.

Also under i.i.d.\ Gaussianity, the spectral density-based method of
\citet{Klockmann2024} attains the optimal rate over the subclass of
$\mathcal{G}_{2,\alpha}$ with spectral densities uniformly bounded
away from zero. Their rate proof uses a smoothing parameter $h$
whose optimal order depends on $\alpha$. They also propose
data-driven procedures for selecting $h$, for which an adaptive rate
is not established in their paper.
Theorem~\ref{th.T} establishes that these optimal rates remain
adaptively attainable, without requiring Gaussianity, the i.i.d.\
assumption, or prior knowledge of $\alpha$.
Theorem~3 of \citet{Cai2013} shows that, under their condition~(11),
the banding estimator fails to achieve the optimal rate over
$\mathcal{G}_{2,\alpha}$, even with the best deterministic bandwidth.
This suboptimality stems from the larger bias incurred by hard
truncation on this class. Finally, the practical range for $c_T$ is
discussed in $\S$\,\ref{sec:5.penalty}.

 \subsection{Estimation of the inverse covariance matrix}\label{sec:4.2}

This section extends our adaptive framework for Toeplitz covariance
matrices to estimate their inverses. To this end, we require
$\lambda_{\min}(\bm{\Sigma})$ to be bounded below by a positive
constant. In accordance with \cite{Cai2013}, we consider the
restricted classes
$\bar{\mathcal{G}}_{1,\alpha}=\mathcal{G}_{1,\alpha}\cap\mathcal{L}_\delta$
and
$\bar{\mathcal{G}}_{2,\alpha}=\mathcal{G}_{2,\alpha}\cap\mathcal{L}_\delta$,
where $\mathcal{L}_\delta=\{\bm{\Sigma}(f):\inf_x f(x)>\delta/(2\pi)\}$
for some constant $\delta>0$. By construction, any $\bm{\Sigma}$ in
these restricted classes satisfies $\lambda_{\min}(\bm{\Sigma})>\delta$.

To achieve the optimal rate adaptively, a slight modification of the
banding or tapering estimator $\tilde{\bm{\Sigma}}_{\tilde{k}_{n,p}}$
is also required. Specifically, define
\begin{equation*}
\bar{\bm{\Sigma}}_{k}=
\begin{cases}
    \tilde{\bm{\Sigma}}_k &
    \textrm{if }\ \lambda_{\min}(\tilde{\bm{\Sigma}}_k)
    \geq \frac{1}{\log(np)},\\
    \mathbf{I} & \textrm{otherwise.}
\end{cases}
\end{equation*}
The following theorem establishes that
$\bar{\bm{\Sigma}}_{\tilde{k}_{n,p}}^{-1}$ achieves the minimax
optimal rate adaptively under the operator norm.

\begin{theorem}\label{th.T.inv}
Under the conditions of Theorem~\ref{th.T}, if
$\bar{\bm{\Sigma}}_{\tilde{k}_{n,p}}$ is constructed from banding
or tapering, then
\begin{equation}\label{t.T.inv.1}
\sup_{\bm{\Sigma}\in\bar{\mathcal{G}}_{1,\alpha}}
E\lVert\bar{\bm{\Sigma}}^{-1}_{\tilde{k}_{n,p}}-\bm{\Sigma}^{-1}\rVert^2
=O\left(\left(\frac{\log(np)}{np}\right)^{\frac{2\alpha}{2\alpha+1}}\right).
\end{equation}
Furthermore, if $\bar{\bm{\Sigma}}_{\tilde{k}_{n,p}}$ is constructed
from tapering, then
\begin{equation}\label{t.T.inv.2}
\sup_{\bm{\Sigma}\in\bar{\mathcal{G}}_{2,\alpha}}
E\lVert\bar{\bm{\Sigma}}^{-1}_{\tilde{k}_{n,p}}-\bm{\Sigma}^{-1}\rVert^2
=O\left(\left(\frac{\log(np)}{np}\right)^{\frac{2\alpha}{2\alpha+1}}\right).
\end{equation}
\end{theorem}

Theorem~\ref{th.T.inv} shows that the proposed estimators of
$\bm{\Sigma}^{-1}$ attain the minimax rate under the operator norm
without knowledge of $\alpha$, even from a single realization.
This gives an adaptive counterpart to Theorem~7 of \citet{Cai2013}.
The spectral density-based method of \citet{Klockmann2024} also
achieves the optimal rate for estimating $\bm{\Sigma}^{-1}$ over
$\bar{\mathcal{G}}_{2,\alpha}$ under their assumptions, with a smoothing
parameter whose optimal order depends on $\alpha$, as discussed
following Theorem~\ref{th.T}.

\section{Simulation studies}\label{sec:5}

\subsection{Determining the range of penalty constants $c_B$ and $c_T$}\label{sec:5.penalty}
We first consider $c_B$ in \eqref{c B}. Under (A1) and (A2), Lemma~\ref{lm.3.1} gives \eqref{l.3.1.1} with
\begin{equation}\label{c1star_form 0}
c_1^\star(\xi_1)>c^\prime(\xi_1)C_2^{-1/2},
\end{equation}
where $c^\prime(\xi_1)$ is given in \eqref{c prime xi_1}. For sufficiently small $\epsilon>0$, $c^\prime(2+\epsilon)\approx 7.6$. For i.i.d.\ Gaussian observations, we may take
\begin{equation}\label{c1star_form 3}
C_2=\frac{1}{(32\log2-16)\lVert \bm{\Sigma} \rVert^2},
\end{equation}
as shown in $\S$\,\ref{sec:S rm3.1} of the Supplementary Material. For an $\mathrm{AR}(1)$ correlation matrix with $0\leq\rho<1$, we have $\lVert\bm{\Sigma}\rVert\leq(1+\rho)/(1-\rho)$.
For sufficiently small $\epsilon>0$, \eqref{c1star_form 0} and
\eqref{c1star_form 3} show that \eqref{c B} holds with $c_B=354$
when $\rho=0$ and with $c_B=11363$ when $\rho=0.7$.
The latter motivated our initial search over $[1,12000]$. Restricting the search to $[1,500]$ gave similar mean operator norm losses in the bandable simulations, so we use $[1,500]$ to reduce computational cost. We select $c_B$ within this range by sample splitting as described in $\S$\,\ref{sec:5.1}.

For the Toeplitz penalty $c_T$ in \eqref{c T}, Lemma~\ref{lm.T.1} gives \eqref{l.T.1} with
\begin{equation}\label{c2star_form 0}
c_2^\star(\xi_2)>c^{\prime\prime}(\xi_2)C_2^{-1/2},
\end{equation}
where $c^{\prime\prime}(\xi_2)=2(3+\xi_2)^{1/2}$ comes from the spectral analysis in the proof of Lemma~\ref{lm.T.1}. For i.i.d.\ Gaussian observations with an $\mathrm{AR}(1)$ correlation matrix and sufficiently small $\epsilon>0$, the values $124$, $185$, $427$, $1113$ and $3970$ satisfy \eqref{c T} for $\rho=0$, $0.1$, $0.3$, $0.5$ and $0.7$, respectively.
We use $[10,250]$ as the candidate range for $c_T$ in the
sample-splitting procedure of $\S$\,\ref{sec:5.2}. In our
simulations, extending the search beyond $250$ increased the
computational cost without appreciably reducing the mean operator
norm loss.

\subsection{The bandable case}\label{sec:5.1}

We denote the banding and tapering estimators based on \eqref{BiC} by BiC and TiC, respectively. We generate data from

\begin{equation}\label{sim model}
\mathbf{x}_t=\phi\mathbf{x}_{t-1}+\bm{\varepsilon}_t,
\end{equation}

where the innovations are i.i.d.\ $N\{0,(1-\phi^2)\bm{\Sigma}\}$. We take $\phi=0$ for independent observations and $\phi=0.5$ for temporal dependence. We consider three covariance structures.

\begin{description}
\item[Case 1 (AR(1) structure).] $\sigma_{ij}=\rho^{|i-j|}$ with $\rho\in\{0.1,0.5,0.9\}$.
\item[Case 2 (MA(1) structure).] $\sigma_{ij}=\rho\mathbf{1}(|i-j|=1)+\mathbf{1}(i=j)$ with $\rho=0.5$.
\item[Case 3 (Polynomial decay).] Set $\sigma_{ii}=1$ and, for $i<j$, $\sigma_{ij}=\sigma_{ji}=\rho|i-j|^{-(\alpha+1)}u_{ij}$, where $\rho=0.6$, $\alpha=1$ and the $u_{ij}$ are independent uniform $(0,1)$ variables.
\end{description}

Cases 1 and 2 follow \citet{Bickel2008}, and Case 3 is based on \citet{TonyCai2012}. For each setting, we report the mean operator norm loss $\|\check{\bm{\Sigma}}-\bm{\Sigma}\|$ of each estimator $\check{\bm{\Sigma}}$ over 500 replications, with $n=100$ and $p\in\{100,200,500\}$. We compare BiC and TiC with the sample covariance matrix (S), the banding estimator of \citet{Bickel2008} (B$_{BL}$) and the block thresholding estimator of \citet{TonyCai2012} (BT).

Following the validation procedure of \citet{Rothman2009}, we choose $c_B$ separately for BiC and TiC by minimizing
\begin{equation}\label{frobenius risk}
L(c) = \lVert \hat{\bm{\Sigma}}^{(1)}_{c} - \hat{\bm{\Sigma}}^{(2)} \rVert_F,
\end{equation}
over $\mathcal{S}=\{1,10,20,\ldots,100,150,200,\ldots,500\}$. Here $\hat{\bm{\Sigma}}^{(1)}_{c}$ is the estimator fitted to the first $\lfloor n/2\rfloor$ observations with penalty $c$, and $\hat{\bm{\Sigma}}^{(2)}$ is the sample covariance matrix of the remaining observations. For BiC and TiC, we set $K_n=\lfloor 1.5n/\log n\rfloor$. For B$_{BL}$, we select the bandwidth from $\{0,1,\ldots,32\}$ using 50 random splits. For BT, we set $k_0=\lfloor\log p\rfloor$ and $\lambda_0=6$.

Allowing for ties, TiC attained the smallest or second-smallest mean
loss in all 30 settings in Tables~\ref{tab:4.1.1}--\ref{tab:4.1.3},
and BiC did so in 28. In the two exceptions for BiC
(Case~1, $\phi=0.5$, $\rho=0.9$, $p=100$ or $200$),
B$_{BL}$ ranked first, TiC second and BiC third.
In Case~3, where the covariance matrix has polynomial decay but lacks
Toeplitz structure, both BiC and TiC had smaller mean losses than
B$_{BL}$ and BT in all six settings.
Mean losses were higher under temporal dependence for all five estimators.
Under vector autoregressive moving average dependence, TiC had the
smallest mean loss and BiC the second smallest in eight of the nine
settings. In the remaining setting, B$_{BL}$ ranked first, followed
by TiC and BiC (Table~\ref{tab:4.1.4} of the Supplementary Material).

\begin{table}
\tbl{Means and standard errors (in parentheses) of operator norm losses for five estimators in Case 1 ($n=100$)}
{\small
\begin{tabular*}{\textwidth}{@{\extracolsep{\fill}} lccccccc}
 \hline
 $\phi$ & $p$ & $\rho$ & S & B$_{BL}$ & BT & BiC & TiC \\ 
 \hline
 0 & 100 & 0.1 & 2.84 & 0.48 & 0.56 & {\color{red}0.45} & {\color{blue}0.46} \\
   &     &     & (0.16) & (0.07) & (0.08) & (0.06) & (0.07) \\
   &     & 0.5 & 3.40 & {\color{red}0.96} & 1.29 & {\color{red}0.96} & {\color{blue}0.97}\\
   &     &     & (0.29) & (0.15) & (0.09) & (0.14) & (0.15)\\
   &     & 0.9 & 6.00 & {\color{blue}4.70} & 14.40 & {\color{red}4.60} & {\color{red}4.60} \\
   &     &     & (1.24) & (0.97) & (0.18) & (1.09) & (1.08) \\
   & 200 & 0.1 & 4.65 & 0.52 & 0.64 & {\color{red}0.48} & {\color{blue}0.49}\\
   &     &     & (0.16) & (0.09) & (0.08) & (0.06) & (0.06)\\
   &     & 0.5 & 5.48 & {\color{blue}1.04} & 1.31 & {\color{red}1.01} & {\color{blue}1.04}\\
   &     &     & (0.30) & (0.15) & (0.11) & (0.12) & (0.13)\\
   &     & 0.9 & 9.40 & 5.32 & 14.51 & {\color{red}5.20} & {\color{blue}5.22}\\
   &     &     & (1.49) & (0.94) & (0.18) & (0.98) & (0.97)\\
   & 500 & 0.1 & 9.26 & {\color{blue}0.61} & 0.74 & {\color{red}0.52} & {\color{red}0.52}\\
   &     &     & (0.21) & (0.11) & (0.08) & (0.06) & (0.06)\\
   &     & 0.5 & 10.60 & 1.17 & 1.39 & {\color{red}1.10} & {\color{blue}1.13}\\
   &     &     & (0.36) & (0.18) & (0.12) & (0.12) & (0.12)\\
   &     & 0.9 & 17.80 & 5.80 & 14.20 & {\color{red}5.70} & {\color{blue}5.74}\\
   &     &     & (1.68) & (0.78) & (0.14) & (0.76) & (0.71) \\ 
 \hline
 0.5 & 100 & 0.1 & 4.58 & {\color{blue}0.69} & 0.74 & {\color{red}0.56} & {\color{red}0.56}\\
   &     &     & (0.34) & (0.21) & (0.13) & (0.10) & (0.10)\\
   &     & 0.5 & 5.10 & 1.28 & 1.44 & {\color{blue}1.25} & {\color{red}1.24} \\
   &     &     & (0.49) & (0.29) & (0.14) & (0.20) & (0.19) \\
   &     & 0.9 & 7.63 & {\color{red}5.55} & 14.52 & 5.69 & {\color{blue}5.68}  \\
   &     &     & (1.72) & (1.25) & (0.22) & (1.33) & (1.32)  \\
   & 200 & 0.1 & 8.09 & {\color{blue}0.82} & 0.87 & {\color{red}0.60} & {\color{red}0.60}  \\
   &     &     & (0.42) & (0.25) & (0.12) & (0.09) & (0.09)  \\
   &     & 0.5 & 8.83 & 1.47 & 1.50 & {\color{blue}1.30} & {\color{red}1.29} \\
   &     &     & (0.62) & (0.37) & (0.16) & (0.19) & (0.18) \\
   &     & 0.9 & 12.78 & {\color{red}6.38} & 14.64 & 6.42 & {\color{blue}6.41} \\
   &     &     & (2.39) & (1.22) & (0.21) & (1.17) & (1.11) \\
   & 500 & 0.1 & 17.79 & 1.10 & {\color{blue}1.01} & {\color{red}0.67} & {\color{red}0.67}\\
   &     &     & (0.68) & (0.42) & (0.12) & (0.10) & (0.09)\\
   &     & 0.5 & 18.91 & 1.86 & 1.65 & {\color{blue}1.39} & {\color{red}1.37} \\
   &     &     & (0.91) & (0.54) & (0.20) & (0.18) & (0.16) \\
   &     & 0.9 & 26.06 & 7.33 & 14.38 & {\color{blue}7.19} & {\color{red}7.14}\\
   &     &     & (2.92) & (1.30) & (0.16) & (1.06) & (0.95) \\
 \hline
\end{tabular*}}
\begin{tabnote}
S, sample covariance matrix; B$_{BL}$, banding estimator \citep{Bickel2008}; BT, block thresholding estimator \citep{TonyCai2012}; BiC and TiC, the proposed banding and tapering estimators. Smallest and second-smallest mean losses are highlighted in red and blue, respectively. Results are based on 500 simulations.
\end{tabnote}
\label{tab:4.1.1}
\end{table}

\begin{table}
\tbl{Means and standard errors (in parentheses) of operator norm losses for five estimators in Case 2 ($n=100$)}
{\small
\begin{tabular*}{\textwidth}{@{\extracolsep{\fill}} lcccccc}
 \hline
 $\phi$ & $p$ & S & B$_{BL}$ & BT & BiC & TiC \\ 
 \hline
 0 & 100 & 3.23 & 0.66 & 0.89 & {\color{red}0.64} & {\color{blue}0.65} \\
   &     & (0.23) & (0.13) & (0.09) & (0.11) & (0.12) \\
   & 200 & 5.21 & {\color{blue}0.74} & 0.95 & {\color{red}0.70} & {\color{red}0.70} \\
   &     & (0.24) & (0.13) & (0.09) & (0.11) & (0.11) \\
   & 500 & 10.19 & {\color{blue}0.88} & 1.05 & {\color{red}0.78} & {\color{red}0.78} \\
   &     & (0.29) & (0.18) & (0.10) & (0.12) & (0.11) \\
 \hline
 0.5 & 100 & 4.97 & 0.94 & 1.05 & {\color{blue}0.85} & {\color{red}0.84} \\
   &     & (0.44) & (0.26) & (0.14) & (0.20) & (0.19) \\
   & 200 & 8.65 & {\color{blue}1.13} & 1.17 & {\color{red}0.91} & {\color{red}0.91} \\
   &     & (0.55) & (0.33) & (0.17) & (0.19) & (0.18) \\
   & 500 & 18.58 & 1.48 & 1.33 & {\color{blue}1.03} & {\color{red}1.02} \\
   &     & (0.80) & (0.49) & (0.18) & (0.17) & (0.17) \\
 \hline
\end{tabular*}}
\begin{tabnote}
S, sample covariance matrix; B$_{BL}$, banding estimator \citep{Bickel2008}; BT, block thresholding estimator \citep{TonyCai2012}; BiC and TiC, the proposed banding and tapering estimators. Smallest and second-smallest mean losses are highlighted in red and blue, respectively. Results are based on 500 simulations.
\end{tabnote}
\label{tab:4.1.2}
\end{table}

\begin{table}
\tbl{Means and standard errors (in parentheses) of operator norm losses for five estimators in Case 3 ($n=100$)}
{\small
\begin{tabular*}{\textwidth}{@{\extracolsep{\fill}} lcccccc}
 \hline
 $\phi$ & $p$ & S & B$_{BL}$ & BT & BiC & TiC \\ 
 \hline
 0 & 100 & 3.08 & 0.68 & 0.87 & {\color{red}0.65} & {\color{blue}0.66} \\
   &     & (0.20) & (0.09) & (0.08) & (0.08) & (0.08) \\
   & 200 & 4.99 & {\color{blue}0.74} & 0.92 & {\color{red}0.70} & {\color{red}0.70} \\
   &     & (0.23) & (0.13) & (0.09) & (0.07) & (0.08) \\
   & 500 & 9.82 & 0.85 & 1.00 & {\color{blue}0.76} & {\color{red}0.75} \\
   &     & (0.28) & (0.16) & (0.09) & (0.09) & (0.08) \\
 \hline
 0.5 & 100 & 4.76 & 0.94 & 1.00 & {\color{blue}0.83} & {\color{red}0.82} \\
   &     & (0.42) & (0.23) & (0.13) & (0.16) & (0.15) \\
   & 200 & 8.37 & 1.09 & 1.10 & {\color{blue}0.90} & {\color{red}0.89} \\
   &     & (0.51) & (0.29) & (0.14) & (0.16) & (0.15) \\
   & 500 & 18.24 & 1.42 & 1.25 & {\color{blue}0.98} & {\color{red}0.97} \\
   &     & (0.78) & (0.45) & (0.16) & (0.15) & (0.15) \\
 \hline
\end{tabular*}}
\begin{tabnote}
S, sample covariance matrix; B$_{BL}$, banding estimator \citep{Bickel2008}; BT, block thresholding estimator \citep{TonyCai2012}; BiC and TiC, the proposed banding and tapering estimators. Smallest and second-smallest mean losses are highlighted in red and blue, respectively. Results are based on 500 simulations.
\end{tabnote}
\label{tab:4.1.3}
\end{table}

\subsection{The Toeplitz case}\label{sec:5.2}

We denote the Toeplitz banding and tapering estimators based on \eqref{BiC.T} by BiC$_t$ and TiC$_t$, respectively. We use model~\eqref{sim model} with the following four Toeplitz covariance structures.

\begin{description}
\item[Case T1 (ARMA(1,1)).] Across coordinates, $\varepsilon_{t,i}=0.8\varepsilon_{t,i-1}+\delta_{t,i}-0.3\delta_{t,i-1}$, with i.i.d.\ Gaussian $\delta_{t,i}$ scaled so that $\operatorname{var}(\varepsilon_{t,i})=1-\phi^2$.
\item[Case T2 (MA(1)).] Set $\varepsilon_{t,i}=\delta_{t,i}+0.5\delta_{t,i-1}$, where the $\delta_{t,i}$ are i.i.d.\ Gaussian with variance chosen so that $\operatorname{var}(\varepsilon_{t,i})=1-\phi^2$.
\item[Case T3 (Polynomial decay).] Let $\mathbf{B}=(b_{|i-j|})$ with $b_0=1$ and $b_m=\rho m^{-(\alpha+1)}$ for $m\geq1$, where $\rho=0.6$ and $\alpha=2.1$. Set $\bm{\Sigma}=\mathbf{B}+\max\{0,-1.01\lambda_{\min}(\mathbf{B})\}\mathbf{I}$.
\item[Case T4 (Spectral density).] Following \citet{Klockmann2024}, we take the Toeplitz matrix induced by $f(x)=1.44\{|\sin(x+0.5\pi)|^{1.7}+0.45\}$.
\end{description}

We consider $(n,p)=(1,500),(50,100),(100,500)$, with $\phi\in\{0,0.5\}$ when $n>1$, and again average the operator norm loss over 500 replications.
We write T for the Toeplitz estimator $\tilde{\bm{\Sigma}}$
formed from the diagonal averages in \eqref{sample covariance refinement}.
We compare BiC$_t$ and TiC$_t$ with T and the spectral density
estimators of \citet{Klockmann2024}
with smoothing parameters selected by maximum likelihood (KK-ML) or generalized cross-validation (KK-GCV). For $n=1$, we also include the banding estimator of \citet{Wu2009} (B$_{WP}$).

For BiC$_t$ and TiC$_t$, we set $\tilde K_{n,p}=30$ and minimize \eqref{frobenius risk} over the grid $\{10,12,\ldots,20,\allowbreak 25,30,\ldots,50,\allowbreak 75,100,\allowbreak 150,200,250\}$. For $n>1$, we split the observations as in $\S$\,\ref{sec:5.1}. 
When $n=1$ and $p=500$, we use the first 250 entries of the single
observed vector for training and the remaining 250 for validation. For KK-ML and KK-GCV, the binning parameter is $v=0.8$ and the penalty order is $q=2$. For B$_{WP}$, the maximum bandwidth is $K=30$ and the subseries length is $b=40$.

In Tables~\ref{tab:4.2.1}--\ref{tab:4.2.4}, BiC$_t$ attained the smallest mean loss in 13 of the 16 settings with $n>1$, including ties.
TiC$_t$ attained the minimum in all four settings with $n>1$ in Case T2 and in both settings with $n=100$ in Case T4.
With one realization, B$_{WP}$ had the smallest mean loss in Cases T1--T3, tying with KK-GCV in T1, and KK-ML had the smallest mean loss in T4.
Under slower polynomial decay, BiC$_t$ had the smallest mean loss in all four settings with $n>1$ when the KK estimators used the same $v=0.8$ and $q=2$ as in Cases T1--T4 (see $\S$\,\ref{sec:S add sim 2} of the Supplementary Material).

\begin{table}
\tbl{Means and standard errors (in parentheses) of operator norm losses for six estimators in Case T1}
{\small
\begin{tabular*}{\textwidth}{@{\extracolsep{\fill}} lcccccccc}
 \hline
 $\phi$ & $n$ & $p$ & T & KK-ML & KK-GCV & B$_{WP}$ & BiC$_t$ & TiC$_t$ \\ 
 \hline
 --- & 1 & 500 & 21.21 & {\color{blue}2.65} & {\color{red}2.55} & {\color{red}2.55} & 2.70 & 2.68 \\
     &   &     & (9.04) & (1.09) & (1.23) & (0.90) & (1.34) & (1.30) \\[2pt]
 \hline
 0 & 50 & 100 & 1.88 & 1.64 & 1.62 & --- & {\color{red}1.01} & {\color{blue}1.10} \\
   &    &     & (0.59) & (0.51) & (0.56) & & (0.49) & (0.54) \\[2pt]
   & 100 & 500 & 1.84 & {\color{blue}0.45} & 0.56 & --- & {\color{red}0.40} & 0.46 \\
   &     &     & (0.35) & (0.21) & (0.24) & & (0.19) & (0.22) \\
 \hline
 0.5 & 50 & 100 & 2.36 & 1.86 & 1.82 & --- & {\color{red}1.31} & {\color{blue}1.40} \\
     &    &     & (0.71) & (0.59) & (0.67) & & (0.68) & (0.71) \\[2pt]
     & 100 & 500 & 2.36 & {\color{blue}0.55} & 0.66 & --- & {\color{red}0.54} & 0.59 \\
     &     &     & (0.48) & (0.25) & (0.28) & & (0.24) & (0.27) \\
 \hline
\end{tabular*}}
\begin{tabnote}
T, Toeplitz covariance estimator $\tilde{\bm{\Sigma}}$; KK-ML and KK-GCV, spectral density-based estimators \citep{Klockmann2024} with smoothing parameters selected by maximum likelihood and generalized cross-validation, respectively; B$_{WP}$, banding estimator \citep{Wu2009} designed for $n=1$; BiC$_t$ and TiC$_t$, the proposed banding and tapering estimators. Dashes indicate that the method or setting is not applicable. Smallest and second-smallest mean losses are highlighted in red and blue, respectively. Results are based on 500 simulations.
\end{tabnote}
\label{tab:4.2.1}
\end{table}

\begin{table}
\tbl{Means and standard errors (in parentheses) of operator norm losses for six estimators in Case T2}
{\small
\begin{tabular*}{\textwidth}{@{\extracolsep{\fill}} lcccccccc}
 \hline
 $\phi$ & $n$ & $p$ & T & KK-ML & KK-GCV & B$_{WP}$ & BiC$_t$ & TiC$_t$ \\ 
 \hline
 --- & 1 & 500 & 9.06 & 0.30 & 0.31 & {\color{red}0.15} & 0.18 & {\color{blue}0.17} \\
     &   &     & (2.27) & (0.16) & (0.20) & (0.11) & (0.18) & (0.16) \\[2pt]
 \hline
 0 & 50 & 100 & 0.71 & {\color{blue}0.12} & {\color{blue}0.12} & --- & {\color{red}0.06} & {\color{red}0.06} \\
   &    &     & (0.12) & (0.05) & (0.06) & & (0.04) & (0.04) \\[2pt]
   & 100 & 500 & 0.61 & 0.05 & {\color{blue}0.04} & --- & {\color{red}0.02} & {\color{red}0.02} \\
   &     &     & (0.07) & (0.02) & (0.02) & & (0.02) & (0.01) \\
 \hline
 0.5 & 50 & 100 & 0.89 & 0.15 & 0.14 & --- & {\color{blue}0.13} & {\color{red}0.12} \\
     &    &     & (0.16) & (0.07) & (0.07) & & (0.07) & (0.06) \\[2pt]
     & 100 & 500 & 0.78 & {\color{blue}0.06} & {\color{red}0.05} & --- & {\color{blue}0.06} & {\color{red}0.05} \\
     &     &     & (0.10) & (0.02) & (0.02) & & (0.02) & (0.02) \\
 \hline
\end{tabular*}}
\begin{tabnote}
T, Toeplitz covariance estimator $\tilde{\bm{\Sigma}}$; KK-ML and KK-GCV, spectral density-based estimators \citep{Klockmann2024} with smoothing parameters selected by maximum likelihood and generalized cross-validation, respectively; B$_{WP}$, banding estimator \citep{Wu2009} designed for $n=1$; BiC$_t$ and TiC$_t$, the proposed banding and tapering estimators. Dashes indicate that the method or setting is not applicable. Smallest and second-smallest mean losses are highlighted in red and blue, respectively. Results are based on 500 simulations.
\end{tabnote}
\label{tab:4.2.2}
\end{table}

\begin{table}
\tbl{Means and standard errors (in parentheses) of operator norm losses for six estimators in Case T3}
{\small
\begin{tabular*}{\textwidth}{@{\extracolsep{\fill}} lcccccccc}
 \hline
 $\phi$ & $n$ & $p$ & T & KK-ML & KK-GCV & B$_{WP}$ & BiC$_t$ & TiC$_t$ \\ 
 \hline
 --- & 1 & 500 & 12.11 & 0.69 & 0.81 & {\color{red}0.33} & 0.45 & {\color{blue}0.35} \\
     &   &     & (3.28) & (0.33) & (0.41) & (0.14) & (0.39) & (0.21) \\[2pt]
 \hline
 0 & 50 & 100 & 0.92 & {\color{blue}0.24} & 0.26 & --- & {\color{red}0.23} & 0.26 \\
   &    &     & (0.17) & (0.09) & (0.10) & & (0.09) & (0.07) \\[2pt]
   & 100 & 500 & 0.81 & 0.15 & 0.15 & --- & {\color{red}0.10} & {\color{blue}0.13} \\
   &     &     & (0.11) & (0.04) & (0.04) & & (0.03) & (0.05) \\
 \hline
 0.5 & 50 & 100 & 1.15 & {\color{red}0.29} & {\color{blue}0.32} & --- & 0.33 & 0.34 \\
     &    &     & (0.23) & (0.11) & (0.14) & & (0.13) & (0.10) \\[2pt]
     & 100 & 500 & 1.02 & {\color{blue}0.18} & {\color{blue}0.18} & --- & {\color{red}0.15} & {\color{blue}0.18} \\
     &     &     & (0.13) & (0.05) & (0.05) & & (0.05) & (0.06) \\
 \hline
\end{tabular*}}
\begin{tabnote}
T, Toeplitz covariance estimator $\tilde{\bm{\Sigma}}$; KK-ML and KK-GCV, spectral density-based estimators \citep{Klockmann2024} with smoothing parameters selected by maximum likelihood and generalized cross-validation, respectively; B$_{WP}$, banding estimator \citep{Wu2009} designed for $n=1$; BiC$_t$ and TiC$_t$, the proposed banding and tapering estimators. Dashes indicate that the method or setting is not applicable. Smallest and second-smallest mean losses are highlighted in red and blue, respectively. Results are based on 500 simulations.
\end{tabnote}
\label{tab:4.2.3}
\end{table}

\begin{table}
\tbl{Means and standard errors (in parentheses) of operator norm losses for six estimators in Case T4}
{\small
\begin{tabular*}{\textwidth}{@{\extracolsep{\fill}} lcccccccc}
 \hline
 $\phi$ & $n$ & $p$ & T & KK-ML & KK-GCV & B$_{WP}$ & BiC$_t$ & TiC$_t$ \\ 
 \hline
 --- & 1 & 500 & 11.21 & {\color{red}0.47} & 0.53 & 0.57 & {\color{blue}0.51} & 0.65 \\
     &   &     & (2.67) & (0.23) & (0.28) & (0.26) & (0.31) & (0.25) \\[2pt]
 \hline
 0 & 50 & 100 & 0.87 & {\color{blue}0.20} & {\color{blue}0.20} & --- & {\color{red}0.12} & 0.29 \\
   &    &     & (0.15) & (0.08) & (0.09) & & (0.05) & (0.07) \\[2pt]
   & 100 & 500 & 0.73 & 0.10 & {\color{blue}0.09} & --- & {\color{red}0.06} & {\color{red}0.06} \\
   &     &     & (0.08) & (0.04) & (0.04) & & (0.01) & (0.01) \\
 \hline
 0.5 & 50 & 100 & 1.07 & {\color{blue}0.22} & {\color{blue}0.22} & --- & {\color{red}0.20} & 0.33 \\
     &    &     & (0.20) & (0.08) & (0.10) & & (0.09) & (0.10) \\[2pt]
     & 100 & 500 & 0.94 & 0.11 & {\color{blue}0.10} & --- & {\color{red}0.09} & {\color{red}0.09} \\
     &     &     & (0.13) & (0.04) & (0.05) & & (0.02) & (0.02) \\
 \hline
\end{tabular*}}
\begin{tabnote}
T, Toeplitz covariance estimator $\tilde{\bm{\Sigma}}$; KK-ML and KK-GCV, spectral density-based estimators \citep{Klockmann2024} with smoothing parameters selected by maximum likelihood and generalized cross-validation, respectively; B$_{WP}$, banding estimator \citep{Wu2009} designed for $n=1$; BiC$_t$ and TiC$_t$, the proposed banding and tapering estimators. Dashes indicate that the method or setting is not applicable. Smallest and second-smallest mean losses are highlighted in red and blue, respectively. Results are based on 500 simulations.
\end{tabnote}
\label{tab:4.2.4}
\end{table}

\section{Real data analysis}\label{sec:6}

\subsection{Forecasting gridded temperature anomalies}\label{sec:6.1}

We use the National Oceanic and Atmospheric Administration's monthly land--ocean surface temperature anomalies, previously studied by \citet{Shen2017}, \citet{Gu2020} and \citet{Zhang2022a}. The data cover January 1850 to June 2023 on a $5^\circ \times 5^\circ$ grid and are recorded in degrees Celsius. We analyse the 600 months from July 1973 to June 2023. The data are available at \texttt{https://www.ncei.noaa.gov/access/monitoring/global-temperature-anomalies/grid}.

\begin{figure}
  \centering
  \subfloat{\includegraphics[scale=0.25]{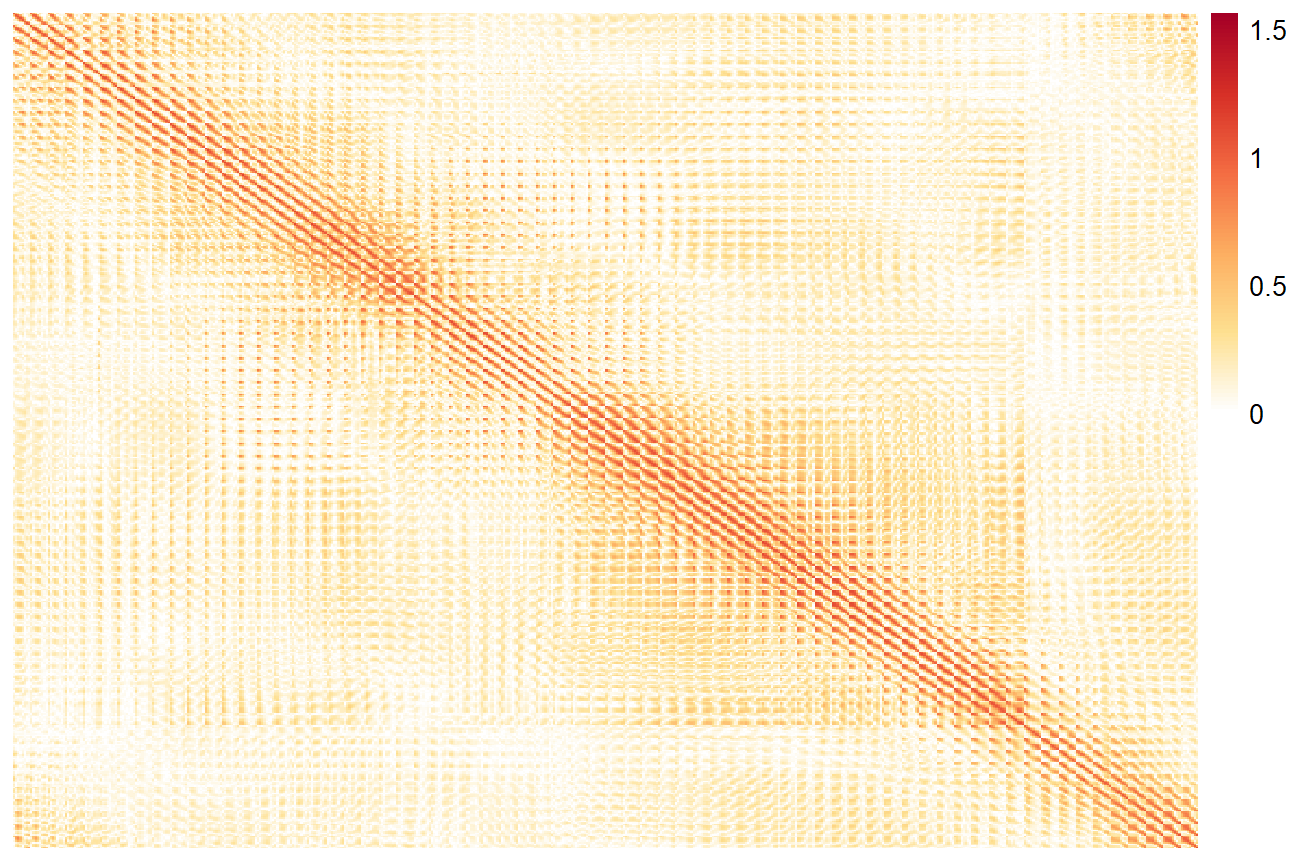}}
  \hspace{0.5cm}
  \subfloat{\includegraphics[scale=0.25]{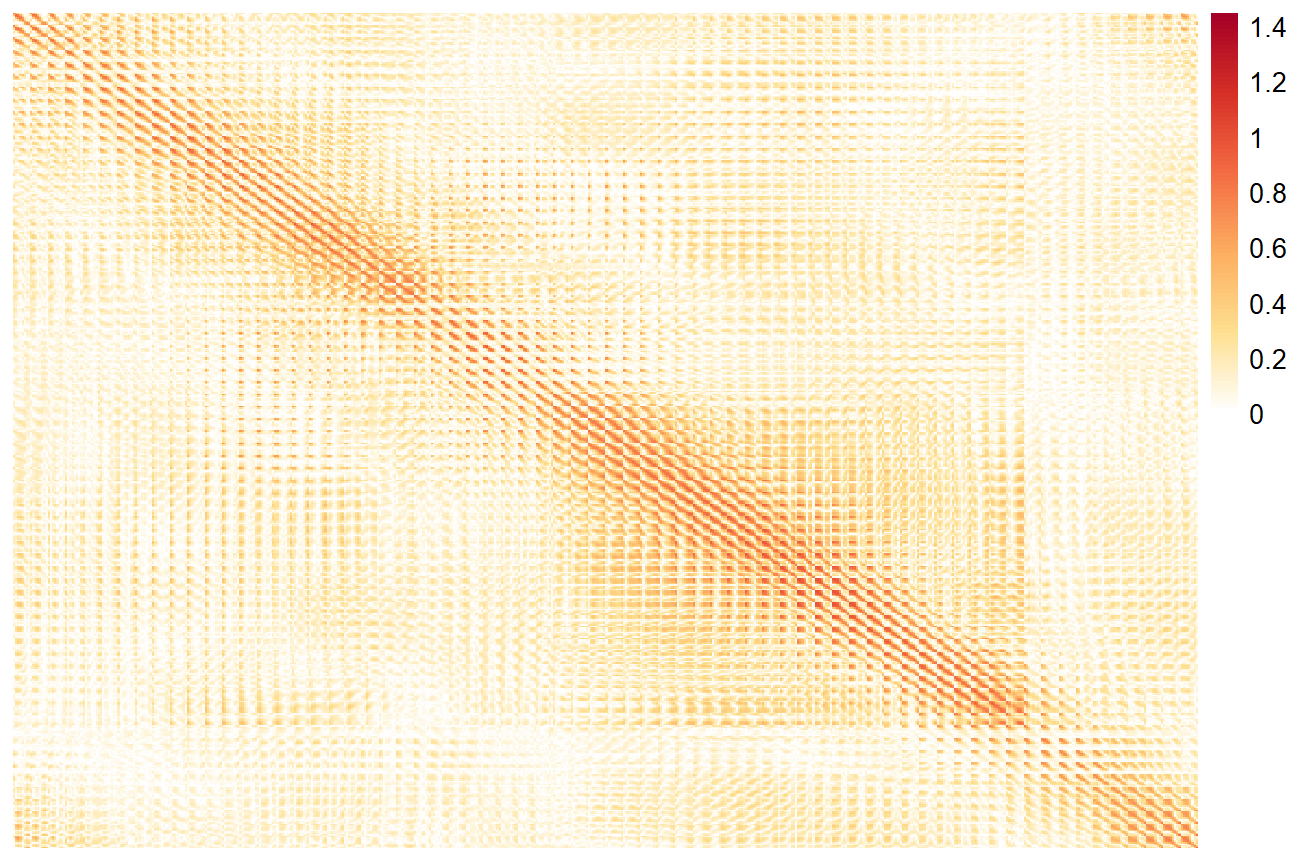}}\\
  \subfloat{\includegraphics[scale=0.25]{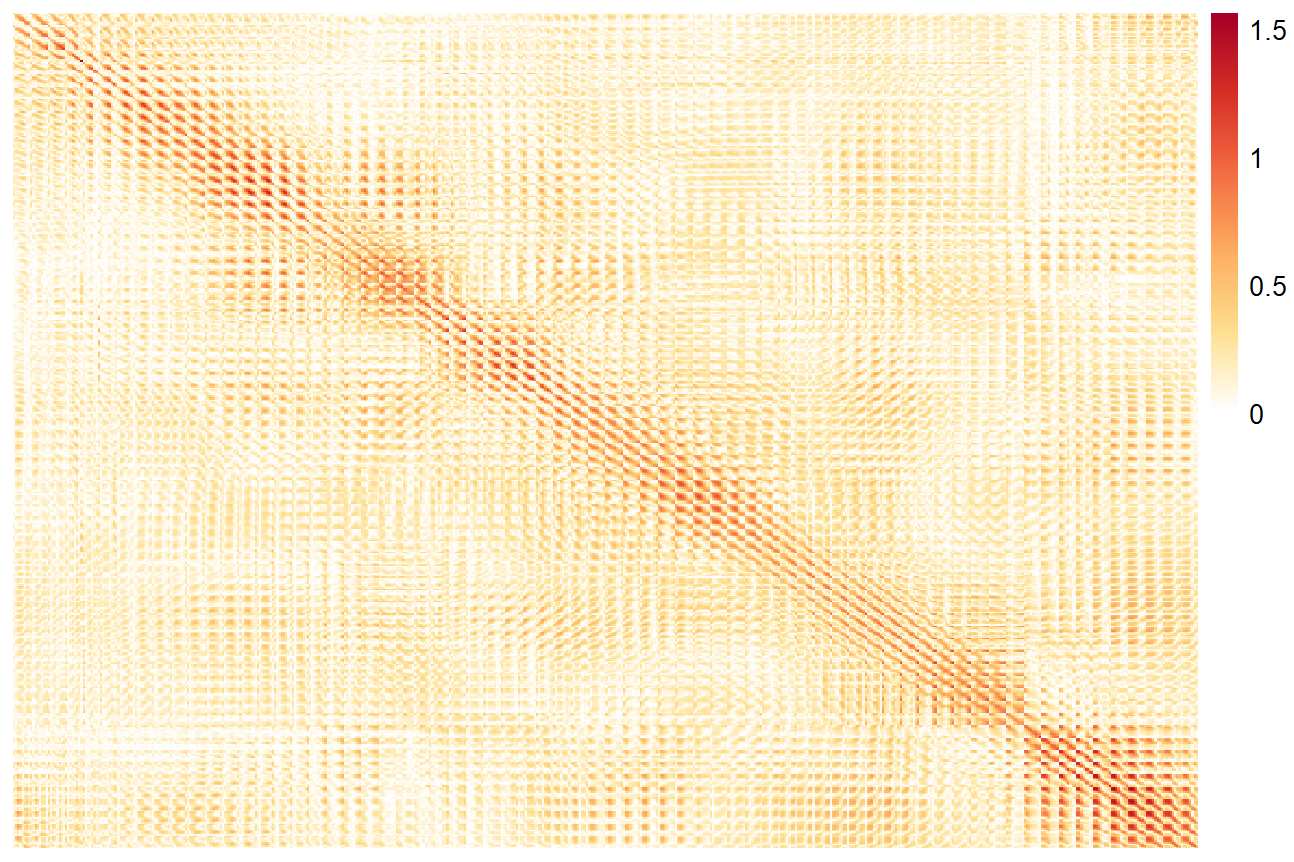}}
  \hspace{0.5cm}
  \subfloat{\includegraphics[scale=0.25]{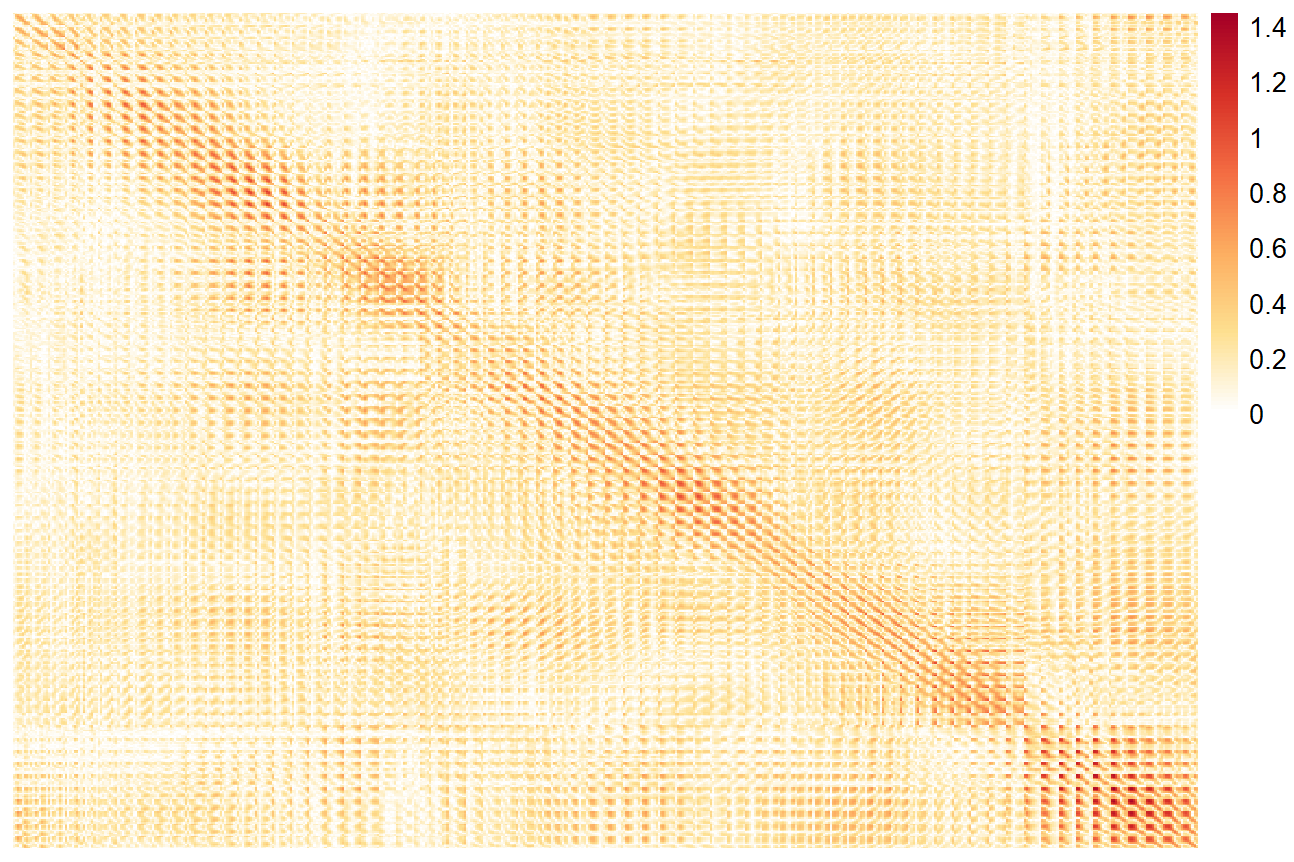}}
  \caption{Heat maps of absolute values of the sample covariance matrices (left) and the lag-1 sample autocovariance matrices
   (right) for the $20^\circ$S--$60^\circ$S band; top and bottom rows represent the training and testing sets, respectively.\label{fig6.1.3}}
\end{figure}

Following \citet{Zhang2022a}, we detrend each grid-cell series.
We then standardize each series to limit the influence of highly variable cells.
To exploit the bandable covariance structure, we use regional grids in three latitude bands, $20^\circ$S--$60^\circ$S, $20^\circ$S--$20^\circ$N and $20^\circ$N--$60^\circ$N.
Within each band, we stack the columns of the $8 \times 68$ latitude-by-longitude matrix $\mathbf{W}_t$ to obtain $\mathbf{x}_t=\mathrm{vec}(\mathbf{W}_t)$, with $p=544$ and $\bm{\Sigma}=\mathrm{cov}(\mathbf{x}_t)$.
On the full grid, neighbouring cells across the $0^\circ$ meridian can give rise to large covariances far from the diagonal.
To favour bandability, we therefore restrict longitude to $0^\circ$--$340^\circ$E (Fig.~\ref{fig6.1.3}).
We report results for the southern band here and for the other two in $\S$\,\ref{sec:S7.1} of the Supplementary Material.

We compare one-step-ahead forecasts based on the sample covariance S and the regularized estimators B$_{BL}$, BT, BiC and TiC from $\S$\,\ref{sec:5.1}. We use the first $n=480$ months for training and evaluate forecasts over the remaining 120 by the root mean squared prediction error (RMSPE)
$$\text{RMSPE} = \left({\frac{1}{120p} \sum_{t=480}^{599} \lVert\mathbf{x}_{t+1} - \hat{\mathbf{x}}_{t+1}\rVert^2}\right)^{1/2},$$
where $\hat{\mathbf{x}}_{t+1}=\hat{\mathbf{A}}\mathbf{x}_t$ is the first-order vector autoregressive predictor, with $\hat{\mathbf{A}}=\hat{\bm{\Gamma}}_1\hat{\bm{\Sigma}}^{-1}$. Using the sample lag-1 autocovariance and covariance matrices $\hat{\bm{\Gamma}}_1$ and $\hat{\bm{\Sigma}}$ gives the ordinary least squares (OLS) predictor S. We use the Moore--Penrose inverse when $\hat{\bm{\Sigma}}$ is singular and name each predictor after its covariance estimator.

The sample covariance and lag-1 sample autocovariance show similar bandable patterns, although the latter need not be symmetric (Fig.~\ref{fig6.1.3}). For B$_{BL}$, BiC and TiC, we apply each method's selected bandwidth to both matrices. For BT we use the same threshold $\lambda_0$ for both. Across the regularized methods, this generally improved forecasts over using the unregularized lag-1 sample autocovariance.
$\S$\,\ref{sec:S band taper predictor} of the Supplementary Material
gives convergence rates for the estimated coefficients of the banded
and tapered predictors used here and in $\S$\,\ref{sec:6.2}.

For BiC and TiC, we set $K_n=\lfloor 1.5n/\log n\rfloor=116$. For B$_{BL}$, we select the bandwidth from $\{0,1,\ldots,116\}$ using 50 random splits. All other settings follow $\S$\,\ref{sec:5.1}.

In the southern band, BiC had the lowest RMSPE, followed by TiC, and all four regularized predictors improved on S (Table~\ref{tab:6.1.1}). Results for the other two bands suggest that when the lag-1 sample autocovariance is irregular and less bandable, the rankings of the regularized methods vary and some can perform worse than S.

Direct estimation of the precision matrix $\bm{\Omega}=\bm{\Sigma}^{-1}$ by Cholesky banding \citep{Bickel2008}, ACLIME \citep{TonyACLIME2016} or local cropping \citep{Liu2020} generally did not improve forecasts over inverting a regularized covariance estimate ($\S$\,\ref{sec:S alter precision} of the Supplementary Material).

\begin{table}
\tbl{RMSPE for temperature anomaly forecasts over the $20^\circ$S--$60^\circ$S band}
{\small
\begin{tabular*}{\textwidth}{@{\extracolsep{\fill}} ccccc}
 \hline
 S & B$_{BL}$ & BT & BiC & TiC \\
 \hline
  2.49 & 2.34 & 1.38 & {\color{red}0.85} & {\color{blue}1.26}  \\
 \hline
\end{tabular*}}
\begin{tabnote}
Each column gives the RMSPE of the predictor constructed from the corresponding estimator: S, sample covariance matrix; B$_{BL}$, banding estimator \citep{Bickel2008}; BT, block thresholding estimator \citep{TonyCai2012}; BiC and TiC, the proposed banding and tapering estimators. Smallest and second-smallest RMSPE values are highlighted in red and blue, respectively.
\end{tabnote}
\label{tab:6.1.1}
\end{table}

\subsection{Forecasting the Niño 3.4 sea surface temperature index}\label{sec:6.2}

\begin{figure}
  \centering
  \subfloat{\includegraphics[scale=0.28]{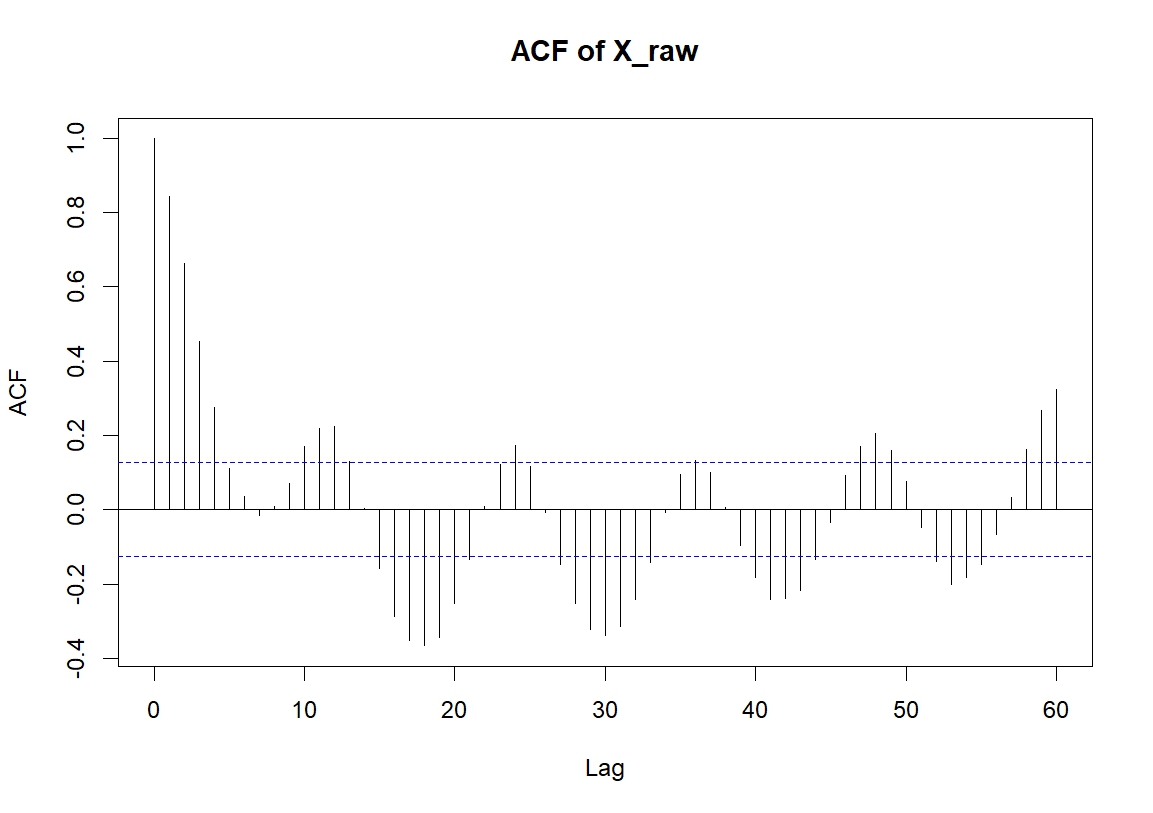}}
  \hspace{2cm}
  \subfloat{\includegraphics[scale=0.28]{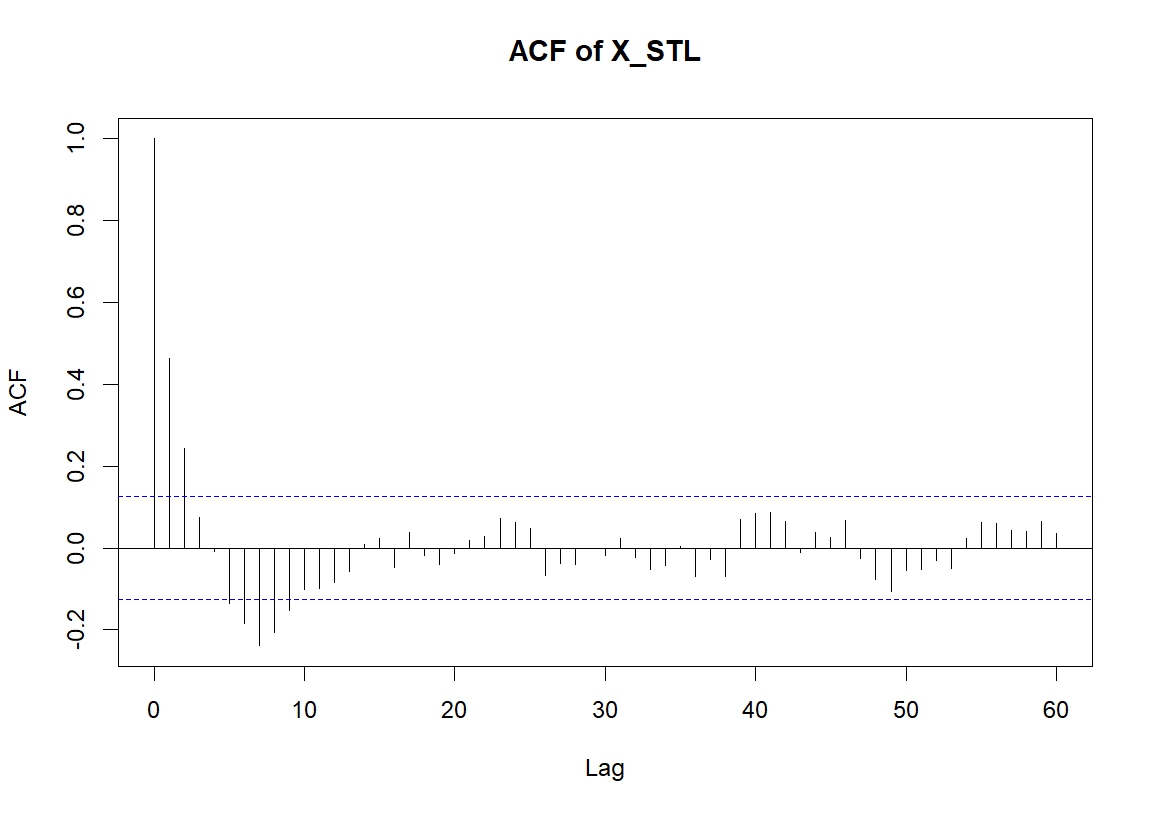}}
  \caption{Sample ACF plots for the raw training data (left) and the processed data after STL decomposition (right).\label{fig6.2.1}}
\end{figure}

The Niño 3.4 sea surface temperature (SST) index, previously studied by \citet{Bickel2011}, is measured in degrees Celsius over the equatorial Pacific ($5^\circ$S--$5^\circ$N, $170^\circ$W--$120^\circ$W). Of the 598 monthly observations from January 1950 to October 1999, we use the first $p=240$ (20 years) for training and the remaining 358 to evaluate one-step-ahead forecasts. The sample autocovariance of the raw training data shows little evidence of the bandable structure considered in \eqref{Toeplitz class 1} and \eqref{Toeplitz class 2}, so we remove the trend and seasonal component by STL \citep{Cleveland1990}. Figure~\ref{fig6.2.1} shows the sample autocorrelation function (ACF) before and after decomposition.

We apply T, KK, B$_{WP}$, BiC$_t$ and TiC$_t$ from $\S$\,\ref{sec:5.2} and the banding estimator B$_{BG}$ of \citet{Bickel2011} to the residuals $y_t^{(r)}$. For each method $\mathcal{M}$, the residual forecast is $\hat{y}_{t+1}^{(r)}=\hat{\mathbf{a}}_p^\T \mathbf{y}_t^{(r)}$, where $\mathbf{y}_t^{(r)}=(y_t^{(r)},\ldots,y_{t-p+1}^{(r)})^\T$. The coefficients solve the Yule--Walker equations $\tilde{\bm{\Sigma}}_{\mathcal{M}}\hat{\mathbf{a}}_p=\tilde{\bm{\gamma}}_{\mathcal{M}}$ \citep{Wu2009}, using the sample autocovariance matrix and vector for T and their regularized estimates for the other methods. We add the estimated trend and seasonal components to the residual forecast to obtain $\hat{y}_{t+1}$.
We evaluate forecasts by the mean squared prediction error (MSPE)
\begin{equation*}
\text{MSPE} = \frac{1}{358} \sum_{t=240}^{597} (y_{t+1} - \hat{y}_{t+1})^2.
\end{equation*}

Tuning parameters follow $\S$\,\ref{sec:5.2} for KK, B$_{WP}$, BiC$_t$ and TiC$_t$. For B$_{BG}$, we select the bandwidth from $\{0,1,\ldots,30\}$ by the cross-validation procedure of \citet{Bickel2011}.

TiC$_t$ had the lowest MSPE, close to those of KK-ML and KK-GCV (Table~\ref{tab:6.2.1}). BiC$_t$ and B$_{WP}$ also performed competitively. The bandwidths near 8 selected by BiC$_t$, TiC$_t$ and B$_{WP}$ are consistent with the residual ACF in Fig.~\ref{fig6.2.1}. The larger bandwidth selected by B$_{BG}$ may explain its higher MSPE.

\begin{table}
\tbl{One-step-ahead MSPE and selected bandwidths for the Niño 3.4 dataset}
{\small
\begin{tabular*}{\textwidth}{@{\extracolsep{\fill}} lccccccc}
 \hline
 Measure & T & KK-ML & KK-GCV & B$_{WP}$ & B$_{BG}$ & $\text{BiC}_t$ & $\text{TiC}_t$ \\
 \hline
 MSPE      & 4589.55 & {\color{blue}0.61} & 0.62 & 0.87 & 2.72 & 0.69 & {\color{red}0.60} \\[2pt]
 Bandwidth & 239     & ---                & ---  & 8    & 26   & 7    & 8                \\
 \hline
\end{tabular*}}
\begin{tabnote}
T, Toeplitz covariance estimator $\tilde{\bm{\Sigma}}$; KK-ML and KK-GCV, spectral density-based estimators \citep{Klockmann2024} with smoothing parameters selected by maximum likelihood and generalized cross-validation, respectively; B$_{WP}$, banding estimator \citep{Wu2009}; B$_{BG}$, banding estimator \citep{Bickel2011}; $\text{BiC}_t$ and $\text{TiC}_t$, the proposed banding and tapering estimators. Dashes indicate that bandwidth is not defined for the method. Smallest and second-smallest MSPE values are highlighted in red and blue, respectively.
\end{tabnote}
\label{tab:6.2.1}
\end{table}

\section*{Supplementary material}
\label{SM}
The Supplementary Material includes the proofs of Theorems \ref{th.B}--\ref{th.T.inv}, Lemmas \ref{lm.3.1} and \ref{lm.T.1}, and \eqref{pr.B.1}. Further discussion comparing adaptive bandwidth selection under the operator and Frobenius norms, as well as details related to constants in (A1), is provided. 
It also presents additional simulations for $\S$\,\ref{sec:5.1} and $\S$\,\ref{sec:5.2}, establishes the theoretical properties of the predictors introduced in $\S$\,\ref{sec:6.1} and $\S$\,\ref{sec:6.2}, and provides further numerical results to complement the analysis in $\S$\,\ref{sec:6.1}.




\bibliographystyle{biometrika}
\bibliography{HDCE2}

@article{Zhang2022a,
   author = {Yichi Zhang and Weining Shen and Dehan Kong},
   doi = {10.1080/01621459.2022.2068419},
   issn = {1537274X},
   issue = {0},
   journal = {Journal of the American Statistical Association},
   pages = {2620-2631},
   publisher = {Taylor & Francis},
   title = {Covariance Estimation for Matrix-valued Data},
   volume = {118},
   url = {https://doi.org/10.1080/01621459.2022.2068419},
   year = {2023}
}

@article{Liu2020,
   author = {Yu Liu and Zhao Ren},
   issue = {4},
   journal = {The Annals of Statistics},
   pages = {2428-2454},
   title = {Minimax estimation of large precision matrices with bandable {C}holesky factor},
   volume = {48},
   year = {2020}
}

@article{SunChenQiu2026,
  author  = {Sun, Hao-Xuan and Chen, Song Xi and Qiu, Yumou},
  title   = {Localization Estimator for High-Dimensional Tensor
             Covariance Matrices},
  journal = {The Annals of Statistics},
  year    = {2026},
  note    = {To appear}
}

@article{buhlmann2006boosting,
  author = {B{\"u}hlmann, Peter},
  title = {BOOSTING FOR HIGH-DIMENSIONAL LINEAR MODELS},
  journal = {The Annals of Statistics},
  year = {2006},
  volume = {34},
  number = {2},
  pages = {559--583},
  doi = {10.1214/009053606000000092},
  publisher = {Institute of Mathematical Statistics}
}

@article{Ziemann2025,
   author = {I. Ziemann},
   title = {An Elementary Proof of the {H}anson--{W}right Inequality},
   journal = {arXiv preprint arXiv:2509.00881},
   year = {2025}
}

@book{Vershynin2018,
   author = {R. Vershynin},
   doi = {10.1017/9781108231596},
   publisher = {Cambridge University Press, Cambridge},
   title = {High-Dimensional Probability: An Introduction with Applications in Data Science},
   year = {2018}
}

@article{Zhu2025,
   author = {Xuehu Zhu and Jian Guo and Xu Guo and Lixing Zhu and Jiasen Zheng},
   issue = {1},
   journal = {Statistica Sinica},
   pages = {1-21},
   title = {Bandwidth selection for large covariance and precision matrices},
   volume = {35},
   year = {2025}
}

@article{Guo2016,
   author = {Shaojun Guo and Yazhen Wang and Qiwei Yao},
   issue = {4},
   journal = {Biometrika},
   pages = {889-903},
   title = {High-dimensional and banded vector autoregressions},
   volume = {103},
   year = {2016},
   doi = {10.1093/biomet/asw046}
}

@book{DL1993,
   author = {R. A. DeVore and G. G. Lorentz},
   title = {Constructive Approximation},
   year = {1993},
   publisher = {Springer-Verlag},
   address = {Berlin},
   note = {Chapter 4, Section 2}
}

@article{Lepskii1991,
   author = {O. V. Lepskii},
   issue = {4},
   journal = {Theory of Probability \& Its Applications},
   pages = {645-659},
   title = {Asymptotically minimax adaptive estimation. {I}. {U}pper bounds. {O}ptimally adaptive
estimates},
   volume = {36},
   year = {1991}
}

@article{Yang2021,
   author = {Yihe Yang and Jie Zhou and Jianxin Pan},
   doi = {10.1016/j.jmva.2021.104739},
   issn = {0047-259X},
   journal = {Journal of Multivariate Analysis},
   pages = {104739},
   publisher = {Elsevier Inc.},
   title = {Estimation and optimal structure selection of high-dimensional {T}oeplitz covariance matrix},
   volume = {184},
   url = {https://doi.org/10.1016/j.jmva.2021.104739},
   year = {2021}
}

@article{Gu2020,
   author = {Mengyang Gu and Weining Shen},
   issn = {15337928},
   journal = {Journal of Machine Learning Research},
   pages = {1-41},
   title = {Generalized probabilistic principal component analysis of correlated data},
   volume = {21},
   year = {2020}
}

@article{Bien2019,
   author = {Jacob Bien},
   doi = {10.1080/01621459.2018.1442720},
   issn = {1537274X},
   issue = {526},
   journal = {Journal of the American Statistical Association},
   pages = {782-792},
   title = {Graph-guided banding of the covariance matrix},
   volume = {114},
   url = {https://doi.org/10.1080/01621459.2018.1442720},
   year = {2019}
}

@article{Qiu2019,
   author = {Yumou Qiu and Janaka S.S. Liyanage},
   doi = {10.1111/biom.13048},
   issn = {15410420},
   issue = {3},
   journal = {Biometrics},
   pages = {895-905},
   pmid = {30820943},
   title = {Threshold selection for covariance estimation},
   volume = {75},
   year = {2019}
}

@article{Shu2019,
   author = {Hai Shu and Bin Nan},
   doi = {10.1214/18-AOS1716},
   issn = {00905364},
   issue = {3},
   journal = {Annals of Statistics},
   month = {6},
   pages = {1321-1350},
   publisher = {Institute of Mathematical Statistics},
   title = {Estimation of large covariance and precision matrices from temporally dependent observations},
   volume = {47},
   year = {2019}
}

@article{Donoho2018,
   author = {David Donoho and Matan Gavish and Iain Johnstone},
   doi = {10.1214/17-AOS1601},
   issn = {00905364},
   issue = {4},
   journal = {Annals of Statistics},
   pages = {1742-1778},
   title = {Optimal shrinkage of eigenvalues in the spiked covariance model},
   volume = {46},
   year = {2018}
}

@book{Shen2017,
   author = {S.S.P Shen},
   publisher = {San Diego: San Diego State University},
   title = {R Programming for Climate Data Analysis and Visualization: Computing and plotting for NOAA data applications (1st rev ed.)},
   year = {2017}
}

@article{Bien2016,
   author = {Jacob Bien and Florentina Bunea and Luo Xiao},
   doi = {10.1080/01621459.2015.1058265},
   issn = {1537274X},
   issue = {514},
   journal = {Journal of the American Statistical Association},
   pages = {834-845},
   publisher = {Taylor & Francis},
   title = {Convex banding of the covariance matrix},
   volume = {111},
   url = {http://dx.doi.org/10.1080/01621459.2015.1058265},
   year = {2016}
}

@article{TonyCai2016,
   author = {T. Tony Cai and Zhao Ren and Harrison H. Zhou},
   doi = {10.1214/15-EJS1081},
   issn = {19357524},
   issue = {1},
   journal = {Electronic Journal of Statistics},
   pages = {1-59},
   title = {Estimating structured high-dimensional covariance and precision matrices: Optimal rates and adaptive estimation},
   volume = {10},
   year = {2016}
}

@article{Li2016,
   author = {Danning Li and Hui Zou},
   doi = {10.1109/TIT.2016.2530090},
   issn = {00189448},
   issue = {4},
   journal = {IEEE Transactions on Information Theory},
   month = {4},
   pages = {2153-2169},
   publisher = {Institute of Electrical and Electronics Engineers Inc.},
   title = {{SURE} information criteria for large covariance matrix estimation and their asymptotic properties},
   volume = {62},
   year = {2016}
}

@article{Qiu2015,
   author = {Yumou Qiu and Song Xi Chen},
   doi = {10.1080/01621459.2014.950375},
   issn = {1537274X},
   issue = {511},
   journal = {Journal of the American Statistical Association},
   pages = {1160-1174},
   title = {Bandwidth selection for high-dimensional covariance matrix estimation},
   volume = {110},
   year = {2015}
}

@article{Cai2015,
   author = {Tony Cai and Zongming Ma and Yihong Wu},
   doi = {10.1007/s00440-014-0562-z},
   issn = {01788051},
   issue = {3-4},
   journal = {Probability Theory and Related Fields},
   pages = {781-815},
   title = {Optimal estimation and rank detection for sparse spiked covariance matrices},
   volume = {161},
   year = {2015}
}

@article{Basu2015,
   author = {Sumanta Basu and George Michailidis},
   doi = {10.1214/15-AOS1315},
   isbn = {9823010102},
   issn = {00905364},
   issue = {4},
   journal = {Annals of Statistics},
   pages = {1535-1567},
   title = {Regularized estimation in sparse high-dimensional time series models},
   volume = {43},
   year = {2015}
}

@article{Xiao2014,
   author = {Luo Xiao and Florentina Bunea},
   isbn = {0090-5364},
   issn = {00905364},
   journal = {arXiv preprint arXiv:1402.0844},
   title = {On the theoretic and practical merits of the banding estimator for large covariance matrices},
   year = {2014}
}

@article{Yi2013,
   author = {Feng Yi and Hui Zou},
   doi = {10.1016/j.csda.2012.09.007},
   issn = {01679473},
   issue = {1},
   journal = {Computational Statistics and Data Analysis},
   pages = {339-351},
   publisher = {Elsevier B.V.},
   title = {{SURE}-tuned tapering estimation of large covariance matrices},
   volume = {58},
   url = {http://dx.doi.org/10.1016/j.csda.2012.09.007},
   year = {2013}
}

@article{Cai2013,
   author = {T. Tony Cai and Zhao Ren and Harrison H. Zhou},
   doi = {10.1007/s00440-012-0422-7},
   isbn = {0044001204227},
   issn = {01788051},
   issue = {1-2},
   journal = {Probability Theory and Related Fields},
   pages = {101-143},
   title = {Optimal rates of convergence for estimating {T}oeplitz covariance matrices},
   volume = {156},
   year = {2013}
}

@article{Berthet2013,
   author = {Quentin Berthet and Philippe Rigollet},
   doi = {10.1214/13-AOS1127},
   issn = {00905364},
   issue = {4},
   journal = {Annals of Statistics},
   pages = {1780-1815},
   title = {Optimal detection of sparse principal components in high dimension},
   volume = {41},
   year = {2013}
}

@book{Eldar2012,
   author = {Yonina Eldar and Gitta Kutyniok},
   isbn = {9788578110796},
   issn = {1098-6596},
   pmid = {25246403},
   publisher = {Cambridge University Press},
   title = {Compressed Sensing: Theory and Applications},
   year = {2012}
}

@article{TonyCai2012,
   author = {T. Tony Cai and Ming Yuan},
   doi = {10.1214/12-AOS999},
   issn = {00905364},
   issue = {4},
   journal = {Annals of Statistics},
   pages = {2014-2042},
   title = {Adaptive covariance matrix estimation through block thresholding},
   volume = {40},
   year = {2012}
}

@article{Cai2012,
   author = {T. Tony Cai and Harrison H. Zhou},
   doi = {10.1214/12-AOS998},
   issn = {00905364},
   issue = {5},
   journal = {Annals of Statistics},
   pages = {2389-2420},
   title = {Optimal rates of convergence for sparse covariance matrix estimation},
   volume = {40},
   year = {2012}
}

@article{Xiao2012,
   author = {Han Xiao and Wei Biao Wu},
   doi = {10.1214/11-AOS967},
   issn = {00905364},
   issue = {1},
   journal = {Annals of Statistics},
   pages = {466-493},
   title = {Covariance matrix estimation for stationary time series},
   volume = {40},
   year = {2012}
}

@article{Cai2011,
   author = {T. Tony Cai and Weidong Liu},
   doi = {10.1198/jasa.2011.tm10560},
   issn = {01621459},
   issue = {494},
   journal = {Journal of the American Statistical Association},
   pages = {672-684},
   title = {Adaptive thresholding for sparse covariance matrix estimation},
   volume = {106},
   year = {2011}
}

@article{Ing2011,
   author = {Ching-Kang Ing and Tze Leung Lai},
   doi = {10.5705/ss.2010.081},
   issn = {10170405},
   journal = {Statistica Sinica},
   pages = {1473-1513},
   title = {A stepwise regression method and consistent model selection for high-dimensional sparse linear models},
   volume = {21},
   year = {2011}
}

@article{Cai2010,
   author = {T. Tony Cai and Cun Hui Zhang and Harrison H. Zhou},
   doi = {10.1214/09-AOS752},
   issn = {00905364},
   issue = {4},
   journal = {Annals of Statistics},
   pages = {2118-2144},
   title = {Optimal rates of convergence for covariance matrix estimation},
   volume = {38},
   year = {2010}
}

@article{Rothman2009,
   author = {Adam J. Rothman and Elizaveta Levina and Ji Zhu},
   doi = {10.1198/jasa.2009.0101},
   issn = {01621459},
   issue = {485},
   journal = {Journal of the American Statistical Association},
   pages = {177-186},
   title = {Generalized thresholding of large covariance matrices},
   volume = {104},
   year = {2009}
}

@article{Wu2009,
   author = {Wei Biao Wu and Mohsen Pourahmadi},
   issue = {4},
   journal = {Statistica Sinica},
   pages = {1755-1768},
   title = {Banding sample autocovariance matrices of stationary processes},
   volume = {19},
   year = {2009}
}

@article{Bickel2008a,
   author = {Peter J. Bickel and Elizaveta Levina},
   doi = {10.1214/08-AOS600},
   issn = {00905364},
   issue = {6},
   journal = {Annals of Statistics},
   pages = {2577-2604},
   title = {Covariance regularization by thresholding},
   volume = {36},
   year = {2008}
}

@article{Bickel2008,
   author = {Peter J. Bickel and Elizaveta Levina},
   doi = {10.1214/009053607000000758},
   issn = {00905364},
   issue = {1},
   journal = {Annals of Statistics},
   pages = {199-227},
   title = {Regularized estimation of large covariance matrices},
   volume = {36},
   year = {2008}
}

@article{Karoui08,
   author = {El Karoui, Noureddine},
   doi = {10.1214/07-AOS559},
   issn = {00905364},
   issue = {6},
   journal = {Annals of Statistics},
   pages = {2717-2756},
   title = {Operator norm consistent estimation of large-dimensional sparse covariance matrices},
   volume = {36},
   year = {2008}
}

@article{Johnstone2001,
   author = {Iain M. Johnstone},
   doi = {10.1214/aos/1009210544},
   issn = {00905364},
   issue = {2},
   journal = {Annals of Statistics},
   pages = {295-327},
   title = {On the distribution of the largest eigenvalue in principal components analysis},
   volume = {29},
   year = {2001}
}

@article{Bai1993,
   author = {Z.D Bai and Y.Q Yin},
   issn = {0091-1798},
   issue = {3},
   journal = {The Annals of Probability},
   pages = {1275-1294},
   title = {Limit of the smallest eigenvalue of a large dimensional sample covariance matrix},
   volume = {21},
   url = {http://projecteuclid.org/euclid.aop/1176996548},
   year = {1993}
}

@article{Li2017,
   author = {Yi Li and Aidong Adam Ding and Jennifer Dy},
   journal = {Proceedings of Machine Learning Research},
   pages = {208-223},
   title = {Rate Optimal Estimation for High Dimensional Spatial Covariance Matrices},
   volume = {77},
   year = {2017}
}

@article{Furrer2006,
   author = {Reinhard Furrer and Marc G. Genton and Douglas Nychka},
   doi = {10.1198/106186006X132178},
   issn = {10618600},
   issue = {3},
   journal = {Journal of Computational and Graphical Statistics},
   month = {9},
   pages = {502-523},
   title = {Covariance tapering for interpolation of large spatial datasets},
   volume = {15},
   year = {2006}
}

@article{Wang2014,
   author = {Y. Wang and M. J. Daniels},
   doi = {10.1016/j.jmva.2014.04.026},
   issn = {10957243},
   journal = {Journal of Multivariate Analysis},
   pages = {21-26},
   publisher = {Academic Press Inc.},
   title = {Computationally efficient banding of large covariance matrices for ordered data and connections to banding the inverse {C}holesky factor},
   volume = {130},
   year = {2014}
}

@article{Bickel2011,
   author = {Peter J Bickel and Yulia R Gel},
   journal = {Journal of the Royal Statistical Society. Series B (Statistical Methodology)},
   pages = {711-728},
   title = {Banded regularization of autocovariance matrices in application to parameter estimation and forecasting of time series},
   volume = {73},
   url = {https://academic.oup.com/jrsssb/article/73/5/711/7074989},
   year = {2011}
}

@article{Kaufman2008,
   author = {Cari G. Kaufman and Mark J. Schervish and Douglas W. Nychka},
   doi = {10.1198/016214508000000959},
   issn = {01621459},
   issue = {484},
   journal = {Journal of the American Statistical Association},
   month = {12},
   pages = {1545-1555},
   title = {Covariance tapering for likelihood-based estimation in large spatial data sets},
   volume = {103},
   year = {2008}
}

@article{Klockmann2024,
   author = {K. Klockmann and T. Krivobokova},
   issue = {3},
   journal = {Biometrika},
   pages = {843-864},
   title = {Efficient nonparametric estimation of {T}oeplitz covariance matrices},
   volume = {111},
   year = {2024}
}

@article{Lam2020,
   author = {C. Lam},
   doi = {10.1002/wics.1485},
   journal = {WIREs Computational Statistics},
   number = {3},
   pages = {e1485},
   title = {High-dimensional covariance matrix estimation},
   volume = {12},
   year = {2020}
}

@article{Lam2009,
   author = {C. Lam and J. Fan},
   issue = {6B},
   journal = {The Annals of Statistics},
   pages = {4254-4278},
   title = {Sparsistency and rates of convergence in large covariance matrix estimation},
   volume = {37},
   year = {2009}
}

@article{TonyACLIME2016,
   author = {T. Tony Cai and Weidong Liu and Harrison H. Zhou},
   issue = {2},
   journal = {Annals of Statistics},
   pages = {455-488},
   title = {Estimating sparse precision matrix: Optimal rates of convergence and adaptive estimation},
   volume = {44},
   year = {2016}
}

@article{Cleveland1990,
   author = {Robert B. Cleveland and William S. Cleveland and Jean E. McRae and Irma Terpenning},
   issue = {1},
   journal = {Journal of Official Statistics},
   pages = {3-73},
   title = {{STL}: A Seasonal-trend Decomposition Procedure based on {L}oess},
   volume = {6},
   year = {1990}
}

 \clearpage
\begin{center}
    {\huge Supplementary material for `Adaptive banding and tapering estimation for high-dimensional covariance matrices under operator norm'}
\end{center}
\appendix
\renewcommand{\thesection}{S\arabic{section}}
\setcounter{section}{0}

\counterwithout{equation}{section}

\renewcommand{\theequation}{S\arabic{equation}}
\renewcommand{\theHequation}{S\arabic{equation}}
\setcounter{equation}{0}

\renewcommand{\thefigure}{S\arabic{figure}}
\setcounter{figure}{0}
\renewcommand{\thetable}{S\arabic{table}}
\setcounter{table}{0}
\renewcommand{\thecorollary}{S\arabic{corollary}}
\setcounter{corollary}{0}

\renewcommand{\thelemma}{S\arabic{lemma}}
\setcounter{lemma}{0}
\renewcommand{\thetheorem}{S\arabic{theorem}}
\renewcommand{\theHtheorem}{S\arabic{theorem}}
\setcounter{theorem}{0}

\renewcommand{\theproposition}{S\arabic{proposition}}
\renewcommand{\theHproposition}{S\arabic{proposition}}
\setcounter{proposition}{0}

\renewcommand{\theremark}{S\arabic{remark}}
\renewcommand{\theHremark}{S\arabic{remark}} 
\setcounter{remark}{0}

Throughout the Supplementary Material, let $C$ and $c$  denote generic positive constants that are independent of $n$ and $p$.

\section{Comparison with adaptive bandwidth selection under the Frobenius norm}\label{sec:3.3}

In this section, we contrast adaptive bandwidth selection under the Frobenius norm with that under the operator norm to 
highlight their fundamental differences. We first review the framework for bandwidth selection over bandable matrices under the Frobenius norm. 
For i.i.d.\ observations with finite fourth moments, \citet{Yi2013} and \citet{Li2016} give the following expansion of the Frobenius risk:
\begin{equation}\label{Stein 1}
E\lVert\hat{\bm{\Sigma}}_k-\bm{\Sigma}\rVert_F^2=E\lVert\hat{\bm{\Sigma}}_k-\hat{\bm{\Sigma}}^{(u)}\rVert_F^2-\sum_{i,j}\mathrm{var}(\hat{\sigma}_{ij}^{(u)})+2\frac{n-1}{n}
\sum_{i,j}\omega_{ij}^{(k)}\mathrm{var}(\hat{\sigma}_{ij}^{(u)}),
\end{equation}
where 
$\hat{\bm{\Sigma}}^{(u)}=(\hat{\sigma}_{ij}^{(u)})_{p\times p}=\{n/(n-1)\}\hat{\bm{\Sigma}}$ and the weights $\omega_{ij}^{(k)}$ are defined such that $(\omega_{ij}^{(k)}\hat{\sigma}_{ij})_{p\times p}=\hat{\bm{\Sigma}}_k$. This identity motivates the following Stein's unbiased risk estimation (SURE) criterion:
\begin{equation}\label{Stein 2}
\mathrm{SURE}(k)=\lVert\hat{\bm{\Sigma}}_k-\hat{\bm{\Sigma}}^{(u)}\rVert_F^2-\sum_{i,j}\widehat{\mathrm{var}}(\hat{\sigma}_{ij}^{(u)})+2\frac{n-1}{n}
\sum_{i,j}\omega_{ij}^{(k)}\widehat{\mathrm{var}}(\hat{\sigma}_{ij}^{(u)}),
\end{equation}
where $\widehat{\mathrm{var}}(\hat{\sigma}_{ij}^{(u)})$ denotes an unbiased estimator of $\mathrm{var}(\hat{\sigma}_{ij}^{(u)})$. Under the assumption of i.i.d.\ $p$-dimensional Gaussian observations, the bandwidth
selected via minimizing \eqref{Stein 2} asymptotically achieves the smallest Frobenius risk
among all banding estimators \citep[Theorem~5]{Li2016}, and the authors note that the same holds for tapering. Dropping the common term 
$-\sum_{i,j}\widehat{\mathrm{var}}(\hat{\sigma}_{ij}^{(u)})$, the criterion $\mathrm{SURE}(k)$ aligns with the penalized single-index criterion \eqref{obj 1} with $\breve{\bm{\Sigma}}=\hat{\bm{\Sigma}}^{(u)}$ and the penalty $ck/n$ replaced by $2\{(n-1)/n\}\sum_{i,j}\omega_{ij}^{(k)}\widehat{\mathrm{var}}(\hat{\sigma}_{ij}^{(u)})$. In a similar vein, \citet{Qiu2015} derived an asymptotic expression for the Frobenius risks and proposed a bandwidth selector that minimizes a single-index objective function constructed from this expansion. For i.i.d.\ observations without requiring Gaussianity, they showed that the resulting selector is ratio consistent for the bandwidth minimizing the Frobenius risk. 
The effectiveness of these single-index criteria relies on the entrywise decomposability of the Frobenius norm. This property either enables the influence of the crude estimate $\hat{\bm{\Sigma}}^{(u)}$ to be eliminated through differencing across bandwidths $k$, since entries far from the diagonal cancel out, or, as in \citet{Qiu2015}, allows the population risk to be expressed as a sum of entrywise components that can be estimated individually.
Such decomposability marks a fundamental distinction between the Frobenius and operator-norm settings; the latter lacks this structural advantage, rendering adaptive bandwidth selection considerably more demanding. 
While \citet{Xiao2014} proposed a SURE-type criterion for the operator-norm setting, its justification remained heuristic, and formal guarantees have yet to be established. 
Given the discussion in $\S$\,\ref{sec:2}, the inability to cancel the influence of 
the crude estimate of $\bm{\Sigma}$ poses a significant challenge to the validity of single-index criteria under the operator norm. The two-index 
approach proposed in this paper thus provides a viable resolution to this challenge.

\section{Proofs of Lemmas \ref{lm.3.1} and \ref{lm.T.1}}\label{sec:proof Lemmas} 

\begin{figure}
\centering
\includegraphics[scale=0.7]{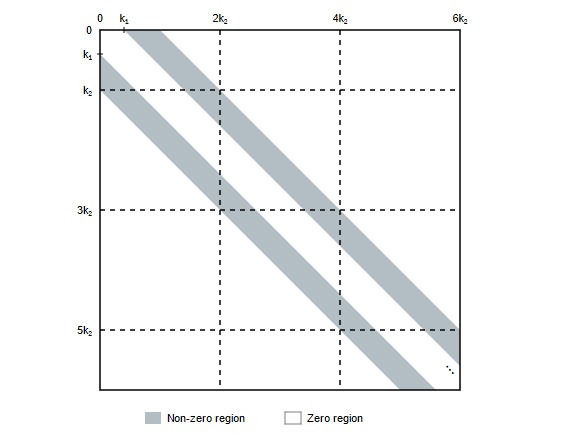}
\caption{ 
Illustration of the block partition of $(\hat{\bm{\Sigma}}_{k_2}-\hat{\bm{\Sigma}}_{k_1})-(\bm{\Sigma}_{k_2}-\bm{\Sigma}_{k_1})$ used in the proof of Lemma \ref{lm.3.1}.}\label{figS4.1}
\end{figure}

\begin{proof}[of Lemma \ref{lm.3.1}]
We only provide the proof for the case where $\hat{\bm{\Sigma}}_{k_{1}}$ and $\hat{\bm{\Sigma}}_{k_{2}}$ are banding estimators. 
The argument for tapering estimators is analogous, with the indicator $\mathbf 1\{k_1<|i-j|\le k_2\}$ in $\mathbf H_{k_1,k_2}$ below replaced by the weight difference $w^{(k_2)}_{ij}-w^{(k_1)}_{ij}\in[0,1]$. 
Without loss of generality, we assume $K_n\leq p-1$. Indeed, $\hat{\bm\Sigma}_{k}=\hat{\bm\Sigma}_{p-1}=\hat{\bm\Sigma}$ for all $k\geq p-1$, and the bound $\{(k_2+1+\log p)/n\}^{1/2}$ in \eqref{l.3.1.1} is nondecreasing in $k_2$; hence the case $K_n>p-1$ follows from the case $K_n=p-1$. For tapering, $\hat{\bm\Sigma}_{k}=\hat{\bm\Sigma}$ is guaranteed only for $k\ge2(p-1)$, so the same reduction applies with $p-1$ replaced by $2(p-1)$.

For any $p\times p$ matrix and $1\leq k_2\leq p-1$, consider the following partition: the first block row consists of $k_2\times 2k_2$ block matrices, while the remaining block rows each consist of $2k_2\times 2k_2$ block matrices. 
If the last row or column of blocks does not attain the full size $2k_2\times 2k_2$ (or $k_2\times 2k_2$ for the first block row), it is allowed to be smaller. 
For ease of exposition, we only consider the case where all blocks are of full size, as the conclusion does not change otherwise. 
In what follows, under this partition, we denote the $(l_1,l_2)$-th block of any matrix by appending $(l_1,l_2)$ to its symbol; for example, the $(l_1,l_2)$-th block of $\mathbf{A}$ is written $\mathbf{A}(l_1,l_2)$. This partition results in at most two nonzero blocks per row and per column for $\hat{\bm{\Sigma}}_{k_{1},k_2}-\bm{\Sigma}_{k_{1},k_2}$, where $\hat{\bm{\Sigma}}_{k_{1},k_2}=\hat{\bm{\Sigma}}_{k_{2}}-\hat{\bm{\Sigma}}_{k_{1}}$ and $\bm{\Sigma}_{k_{1},k_2}=\bm{\Sigma}_{k_2}-\bm{\Sigma}_{k_1}$; see Fig. \ref{figS4.1}. 
Hence, by the norm compression inequality (cf. Theorem 3.4 of \citet{TonyCai2012}) and the inequality $\lVert\mathbf{B}\rVert\leq (\lVert\mathbf{B}\rVert_1\lVert\mathbf{B}\rVert_\infty)^{1/2}$ for any real matrix $\mathbf{B}$, where $\lVert\cdot\rVert_1$ and $\lVert\cdot\rVert_\infty$ denote the $\ell_1$ and $\ell_\infty$ matrix norms, respectively, we have 
\begin{equation}\label{plS4.1.2}
\begin{split}
    \lVert\hat{\bm{\Sigma}}_{k_{1},k_2}-\bm{\Sigma}_{k_{1},k_2}\rVert 
   \leq  &2\max\limits_{(l_1,l_2)\in \mathcal{N}}\lVert\hat{\bm{\Sigma}}_{k_{1},k_2}(l_1,l_2)-\bm{\Sigma}_{k_{1},k_2}(l_1,l_2)\rVert,
\end{split}
\end{equation}
where $\mathcal{N}=\{(l_1,l_2):\text{the }(l_1,l_2)\text{-th block contains some }(i,j)\text{ with }k_1<|i-j|\le k_2\}$ denotes the index set of blocks intersecting the band $\{k_1<|i-j|\le k_2\}$. A straightforward calculation gives
\begin{equation}\label{plS4.1.1}
\operatorname{Card}(\mathcal{N})\leq 2(\lceil (p-k_2)/(2k_2)\rceil+1),
\end{equation}
where $\lceil z\rceil$ denotes the smallest integer not less than $z$. 
For any $(l_1,l_2)$, 
\begin{equation}\label{pl3.H}
 \hat{\bm{\Sigma}}_{k_{1},k_2}(l_1,l_2)-\bm{\Sigma}_{k_{1},k_2}(l_1,l_2)=\{\hat{\bm{\Sigma}}(l_1,l_2)-\bm{\Sigma}(l_1,l_2)\}\star \mathbf{H}_{k_{1},k_2}(l_1,l_2),   
\end{equation}
where $\star$ is the Schur product and $\mathbf{H}_{k_{1},k_2}=(h_{ij}(k_1,k_2))_{p\times p}$ with
$$
h_{ij}(k_1,k_2)=\mathbf{1}\{k_1<|i-j|\le k_2\}.
$$
Let $\mathbb{S}^{k-1}$ be the unit sphere in $\mathbb{R}^k$. Then, for any $s>0$, if $(l_1,l_2)$ satisfies $l_1>1$,
\begin{equation}\label{pl3.1.3}
\begin{split}
     & \text{pr}(\lVert(\hat{\bm{\Sigma}}(l_1,l_2)-\bm{\Sigma}(l_1,l_2))\star \mathbf{H}_{k_{1},k_2}(l_1,l_2)\rVert>s) \\
    = & \text{pr}(\sup\limits_{\mathbf{u},\mathbf{v}\in\mathbb{S}^{2k_2-1}}\mathbf{u}^\T\{(\hat{\bm{\Sigma}}(l_1,l_2)-\bm{\Sigma}(l_1,l_2))\star \mathbf{H}_{k_{1},k_2}(l_1,l_2)\}\mathbf{v}>s);
\end{split}
\end{equation}
if $(l_1,l_2)$ satisfies $l_1=1$,
\begin{equation}\label{pl3.1.3-2}
\begin{split}
     & \text{pr}(\lVert(\hat{\bm{\Sigma}}(l_1,l_2)-\bm{\Sigma}(l_1,l_2))\star \mathbf{H}_{k_{1},k_2}(l_1,l_2)\rVert>s) \\
    = & \text{pr}(\sup\limits_{\mathbf{u}\in\mathbb{S}^{k_2-1},\mathbf{v}\in\mathbb{S}^{2k_2-1}}\mathbf{u}^\T\{(\hat{\bm{\Sigma}}(l_1,l_2)-\bm{\Sigma}(l_1,l_2))\star \mathbf{H}_{k_{1},k_2}(l_1,l_2)\}\mathbf{v}>s).
\end{split}
\end{equation}
By Corollary 1.2 of an unpublished 2005 technical report by Böröczky \& Wintsche (2005), as cited in \citet{TonyCai2012}, for any $\delta\in(0,1/2)$ and any positive integer $k$, $\mathbb{S}^{k-1}$ can be covered by spherical caps of angular radius $\arcsin\delta$ whose set of centres, say $\mathbb{S}_{\delta}^{k-1}$, satisfies 
\begin{equation}\label{pl3.1.4}
\operatorname{Card}(\mathbb{S}_{\delta}^{k-1})\leq C\delta^{-k}k^{3/2}\log(1+k).
\end{equation}
Since every point of such a cap has inner product at least $(1-\delta^2)^{1/2}$ with its centre, a standard two-net argument (see, e.g., the proof of Theorem 3.3 of \citet{TonyCai2012} or Lemma 5.4 of \citet{Eldar2012}), together with $(1-\delta^2)^{-1}\le(1-2\delta)^{-1}$, yields, for any $k\times k^\prime$ real matrix $\mathbf{C}$,
\begin{equation}\label{pl3.1.5}
\begin{split}
    & \sup\limits_{\mathbf{u}\in\mathbb{S}^{k-1},\mathbf{v}\in\mathbb{S}^{k^\prime-1}}\mathbf{u}^\T\mathbf{C}\mathbf{v} 
    \leq  (1-2\delta)^{-1}\sup\limits_{\mathbf{u}\in\mathbb{S}_{\delta}^{k-1},\mathbf{v}\in\mathbb{S}_{\delta}^{k^\prime-1}}\mathbf{u}^\T\mathbf{C}\mathbf{v}.
\end{split}
\end{equation}
Observe that
\begin{equation}\label{pl3.1.6}
\begin{split}
    &\mathbf{u}^\T\{(\hat{\bm{\Sigma}}(l_1,l_2)-\bm{\Sigma}(l_1,l_2))\star \mathbf{H}_{k_{1},k_2}(l_1,l_2)\}\mathbf{v}\\
    =&\frac{1}{n}\sum_{t=1}^{n}[(\mathbf{x}_t-\bar{\mathbf{x}})^\T\mathbf{A}_{l_1,l_2,\mathbf{u},\mathbf{v}}(\mathbf{x}_t-\bar{\mathbf{x}})-E\{(\mathbf{x}_t-\bm{\mu})^\T\mathbf{A}_{l_1,l_2,\mathbf{u},\mathbf{v}}(\mathbf{x}_t-\bm{\mu})\}]\\
    =&\frac{1}{n}\sum_{t=1}^{n}[(\mathbf{x}_t-\bm{\mu})^\T\mathbf{A}_{l_1,l_2,\mathbf{u},\mathbf{v}}(\mathbf{x}_t-\bm{\mu})-E\{(\mathbf{x}_t-\bm{\mu})^\T\mathbf{A}_{l_1,l_2,\mathbf{u},\mathbf{v}}(\mathbf{x}_t-\bm{\mu})\}]\\
    &-\left\{\frac1n\sum_{t=1}^n(\mathbf{x}_t-\bm{\mu})\right\}^\T\mathbf{A}_{l_1,l_2,\mathbf{u},\mathbf{v}}\left\{\frac1n\sum_{t=1}^n(\mathbf{x}_t-\bm{\mu})\right\}\\
:=&S^{(1)}_{l_1,l_2,\mathbf{u},\mathbf{v}}+S^{(2)}_{l_1,l_2,\mathbf{u},\mathbf{v}},
\end{split}
\end{equation}
where $\mathbf{A}_{l_1,l_2,\mathbf{u},\mathbf{v}}$ is a $p\times p$ matrix satisfying
$$
\mathbf{A}_{l_1,l_2,\mathbf{u},\mathbf{v}}(m_1,m_2)=
\begin{cases}
  (\mathbf{u}\mathbf{v}^\T\star \mathbf{H}_{k_{1},k_2}(l_1,l_2)), & \mbox{if } (m_1,m_2)=(l_1,l_2) \\
  \mathbf{O}, & \mbox{otherwise},
\end{cases}
$$
where $\mathbf{O}$ denotes the zero matrix. 
The matrix $\mathbf{A}_{l_1,l_2,\mathbf{u},\mathbf{v}}$ has nonzero elements only on a $2k_2\times2k_2$ block (or a $k_2\times2k_2$ block when $l_1=1$), with $\lVert \mathbf{A}_{l_1,l_2,\mathbf{u},\mathbf{v}}\rVert_F\leq 1$, for all $(l_1,l_2)$ and any unit vectors $\mathbf{u},\mathbf{v}$. Since \eqref{np} and the assumption $K_n=o(n)$ imply 
\begin{equation}\label{k_2 1 log p n}
\frac{(k_2+1+\log p)}{n}=o(1)\quad\textrm{for all}\quad1\leq k_2\leq K_n,
\end{equation}
it follows from (A1) that for any $c>0$, $\eta\in(0,1)$, and all large $n$,
\begin{equation}\label{pl3.1.6.1}
\mathrm{pr}\left(\left|S^{(1)}_{l_1,l_2,\mathbf{u},\mathbf{v}}\right|>(1-\eta)c\Big({\frac{k_2+1+\log p}{n}}\Big)^{1/2}\right)\leq C_1\exp(-C_2(1-\eta)^2c^2(k_2+1+\log p))
\end{equation}
for all $(l_1,l_2)$ with $l_1>1$ and any $\mathbf{u},\mathbf{v}\in\mathbb{S}_{\delta}^{2k_2-1}$. 
We next bound $S^{(2)}_{l_1,l_2,\mathbf{u},\mathbf{v}}$. Let $I$ and $J$ denote the sets of row and column indices corresponding to the $(l_1,l_2)$-th block of $\mathbf{A}_{l_1,l_2,\mathbf{u},\mathbf{v}}$, respectively (so that $\mathrm{Card}(I)=\mathrm{Card}(J)=2k_2$ when $l_1>1$, and $\mathrm{Card}(I)=k_2$ and $\mathrm{Card}(J)=2k_2$ when $l_1=1$), and write $\bm{\delta}_{n,I}$ and $\bm{\delta}_{n,J}$ for the subvectors of $\bm{\delta}_n=n^{-1}\sum_{t=1}^n(\mathbf{x}_t-E(\mathbf{x}_t))$ indexed by $I$ and $J$. Let $\widetilde{\mathbf{A}}_{l_1,l_2,\mathbf{u},\mathbf{v}}:=\mathbf{u}\mathbf{v}^\T\star\mathbf{H}_{k_1,k_2}(l_1,l_2)$ denote the submatrix of $\mathbf{A}_{l_1,l_2,\mathbf{u},\mathbf{v}}$ formed by its rows in $I$ and columns in $J$, so that
$$\bm{\delta}_n^\T\mathbf{A}_{l_1,l_2,\mathbf{u},\mathbf{v}}\bm{\delta}_n=\bm{\delta}_{n,I}^\T\widetilde{\mathbf{A}}_{l_1,l_2,\mathbf{u},\mathbf{v}}\bm{\delta}_{n,J}.$$
Since $\lVert\mathbf{A}_{l_1,l_2,\mathbf{u},\mathbf{v}}\rVert\le\lVert\mathbf{A}_{l_1,l_2,\mathbf{u},\mathbf{v}}\rVert_F\leq 1$ and $\lVert\widetilde{\mathbf{A}}_{l_1,l_2,\mathbf{u},\mathbf{v}}\rVert=\lVert\mathbf{A}_{l_1,l_2,\mathbf{u},\mathbf{v}}\rVert$,
\begin{equation}\label{pl3.1.6.1.1}
|S^{(2)}_{l_1,l_2,\mathbf{u},\mathbf{v}}|\leq \lVert\bm{\delta}_{n,I}\rVert\lVert\bm{\delta}_{n,J}\rVert.
\end{equation}
Using an argument similar to \eqref{pl3.1.5}, we have for any $\bar{\delta}\in(0,1/2)$,
\begin{equation}\label{pl3.1.6.1.2}
\lVert\bm{\delta}_{n,I}\rVert\leq(1-\bar{\delta})^{-1}\sup_{\mathbf{a}\in\mathbb{S}_{\bar{\delta}}^{\mathrm{Card}(I)-1}}|\mathbf{a}^\T\bm{\delta}_{n,I}|,
\end{equation}
and analogously for $\bm{\delta}_{n,J}$. Since $\{\lVert\bm{\delta}_{n,I}\rVert\lVert\bm{\delta}_{n,J}\rVert>s\}\subseteq\{\lVert\bm{\delta}_{n,I}\rVert>s^{1/2}\}\cup\{\lVert\bm{\delta}_{n,J}\rVert>s^{1/2}\}$, for any $s>0$, it follows from \eqref{pl3.1.4}, \eqref{k_2 1 log p n}, \eqref{pl3.1.6.1.1}, \eqref{pl3.1.6.1.2}, and (A2) that, for any $c>0$, $\eta\in(0,1)$, and all large $n$, 
\begin{equation}\label{pl3.1.6.2}
\mathrm{pr}\left(\left|S^{(2)}_{l_1,l_2,\mathbf{u},\mathbf{v}}\right|>\eta c\Big({\frac{k_2+1+\log p}{n}}\Big)^{1/2}\right)\leq (C_1^{\prime\prime})^{2k_2}\exp(-C_2^\prime (1-\bar\delta)^2\eta cn^{1/2}(k_2+1+\log p)^{1/2})
\end{equation}
for all $(l_1,l_2)$ with $l_1>1$ and any $\mathbf{u},\mathbf{v}\in\mathbb{S}_{\delta}^{2k_2-1}$, where $C_1^{\prime\prime}$ is some positive constant. Due to \eqref{k_2 1 log p n} again, the bound on the right-hand side of \eqref{pl3.1.6.2} is smaller than that of \eqref{pl3.1.6.1} for all large $n$. 
Fix a $c$ and an $\eta$. Combining \eqref{pl3.H}, \eqref{pl3.1.3}, \eqref{pl3.1.4}--\eqref{pl3.1.6}, \eqref{pl3.1.6.1}, and \eqref{pl3.1.6.2}, we have, for any $(l_1,l_2)$ with $l_1>1$ and all large $n$,
\begin{equation}\label{pl3.1.6.3}
\begin{split}
    &\text{pr}(\lVert\hat{\bm{\Sigma}}_{k_{1},k_2}(l_1,l_2)-\bm{\Sigma}_{k_{1},k_2}(l_1,l_2)\rVert>c\Big({\frac{k_2+1+\log p}{n}}\Big)^{1/2})\\
    \leq&C\delta^{-4k_2}k_2^{3}(\log(1+2k_2))^2\exp(-C_2(1-2\delta)^2(1-\eta)^2c^2(k_2+1+\log p)).
\end{split}
\end{equation}
Analogously, it can be shown that, for any $(l_1,l_2)$ with $l_1=1$ and all large $n$,
\begin{equation}\label{pl3.1.6.4}
\begin{split}
    &\text{pr}(\lVert\hat{\bm{\Sigma}}_{k_{1},k_2}(l_1,l_2)-\bm{\Sigma}_{k_{1},k_2}(l_1,l_2)\rVert>c\Big({\frac{k_2+1+\log p}{n}}\Big)^{1/2})\\
    \leq&C\delta^{-3k_2}k_2^{3}\log(1+k_2)\log(1+2k_2)\exp(-C_2(1-2\delta)^2(1-\eta)^2c^2(k_2+1+\log p)).
\end{split}
\end{equation}
Equations \eqref{pl3.1.6.3} and \eqref{pl3.1.6.4}, together with \eqref{plS4.1.2} and \eqref{plS4.1.1}, imply that, for all large $n$,
\begin{equation}\label{pl3.1.7}
\begin{split}
    &\text{pr}\Big(\bigcup_{-1\leq k_1\leq k_2, 1\leq k_2\leq K_n}\Big\{\lVert\hat{\bm{\Sigma}}_{k_{1},k_2}-\bm{\Sigma}_{k_{1},k_2}\rVert>c\Big({\frac{k_2+1+\log p}{n}}\Big)^{1/2}\Big\}\Big)\\
    \leq{}& C\sum_{-1\leq k_1\leq k_2, 1\leq k_2\leq K_n}\Big(\Big\lceil \frac{p-k_2}{2k_2}\Big\rceil+1\Big)\delta^{-4k_2}k_2^{3}
    (\log(1+2k_2))^2\\
    &\times\exp\Big(-C_2(1-2\delta)^2(1-\eta)^2\frac{c^2}{4}(k_2+1+\log p)\Big)\\
    \leq & Cp\sum_{k_2=1}^{K_n}\delta^{-4k_2}k_2^{3}
    (\log(1+2k_2))^2\exp\Big(-C_2(1-2\delta)^2(1-\eta)^2\frac{c^2}{4}(k_2+1+\log p)\Big)\\
=&C\left\{\sum_{k_2=1}^{K_n}\delta^{-4k_2}k_2^{3}
    (\log(1+2k_2))^2\exp\Big(-C_2(1-2\delta)^2(1-\eta)^2\frac{c^2}{4}(k_2+1)\Big)\right\}\\
    &\times\left\{p\exp\Big(-C_2(1-2\delta)^2(1-\eta)^2\frac{c^2}{4}\log p\Big)\right\},
\end{split}
\end{equation}
where the second inequality uses the fact that the summation over $k_1$ results in a factor of $k_2+2\leq 3k_2$, together with $\lceil(p-k_2)/(2k_2)\rceil+1\leq 2p/k_2$. 
When $C_2(1-2\delta)^2(1-\eta)^2c^2/4>4\log(1/\delta)$,
$$\sum_{k_2=1}^{K_n}\delta^{-4k_2}k_2^{3}
    (\log(1+2k_2))^2\exp\Big(-C_2(1-2\delta)^2(1-\eta)^2\frac{c^2}{4}(k_2+1)\Big)\leq C.$$
Let $\delta^\star$ denote the minimizer of $f(\delta) = \log(1/\delta)/(1-2\delta)^2$ over $\delta\in(0,1/2)$. It can be calculated that $\delta^\star \approx 0.084$, and
\[
\frac{\log(1/\delta^\star)}{(1-2\delta^\star)^2} \approx \frac{2.477}{0.692} \approx 3.578.
\]
For any fixed $\xi_1>0$, choose $c>c^\prime(\xi_1)/C_2^{1/2}$, where
\begin{equation}\label{c prime xi_1}
    c^\prime(\xi_1):=\left(\frac{2}{1-2\delta^\star}\right)\max\Big\{(4\log(1/\delta^\star))^{1/2},\,(\xi_1+1)^{1/2}\Big\}.
\end{equation}
Since $\eta$ can be taken arbitrarily close to $0$, this choice of $c$ also satisfies $c>c^\prime(\xi_1)/\{C_2^{1/2}(1-\eta)\}$. It then follows from the preceding argument, together with the strict inequality for $c$, that there exists some $\epsilon_1>0$ such that, for all large $n$,
\begin{equation}\label{pl3.1.8}
\text{pr}\left(\bigcup_{-1\leq k_1\leq k_2, 1\leq k_2\leq K_n}\Big\{\lVert\hat{\bm{\Sigma}}_{k_{1},k_2}-\bm{\Sigma}_{k_{1},k_2}\rVert>c\Big(\frac{k_2+1+\log p}{n}\Big)^{1/2}\Big\}\right)\leq Cp^{-(\xi_1+\epsilon_1)}\leq \frac{1}{2}p^{-\xi_1}.
\end{equation}
It remains to tackle the cases where $k_2\leq0$. The cases $(k_1,k_2)=(-1,-1)$ and $(0,0)$ yield $\hat{\bm{\Sigma}}_{k_{1},k_2}-\bm{\Sigma}_{k_{1},k_2}=\mathbf{O}$ and are hence trivial. When $(k_1,k_2)=(-1,0)$, $\hat{\bm{\Sigma}}_{k_{1},k_2}-\bm{\Sigma}_{k_{1},k_2}$ is a diagonal matrix. Directly applying (A1) and (A2), we have, for any $c>0$, $\eta\in(0,1)$, and large $n$,
\begin{equation*}
\text{pr}\Big(\lVert\hat{\bm{\Sigma}}_{-1,0}-\bm{\Sigma}_{-1,0}\rVert>c\Big(\frac{1+\log p}{n}\Big)^{1/2}\Big)\leq Cp\exp(-C_2(1-\eta)^2c^2(1+\log p)).
\end{equation*}
Letting $\eta$ be sufficiently close to $0$ and choosing $c>c^\prime(\xi_1)/C_2^{1/2}$, we get
\begin{equation}\label{pl3.1.9}
\text{pr}\Big(\lVert\hat{\bm{\Sigma}}_{-1,0}-\bm{\Sigma}_{-1,0}\rVert>c\Big(\frac{1+\log p}{n}\Big)^{1/2}\Big)\leq \frac{1}{2}p^{-\xi_1}.
\end{equation}
Combining \eqref{pl3.1.8} and \eqref{pl3.1.9} establishes \eqref{l.3.1.1}, with $c_1^\star(\xi_1)$ chosen to satisfy $c_1^\star(\xi_1)>c^\prime(\xi_1)/C_2^{1/2}$.
\end{proof}

\begin{remark}
The bound $c_1^\star\{(k_2+1+\log p)/n\}^{1/2}$ in \eqref{l.3.1.1} of Lemma \ref{lm.3.1} can be replaced by $c_1^{\star\star}\{(k_2-k_1+\log p)/n\}^{1/2}$, at the cost of a larger constant with $c_1^{\star\star}(\xi_1)>c_1^\star(\xi_1)$. This is because using the latter bound requires a more refined partition, yielding a larger number of partitions and hence a larger $c_1^{\star\star}(\xi_1)$. In contrast, the bound in \eqref{l.T.1} of Lemma \ref{lm.T.1} does not yield a smaller constant if $k_2-k_1$ therein is replaced by $k_2+1$, as it relies on spectral analysis rather than partition analysis.
\end{remark}

\begin{proof}[of Lemma \ref{lm.T.1}]
We only provide the proof for banding estimators. For tapering estimators, the weights $\omega^{(k)}_m=\mathbf{1}(m\le k)$ defined below are replaced by $\omega^{(k)}_m=w^{(k)}_{1,m+1}$, where $w^{(k)}_{ij}$ is defined in \eqref{tapering.weight}, with $\omega^{(-1)}_m\equiv0$. Then the factor $1$ multiplying the $m$-th summand in \eqref{pl.T.diff} below is replaced by $\delta_m:=\omega^{(k_2)}_m-\omega^{(k_1)}_m$, and the sum runs over $0\le m\le k_2$. It can be verified that $\sum_m\delta_m^2\le\sum_m\delta_m\le k_2-k_1$, so all bounds below hold with the same constants, and the rest of the proof is unchanged.

For fixed $k$, define the trigonometric polynomial
\begin{equation*}
  \hat{f}_{k}(x)=\frac{1}{2\pi}\bigg[\tilde{\sigma}^{(k)}_0+2\sum_{m=1}^{k}\tilde{\sigma}^{(k)}_m\cos(mx)\bigg],\ x\in[-\pi,\pi].
\end{equation*}
For $0\leq m\leq k$,
\begin{equation*}
\begin{split}
   \tilde{\sigma}^{(k)}_m= & \frac{\omega^{(k)}_m}{n}\sum_{t=1}^{n}\Big(\frac{1}{p-m}\sum_{j-i=m}x_{ti}x_{tj}\Big) \\
     =& \frac{\omega^{(k)}_m}{n}\sum_{t=1}^{n}\frac{1}{p-m}\mathbf{x}_t^\T\mathbf{A}_m\mathbf{x}_t,
\end{split}
\end{equation*}
where $\omega^{(k)}_m=\mathbf{1}(m\leq k)$. The matrix $\mathbf{A}_m=(a^{(m)}_{ij})_{p \times p}$ is the identity matrix when $m=0$; for $m\geq1$, $a^{(m)}_{ij}=1/2$ if $|i-j|=m$ and $a^{(m)}_{ij}=0$ otherwise. Thus, with $\varepsilon_0=1$ and $\varepsilon_m=2$ for $m\ge1$,
\begin{equation*}
  \hat{f}_{k}(x)=\frac{1}{n}\sum_{t=1}^{n}\mathbf{x}_t^\T\Big(\frac{1}{2\pi}\sum_{m=0}^{k}\frac{\varepsilon_m\omega^{(k)}_m\cos(mx)}{p-m}\mathbf{A}_m\Big)\mathbf{x}_t.
\end{equation*}
Since $\omega^{(k_2)}_m-\omega^{(k_1)}_m=\mathbf{1}(k_1<m\le k_2)$ for banding, the difference is
\begin{equation}\label{pl.T.diff}
  \hat{f}_{k_2}(x)-\hat{f}_{k_1}(x)=\frac{1}{n}\sum_{t=1}^{n}\mathbf{x}_t^\T\Big(\frac{1}{2\pi}\sum_{m=k_1+1}^{k_2}\frac{\varepsilon_m\cos(mx)}{p-m}\mathbf{A}_m\Big)\mathbf{x}_t,
\end{equation}
where we define $\hat{f}_{-1}(x)=0$. Since $k_2\le p/2$, we have $p-m\ge p/2$ for all $m\le k_2$. Combining this with $\lVert\mathbf A_m\rVert_F^2=(p-m)/2$ for $m\ge1$ and $\lVert\mathbf A_0\rVert_F^2=p$, we have $\varepsilon_m^2\lVert\mathbf A_m\rVert_F^2/(p-m)^2\le 4/p$ for every $m$. Using the fact that the $\mathbf{A}_m$ have disjoint supports,
\begin{equation*}
\sup_{x\in[-\pi,\pi]}\Big\lVert \Big(\frac{p}{k_2-k_1}\Big)^{1/2}\frac{1}{2\pi}\sum_{m=k_1+1}^{k_2}\frac{\varepsilon_m\cos(mx)}{p-m}\mathbf{A}_m\Big\rVert_F^2
\le\frac{p}{(2\pi)^2(k_2-k_1)}\cdot(k_2-k_1)\frac{4}{p}=\frac{4}{(2\pi)^2}.
\end{equation*}
Moreover, since $\lVert\mathbf A_m\rVert\leq1$,
\begin{equation*}
\sup_{x\in[-\pi,\pi]}\Big\lVert \Big(\frac{p}{k_2-k_1}\Big)^{1/2}\frac{1}{2\pi}\sum_{m=k_1+1}^{k_2}\frac{\varepsilon_m\cos(mx)}{p-m}\mathbf{A}_m\Big\rVert
\le\frac{1}{2\pi}\Big(\frac{p}{k_2-k_1}\Big)^{1/2}(k_2-k_1)\frac{4}{p}=\frac{2}{\pi}\Big(\frac{k_2-k_1}{p}\Big)^{1/2}.
\end{equation*}
It then follows from (A1) that for all $-1\le k_1<k_2\le\tilde K_{n,p}$, all $x\in[-\pi,\pi]$, and all $0<s\le(\tilde C_2/C_2)\{p/(k_2-k_1)\}^{1/2}$,
\begin{equation}\label{pl.T.1}
\text{pr}\bigg((2\pi)\Big(\frac{p}{k_2-k_1}\Big)^{1/2}\Big|\{\hat{f}_{k_2}(x)-\hat{f}_{k_1}(x)\}-\{E(\hat{f}_{k_2}(x))-E(\hat{f}_{k_1}(x))\}\Big|>s\bigg)\leq C_1\exp\Big(-\frac{C_2ns^2}{4}\Big),
\end{equation}
where $C_1$, $C_2$ and $\tilde C_2$ are the constants in (A1).

To bound the supremum over $x \in [-\pi, \pi]$, let $G_{k_1, k_2}(x) = \{ \hat{f}_{k_2}(x) - \hat{f}_{k_1}(x) \} - E \{ \hat{f}_{k_2}(x) - \hat{f}_{k_1}(x) \}$. Observe that $G_{k_1, k_2}(x)$ is a trigonometric polynomial of degree at most $k_2$. Let $A_{\theta}$ be the set of midpoints of $N=\lceil(np)^{\theta}\rceil$ equal subintervals of $[-\pi,\pi]$ for some $\theta>1$, and let $\delta=2\pi/N\le2\pi(np)^{-\theta}$ denote their common length. 
For any $x \in [-\pi, \pi]$, choosing $x_i \in A_{\theta}$ such that $|x - x_i| \leq \delta/2$, the Mean Value Theorem implies
\begin{equation*}
|G_{k_1, k_2}(x)| \leq |G_{k_1, k_2}(x_i)| + \frac{\delta}{2} \sup_{y \in [-\pi, \pi]} |G_{k_1, k_2}'(y)|.
\end{equation*}
According to the Bernstein-type inequality for trigonometric polynomials (e.g., \citealp{DL1993}, Chapter 4), we have $\sup_y |G_{k_1, k_2}'(y)| \leq k_2 \sup_y |G_{k_1, k_2}(y)|$. Consequently,
\begin{equation*}
|G_{k_1, k_2}(x)| \leq \max_{x_i \in A_{\theta}} |G_{k_1, k_2}(x_i)| + \frac{\delta k_2}{2} \sup_{y \in [-\pi, \pi]} |G_{k_1, k_2}(y)|.
\end{equation*}
Taking the supremum over $x \in [-\pi, \pi]$ on the left-hand side and rearranging the terms, we obtain
\begin{equation}\label{pl.T.discretization}
\sup_{x \in [-\pi, \pi]} |G_{k_1, k_2}(x)| \leq \left( 1 - \frac{\delta k_2}{2} \right)^{-1} \sup_{x_i \in A_{\theta}} |G_{k_1, k_2}(x_i)|,
\end{equation}
where $\delta k_2/2\le\pi k_2(np)^{-\theta}\le(\pi/2)(np)^{1-\theta}\to0$ because $k_2\le p/2$.

Fix $c>0$ and take $s=2\pi c(\log(np)/n)^{1/2}$ in \eqref{pl.T.1}. This choice is valid, i.e.\ $s\le(\tilde C_2/C_2)\{p/(k_2-k_1)\}^{1/2}$, for all sufficiently large $np$, because $(k_2-k_1)\log(np)\le(\tilde K_{n,p}+1)\log(np)=o(np)$ by \eqref{Kn.T0}. Hence, for all sufficiently large $np$,
\begin{equation}\label{pl.T.1.2}
\begin{split}
    & \text{pr}\bigg(\sup\limits_{x\in A_{\theta}} |G_{k_1, k_2}(x)|>c\bigg({\frac{(k_2-k_1)\log (np)}{np}}\bigg)^{1/2}\bigg) \\
   \leq  & N\sup\limits_{x\in A_{\theta}}\text{pr}\bigg( |G_{k_1, k_2}(x)|>c\bigg({\frac{(k_2-k_1)\log (np)}{np}}\bigg)^{1/2}\bigg)\\
   \leq &2C_1(np)^{\theta}\exp(-C_2\pi^2c^2\log(np)).
\end{split}
\end{equation}
By \eqref{pl.T.discretization}, \eqref{pl.T.1.2}, and the fact that
\begin{equation*}
\lVert(\tilde{\bm{\Sigma}}_{k_2}-\tilde{\bm{\Sigma}}_{k_1})-(\bm{\Sigma}_{k_2}-\bm{\Sigma}_{k_1})\rVert\leq 2\pi\sup_{x \in [-\pi, \pi]} |G_{k_1, k_2}(x)|,
\end{equation*}
we have for all $c>0$ and all sufficiently large $np$,
\begin{equation}\label{pl.T.2}
\begin{split}
    & \text{pr}\bigg(\bigcup_{-1\leq k_1\leq k_2\leq \tilde{K}_{n,p}}\bigg\{\lVert(\tilde{\bm{\Sigma}}_{k_2}-\tilde{\bm{\Sigma}}_{k_1})-(\bm{\Sigma}_{k_2}-\bm{\Sigma}_{k_1})\rVert>c\bigg({\frac{(k_2-k_1)\log (np)}{np}}\bigg)^{1/2}\bigg\}\bigg) \\
   \leq  & (\tilde{K}_{n,p}+2)^2\sup\limits_{-1\leq k_1\leq k_2\leq \tilde{K}_{n,p}}\text{pr}\bigg(\sup_{x \in [-\pi, \pi]} |G_{k_1, k_2}(x)|>\frac{c}{2\pi}\bigg({\frac{(k_2-k_1)\log (np)}{np}}\bigg)^{1/2}\bigg)\\
   \leq & (\tilde{K}_{n,p}+2)^2\Big\{2C_1(np)^{\theta}\exp\Big(-\frac{1}{4}C_2{c}^2\log(np)\Big(1-\frac{\pi\tilde{K}_{n,p}}{(np)^{\theta}}\Big)^2\Big)\Big\}.
\end{split}
\end{equation}
Thus, fixing $\theta>1$ and choosing $c$ in \eqref{pl.T.2} satisfying $c>2\{(2+\theta+\xi_2+\epsilon_2)/C_2\}^{1/2}$ for some small $\epsilon_2>0$, we have, for all sufficiently large $np$,
\begin{equation*}
(\tilde{K}_{n,p}+2)^2\Big\{2C_1(np)^{\theta}\exp\Big(-\frac{1}{4}C_2c^2\log(np)\Big(1-\frac{\pi\tilde{K}_{n,p}}{(np)^{\theta}}\Big)^2\Big)\Big\} \leq (np)^{-\xi_2},
\end{equation*}
using $\tilde K_{n,p}+2\le p/2+2\le p\le np$ for $p\ge4$ and $\pi\tilde K_{n,p}(np)^{-\theta}\to0$. This implies that, letting $\theta$ be sufficiently close to $1$ and $\epsilon_2$ sufficiently close to $0$, we obtain the desired result \eqref{l.T.1}, with $c_2^\star(\xi_2)$ chosen to satisfy $c_2^\star(\xi_2)>c^{\prime\prime}(\xi_2)/C_2^{1/2}$, where $c^{\prime\prime}(\xi_2):=2(3+\xi_2)^{1/2}$.
\end{proof}

\section{Proofs of Theorems \ref{th.B}--\ref{th.T.inv} and
\eqref{pr.B.1}}
\label{S2}
\begin{proof}[of Theorem \ref{th.B}]
We only provide the proof for the banding estimator; it proceeds in three steps.  The argument for the tapering estimator is analogous. The only differences are that the bias bound in $\mathcal F_\alpha$ carries an extra factor $2^\alpha$, which affects only the constants  $G_1$ and $c_{2L}$, and that $\hat{\bm\Sigma}_k=\hat{\bm\Sigma}$ is guaranteed only for $k\ge 2(p-1)$ rather than for $k\ge p-1$ as for banding. Accordingly, the two cases in Step (3) are split at $K_n\le 2(p-1)$ and $K_n>2(p-1)$, and in Case~(ii) one uses $k_2=2(p-1)$ in place of $k_2=p-1$.\\
\noindent
\underline{Step (1): Control the estimation bias}. Define
\begin{equation}\label{pt.B.1}
\tilde{S}_n=\{k:0\leq k\leq K_n,\ \lVert\bm{\Sigma}-\bm{\Sigma}_k\rVert^2\leq G_1\max\{n^{-2\alpha/(2\alpha+1)},\frac{\log p}{n}\}\},
\end{equation}
for some large positive constant $G_1$. Let $b(n,p)=\max\{n^{-2\alpha/(2\alpha+1)},(\log p/{n})\}$. Consider a sequence of positive integers $\{k_{1,n}\}$ satisfying $c_{1L}\leq k_{1,n}/n^{1/(2\alpha+1)}\leq c_{1U}$ for some $c_{1L},c_{1U}>0$. 
Condition \eqref{Kn} ensures $k_{1,n}\leq K_n$ for all large $n$. By letting $G_1\geq M_1^2c_{1L}^{-2\alpha}$, it follows from the assumption $\bm{\Sigma}\in\mathcal{F}_{\alpha}$ that $\{k:k_{1,n}\leq k\leq K_n\}\subseteq\tilde{S}_n$ for all large $n$. Denote $D_{1n}=\bigcap_{-1\leq k_1\leq k_2\leq K_n}\{\lVert(\hat{\bm{\Sigma}}_{k_2}-\hat{\bm{\Sigma}}_{k_1})-(\bm{\Sigma}_{k_2}-\bm{\Sigma}_{k_1})\rVert\leq c_1^\star\{({k_2+1+\log p)}/{n}\}^{1/2}\}$, with $c_1^\star=c_1^\star(\theta_1)$ and $\theta_1=2+\epsilon$ as in \eqref{c B}. On $\{\hat{k}_n\notin\tilde{S}_n\}\cap D_{1n}$ with sufficiently large $G_1$, we have, for all large $n$,
\begin{equation}\label{pt.B.2}
\begin{split}
   (c_B+1)\frac{k_{1,n}}{n}  &> c_B\frac{(k_{1,n}+1)}{n} \geq \lVert\hat{\bm{\Sigma}}_{k_{1,n}}-\hat{\bm{\Sigma}}_{\hat{k}_n}\rVert^2 \\
     & \geq \frac{1}{3}\lVert\bm{\Sigma}-\bm{\Sigma}_{\hat{k}_n}\rVert^2-\lVert\bm{\Sigma}-\bm{\Sigma}_{k_{1,n}}\rVert^2-\lVert(\hat{\bm{\Sigma}}_{k_{1,n}}-\hat{\bm{\Sigma}}_{\hat{k}_n})-(\bm{\Sigma}_{k_{1,n}}-\bm{\Sigma}_{\hat{k}_n})\rVert^2\\
     & > \frac{1}{3}G_1b(n,p)-M_1^2k_{1,n}^{-2\alpha}-{c_1^\star}^2\left(\frac{k_{1,n}+1+\log p}{n}\right),
\end{split}
\end{equation}
where the inequality in the second line follows from the fact that for any real matrices $\mathbf{A}$, $\mathbf{B}$, and $\mathbf{C}$ of the same dimension, $\lVert \mathbf{A}+\mathbf{B}+\mathbf{C}\rVert^2\leq (\lVert \mathbf{A}\rVert+\lVert \mathbf{B}\rVert+\lVert \mathbf{C}\rVert)^2\leq 3(\lVert \mathbf{A}\rVert^2+\lVert \mathbf{B}\rVert^2+\lVert \mathbf{C}\rVert^2)$. Equation \eqref{pt.B.2} leads to
\begin{equation}\label{pt.B.3}
\begin{cases}
  \{(c_B+1)c_{1U}+M_1^2c_{1L}^{-2\alpha}+{c_1^\star}^2(c_{1U}+2)\}n^{-2\alpha/(2\alpha+1)}> \frac{1}{3}G_1n^{-2\alpha/(2\alpha+1)} , & \mbox{if } \log p\leq n^{\frac{1}{2\alpha+1}} \\
  \{(c_B+1)c_{1U}+M_1^2c_{1L}^{-2\alpha}+{c_1^\star}^2(c_{1U}+2)\}\frac{\log p}{n}> \frac{1}{3}G_1\frac{\log p}{n}, & \mbox{if }\log p\geq n^{\frac{1}{2\alpha+1}}.
\end{cases}
\end{equation}
Therefore, for all large $n$,
\begin{equation}\label{pt.B.4}
\text{pr}(\hat{k}_n\notin\tilde{S}_n)\leq \text{pr}(D^c_{1n}),
\end{equation}
provided $G_1\geq3\{(c_B+1)c_{1U}+M_1^2c_{1L}^{-2\alpha}+{c_1^\star}^2(c_{1U}+2)\}$.\\

\noindent
\underline{Step (2): Control the estimation variance}. Let $\{k_{2,n}\}$ be another sequence of positive integers satisfying $c_{2L}\leq k_{2,n}/\max\{n^{1/(2\alpha+1)},\log p\}\leq c_{2U}$ for some $c_{2U}\geq c_{2L}\geq c_{1U}$. On $\{\hat{k}_n>k_{2,n}\}$, by the definition of $\hat{k}_n$, there exists $K_n\geq k_{2,n}^\star>k_{2,n}$ such that
\begin{equation}\label{pt.B.5}
c_B\frac{(k_{2,n}^\star+1)}{n}<\lVert\hat{\bm{\Sigma}}_{k_{2,n}^\star}-\hat{\bm{\Sigma}}_{k_{2,n}}\rVert^2.
\end{equation}
Under \eqref{c B}, there exists a sufficiently small $\eta>0$ such that $c_B>(1+\eta)(c_1^{\star})^2$; then, on $\{\hat{k}_n>k_{2,n}\}\cap D_{1n}$, it follows that
\begin{equation}\label{pt.B.6}
\begin{split}
     c_B\frac{k_{2,n}^\star}{n}& < c_B\frac{(k_{2,n}^\star+1)}{n} <\lVert\hat{\bm{\Sigma}}_{k_{2,n}^\star}-\hat{\bm{\Sigma}}_{k_{2,n}}\rVert^2 \\
     & \leq (1+\eta^{-1})\lVert\bm{\Sigma}_{k_{2,n}^\star}-\bm{\Sigma}_{k_{2,n}}\rVert^2+(1+\eta)\lVert(\hat{\bm{\Sigma}}_{k_{2,n}^\star}-\hat{\bm{\Sigma}}_{k_{2,n}})-(\bm{\Sigma}_{k_{2,n}^\star}-\bm{\Sigma}_{k_{2,n}})\rVert^2 \\
     & \leq (1+\eta^{-1})M_1^2k_{2,n}^{-2\alpha}+(1+\eta){c_1^\star}^2\left(\frac{k_{2,n}^\star+1+\log p}{n}\right),
\end{split}
\end{equation}
yielding
\begin{equation}\label{pt.B.7}
\begin{cases}
  \{(c_B-(1+\eta){c_1^\star}^2)c_{2L}-(1+\eta){c_1^\star}^2\}n^{-2\alpha/(2\alpha+1)}\leq (1+\eta^{-1})M_1^2c_{2L}^{-2\alpha}n^{-2\alpha/(2\alpha+1)} , & \mbox{if } \log p\leq n^{\frac{1}{2\alpha+1}} \\
  \{(c_B-(1+\eta){c_1^\star}^2)c_{2L}-(1+\eta){c_1^\star}^2\}\frac{\log p}{n}\leq (1+\eta^{-1})M_1^2c_{2L}^{-2\alpha}\frac{\log p}{n}, & \mbox{if }\log p\geq n^{\frac{1}{2\alpha+1}}.
\end{cases}
\end{equation}
Hence,
\begin{equation}\label{pt.B.8}
\text{pr}(\hat{k}_n>k_{2,n})\leq \text{pr}(D^c_{1n}),
\end{equation}
provided $c_B>(1+\eta){c_1^\star}^2$ and $c_{2L}$ is large enough that $\{(c_B-(1+\eta){c_1^\star}^2)c_{2L}-(1+\eta){c_1^\star}^2\}>(1+\eta^{-1})M_1^2c_{2L}^{-2\alpha}$.\\

\noindent
\underline{Step (3): Combining Steps (1) and (2)}. 
Steps (1) and (2) hold for every $p$ satisfying \eqref{np}. We next distinguish two cases.\\
\noindent\textit{Case (i): $K_n\leq p-1$}. 
Let $D^\star_{1n}=\{\hat{k}_n\in\tilde{S}_n\}\cap\{\hat{k}_n\leq k_{2,n}\}$ and decompose
\begin{equation}\label{pt.B.9}
\begin{split}
   E\lVert\hat{\bm{\Sigma}}_{\hat{k}_n}-\bm{\Sigma}\rVert^2 = & E\lVert\hat{\bm{\Sigma}}_{\hat{k}_n}-\bm{\Sigma}\rVert^2\mathbf{1}(D_{1n}\cap D_{1n}^\star)  +E\lVert\hat{\bm{\Sigma}}_{\hat{k}_n}-\bm{\Sigma}\rVert^2\mathbf{1}((D_{1n}\cap D_{1n}^\star)^c) 
    :=  (I)+(II).
\end{split}
\end{equation}
Since on $D_{1n}\cap D_{1n}^\star$,
\begin{equation}\label{pt.OH.11}
\begin{split}
   \lVert\hat{\bm{\Sigma}}_{\hat{k}_n}-\bm{\Sigma}\rVert \leq  & \lVert\hat{\bm{\Sigma}}_{\hat{k}_n}-{\bm{\Sigma}}_{\hat{k}_n}\rVert+\lVert {\bm{\Sigma}}_{\hat{k}_n}-\bm{\Sigma}\rVert \\
     \leq& c_1^\star\big({\frac{k_{2,n}+1+\log p}{n}}\big)^{1/2}+G_1^{1/2}[\max\{n^{-2\alpha/(2\alpha+1)},\frac{\log p}{n}\}]^{1/2}\\
     \leq& c_1^\star (c_{2U}+2)^{1/2}(n^{-2\alpha/(2\alpha+1)}+\frac{\log p}{n})^{1/2}+G_1^{1/2}(n^{-2\alpha/(2\alpha+1)}+\frac{\log p}{n})^{1/2},
\end{split}
\end{equation}
it follows that
\begin{equation}\label{pt.OH.7}
(I)\leq C\Big(n^{-2\alpha/(2\alpha+1)}+\frac{\log p}{n}\Big).
\end{equation}
Next, by H\"{o}lder's inequality, we have
\begin{equation}\label{pt.OH.8-2}
   (II)\leq  (E\lVert\hat{\bm{\Sigma}}_{\hat{k}_n}-\bm{\Sigma}\rVert^{2q})^{1/q}\{\text{pr}((D_{1n}\cap D_{1n}^\star)^c)\}^{1/q^\prime},
\end{equation}
where $1<q,q^\prime<\infty$ and $1/q+1/q^\prime=1$. Minkowski's inequality further gives
\begin{equation}\label{pt.B.part3.1}
(E\lVert\hat{\bm{\Sigma}}_{\hat{k}_n}-\bm{\Sigma}\rVert^{2q})^{1/q}\leq C\{(E\lVert\hat{\bm{\Sigma}}_{\hat{k}_n}-\bm{\Sigma}_{\hat{k}_n}\rVert^{2q})^{1/q}+(E\lVert{\bm{\Sigma}}_{\hat{k}_n}-\bm{\Sigma}\rVert^{2q})^{1/q}\}.
\end{equation}
It follows from \eqref{bandable} that
\begin{equation}\label{pt.B.part3.2}
(E\lVert{\bm{\Sigma}}_{\hat{k}_n}-\bm{\Sigma}\rVert^{2q})^{1/q}\leq C.
\end{equation}
Using (A1), (A2), the second part of \eqref{Kn}, and straightforward algebraic manipulations, we obtain
\begin{equation}\label{pt.B.part3.3}
(E\lVert\hat{\bm{\Sigma}}_{\hat{k}_n}-\bm{\Sigma}_{\hat{k}_n}\rVert^{2q})^{1/q}\leq(E\lVert\hat{\bm{\Sigma}}_{\hat{k}_n}-\bm{\Sigma}_{\hat{k}_n}\rVert_F^{2q})^{1/q}\leq(E\lVert\hat{\bm{\Sigma}}_{K_n}-\bm{\Sigma}_{K_n}\rVert_F^{2q})^{1/q}\leq C\frac{K_np}{n}\leq Cp.
\end{equation}
Hence $(E\lVert\hat{\bm{\Sigma}}_{\hat{k}_n}-\bm{\Sigma}\rVert^{2q})^{1/q}\leq Cp$ for every fixed $q$. Moreover, by Lemma \ref{lm.3.1} with $\xi_1=\theta_1=2+\epsilon$, \eqref{pt.B.4} and \eqref{pt.B.8}, for all large $n$,
\begin{equation*}
\{\text{pr}((D_{1n}\cap D_{1n}^\star)^c)\}^{1/q^\prime}\leq\{\text{pr}({D_{1n}}^c)+\text{pr}({D_{1n}^\star}^c)\}^{1/q^\prime}\leq Cp^{-\theta_1/q^\prime}.
\end{equation*}
Choosing $q^\prime=1+\epsilon/2$, so that $\theta_1/q^\prime=2$, one obtains
\begin{equation}\label{pt.OH.12}
\{\text{pr}((D_{1n}\cap D_{1n}^\star)^c)\}^{1/q^\prime}\leq Cp^{-2}.
\end{equation}
Therefore $(II)\leq Cp\cdot p^{-2}=Cp^{-1}$.
Since $\max\{n^\nu,\log p\}=o(K_n)$ for every $\nu\in(0,1)$, we have $p>K_n\geq n^{\nu}$ for all large $n$ and every $\nu\in(0,1)$. Fix $\nu\in(\max\{\frac{1}{2\alpha+1},\frac{2\alpha}{2\alpha+1}\},1)$; then $p^{-1}\leq n^{-\nu}\leq n^{-2\alpha/(2\alpha+1)}$, so that $(II)\leq Cp^{-1}\leq Cn^{-2\alpha/(2\alpha+1)}$. Combining this with \eqref{pt.B.9} and \eqref{pt.OH.7},
\begin{equation}\label{pt.B.part3.4}
E\lVert\hat{\bm{\Sigma}}_{\hat{k}_n}-\bm{\Sigma}\rVert^2\leq C\Big(n^{-2\alpha/(2\alpha+1)}+\frac{\log p}{n}\Big)\leq C\,\frac{p}{n},
\end{equation}
where the last inequality uses $n^{-2\alpha/(2\alpha+1)}\leq n^{\nu-1}\leq p/n$ and $\log p\leq p$.

\noindent\textit{Case (ii): $K_n\geq p$}.
For banding, $\hat{\bm{\Sigma}}_{k}=\hat{\bm{\Sigma}}$ for all $k\geq p-1$. Hence, for any $k_1\geq p-1$, $\mathrm{IC}_B(k_1,k_2)=c_B(k_2+1)/n>0$ for all $k_2\geq k_1$, so $\hat{k}_n\leq p-1\leq K_n$. Applying the definition of $\hat{k}_n$ with $k_2=p-1$ gives
\begin{equation}\label{pt.B.part3.5}
\lVert\hat{\bm{\Sigma}}-\hat{\bm{\Sigma}}_{\hat{k}_n}\rVert^2\leq c_B\frac{p}{n}.
\end{equation}
By \eqref{pt.B.part3.5} and Minkowski's inequality, for every fixed $q$,
\[
(E\lVert\hat{\bm{\Sigma}}_{\hat{k}_n}-\bm{\Sigma}\rVert^{2q})^{1/q}\leq C\Big\{\frac{p}{n}+(E\lVert\hat{\bm{\Sigma}}-\bm{\Sigma}\rVert_F^{2q})^{1/q}\Big\}.
\]
Under (A1) and (A2), it can be verified that $E|\hat\sigma_{ij}-\sigma_{ij}|^{2q}\leq Cn^{-q}$ uniformly in $(i,j)$, so $(E\lVert\hat{\bm{\Sigma}}-\bm{\Sigma}\rVert_F^{2q})^{1/q}\leq\sum_{i,j}(E|\hat\sigma_{ij}-\sigma_{ij}|^{2q})^{1/q}\leq Cp^2/n$. Hence
\begin{equation}\label{pt.B.part3.6}
(E\lVert\hat{\bm{\Sigma}}_{\hat{k}_n}-\bm{\Sigma}\rVert^{2q})^{1/q}\leq C\,\frac{p^2}{n}\qquad\text{for every fixed }q.
\end{equation}

We first derive the bound with $p/n$. On $D_{1n}$ (applied with $k_1=-1$ and $k_2=p-1\leq K_n$, for which $\hat{\bm{\Sigma}}_{k_2}-\hat{\bm{\Sigma}}_{k_1}-(\bm{\Sigma}_{k_2}-\bm{\Sigma}_{k_1})=\hat{\bm{\Sigma}}-\bm{\Sigma}$), we have $\lVert\hat{\bm{\Sigma}}-\bm{\Sigma}\rVert^2\leq {c_1^\star}^2(p+\log p)/n\leq 2{c_1^\star}^2p/n$. Together with \eqref{pt.B.part3.5} and $\lVert\hat{\bm{\Sigma}}_{\hat{k}_n}-\bm{\Sigma}\rVert^2\leq 2\lVert\hat{\bm{\Sigma}}_{\hat{k}_n}-\hat{\bm{\Sigma}}\rVert^2+2\lVert\hat{\bm{\Sigma}}-\bm{\Sigma}\rVert^2$, this gives
\[
E\lVert\hat{\bm{\Sigma}}_{\hat{k}_n}-\bm{\Sigma}\rVert^2\mathbf{1}(D_{1n})\leq(2c_B+4{c_1^\star}^2)\frac{p}{n}.
\]
On $D_{1n}^c$, the Cauchy--Schwarz inequality, \eqref{pt.B.part3.6} with $q=2$, and Lemma \ref{lm.3.1} with $\xi_1=\theta_1$ give
\[
E\lVert\hat{\bm{\Sigma}}_{\hat{k}_n}-\bm{\Sigma}\rVert^2\mathbf{1}(D_{1n}^c)\leq(E\lVert\hat{\bm{\Sigma}}_{\hat{k}_n}-\bm{\Sigma}\rVert^{4})^{1/2}\{\text{pr}(D_{1n}^c)\}^{1/2}\leq C\,\frac{p^2}{n}\,p^{-\theta_1/2}=C\,\frac{p^{1-\epsilon/2}}{n}\leq C\,\frac{p}{n}.
\]
Therefore
\begin{equation}\label{pt.B.part3.7}
E\lVert\hat{\bm{\Sigma}}_{\hat{k}_n}-\bm{\Sigma}\rVert^2\leq C\,\frac{p}{n}.
\end{equation}

We next derive the bound with $n^{-2\alpha/(2\alpha+1)}+\log p/n$. The bounds \eqref{pt.B.9}, \eqref{pt.OH.7}, \eqref{pt.OH.8-2} and \eqref{pt.OH.12} do not depend on the relation between $K_n$ and $p$, so they remain valid. By \eqref{pt.OH.8-2}, \eqref{pt.OH.12}, and \eqref{pt.B.part3.6},
\[
(II)\leq C\,\frac{p^2}{n}\cdot p^{-2}=\frac{C}{n}\leq Cn^{-2\alpha/(2\alpha+1)},
\]
and combining this with \eqref{pt.B.9} and \eqref{pt.OH.7},
\begin{equation}\label{pt.B.part3.8}
E\lVert\hat{\bm{\Sigma}}_{\hat{k}_n}-\bm{\Sigma}\rVert^2\leq C\Big(n^{-2\alpha/(2\alpha+1)}+\frac{\log p}{n}\Big).
\end{equation}

\medskip
\noindent
By \eqref{pt.B.part3.4} in Case~(i) and \eqref{pt.B.part3.7}--\eqref{pt.B.part3.8} in Case~(ii),
\[
\sup_{\bm{\Sigma}\in\mathcal{F}_{\alpha}(M_0,M_1)}E\lVert\hat{\bm{\Sigma}}_{\hat{k}_n}-\bm{\Sigma}\rVert^2\leq C\min\Big\{n^{-2\alpha/(2\alpha+1)}+\frac{\log p}{n},\ \frac{p}{n}\Big\},
\]
which is \eqref{t.B.1}.
\end{proof}

\begin{proof}[of Theorem~\ref{th.T}]
We follow Steps~(1)--(3) in the proof of Theorem~\ref{th.B}.
Cases~(i) and~(ii) of Theorem~\ref{th.T} both imply
\eqref{Kn.T0}, so Lemma~\ref{lm.T.1} applies in either case.
Since $\mathcal{G}_{1,\alpha}(\bar{M}) \subset
\mathcal{F}_{\alpha}(M_0,M_1)$ for suitable constants $M_0$ and $M_1$,
the proof of Theorem~\ref{th.B} gives
\begin{equation}\label{pt.T.1}
    \lVert\bm{\Sigma}_k-\bm{\Sigma}\rVert\leq Ck^{-\alpha},
    \qquad k\geq1.
\end{equation}
For the variance part, the bound in Lemma~\ref{lm.3.1} is replaced
by the concentration result of Lemma~\ref{lm.T.1}.
Let $b_{n,p}=\{np/\log(np)\}^{1/(2\alpha+1)}$.
By \eqref{Kn.T}, $\lceil b_{n,p}\rceil$ is a candidate bandwidth,
so Step~(1) applies with this choice. For Step~(2), let
$j=\lceil D b_{n,p}\rceil$ for a sufficiently large constant $D$.
If $j\leq\tilde K_{n,p}$, the argument of Step~(2) under
\eqref{c T} gives $\tilde k_{n,p}\leq j$ on the event in
\eqref{l.T.1} with $\xi_2=\theta_2$. Otherwise,
$\tilde k_{n,p}\leq\tilde K_{n,p}<j$ by definition.

In Step~(3), since $\tilde K_{n,p}\leq\lfloor p/2\rfloor\leq p-1$
for large $p$, only the analogue of Case~(i) in the proof of
Theorem~\ref{th.B} arises, and we decompose
$E\lVert\tilde{\bm\Sigma}_{\tilde k_{n,p}}-\bm\Sigma\rVert^2$
into (I) and (II) as in \eqref{pt.B.9}. On the event in
\eqref{l.T.1} with $\xi_2=\theta_2$, Step~(2) gives
$\tilde k_{n,p}\leq j$ in either case. Taking $k_1=-1$ and
$k_2=\tilde k_{n,p}$ in \eqref{l.T.1}, we obtain
\[
\bigl\lVert\tilde{\bm\Sigma}_{\tilde k_{n,p}}
           -\bm\Sigma_{\tilde k_{n,p}}\bigr\rVert^2
\leq C(j+1)\frac{\log(np)}{np}
\leq C\left\{\frac{\log(np)}{np}\right\}^{2\alpha/(2\alpha+1)}.
\]
Together with the bias bound from Step~(1), this gives
$(\mathrm{I})\leq C\{\log(np)/(np)\}^{2\alpha/(2\alpha+1)}$.
For (II), Hölder's inequality gives, as in \eqref{pt.OH.8-2},
\[
(\mathrm{II})\leq
\bigl(E\lVert\tilde{\bm\Sigma}_{\tilde k_{n,p}}
             -\bm\Sigma\rVert^{2q}\bigr)^{1/q}
\bigl\{\mathrm{pr}\bigl((D_{2n}\cap D_{2n}^\star)^c\bigr)
\bigr\}^{1/q'},
\]
where $D_{2n}$ and $D_{2n}^\star$ are the Toeplitz analogues of
$D_{1n}$ and $D_{1n}^\star$. Here the moment bound
\eqref{pt.B.part3.3} is replaced by a sharper one. Applying (A1)
to the quadratic form representation of $\tilde\sigma_m$ used in
the proof of Lemma~\ref{lm.T.1}, namely
$\tilde\sigma_m=n^{-1}\sum_{t=1}^n
\mathbf x_t^\T\{\mathbf A_m/(p-m)\}\mathbf x_t$, yields
$(E|\tilde\sigma_m-\sigma_m|^{2q})^{1/q}\leq C/(np)$ for
$0\leq m\leq\tilde K_{n,p}\leq p/2$. Hence, by Minkowski's
inequality and
$\lVert\tilde{\bm\Sigma}_k-\bm\Sigma_k\rVert
\leq\sum_{|m|\leq k}|\tilde\sigma_m-\sigma_m|$
for all $k\leq\tilde K_{n,p}$,
\begin{equation}\label{pt.T.moment}
\bigl(E\lVert\tilde{\bm\Sigma}_{\tilde k_{n,p}}
             -\bm\Sigma\rVert^{2q}\bigr)^{1/q}
\leq C\left(1+\frac{\tilde K_{n,p}^2}{np}\right)
\leq C\left(1+\frac{p}{n}\right),
\end{equation}
where the constant $C$ accounts for the bias part, which is bounded
as in \eqref{pt.B.part3.2}. Take $q'=1+\epsilon/2$.
By Lemma~\ref{lm.T.1} with $\xi_2=\theta_2=2+\epsilon$ and the
Toeplitz analogues of \eqref{pt.B.4} and \eqref{pt.B.8},
\[
\bigl\{\mathrm{pr}\bigl((D_{2n}\cap D_{2n}^\star)^c\bigr)
\bigr\}^{1/q'}
\leq C(np)^{-2}.
\]
Therefore $(\mathrm{II})\leq C(1+p/n)(np)^{-2}\leq C(np)^{-1}
\leq C\{\log(np)/(np)\}^{2\alpha/(2\alpha+1)}$,
which yields \eqref{t.T.1}.

Regarding \eqref{t.T.2}, equations~(10) and~(21) of \citet{Cai2013}
give \eqref{pt.T.1} for the tapering estimator over
$\mathcal G_{2,\alpha}$ when $k$ is even and positive.
For odd $k\geq3$, the weights in \eqref{tapering.weight} and the
Fourier coefficient bound $|\sigma_m|\leq C m^{-\alpha}$ give
\[
\lVert\bm\Sigma_k-\bm\Sigma_{k-1}\rVert
\leq \frac{4}{k}\sum_{(k-1)/2<m<k}|\sigma_m|
\leq Ck^{-\alpha}.
\]
Thus \eqref{pt.T.1} also holds for odd $k\geq3$ by the triangle
inequality. For $k=0,1$, the tapering bias is uniformly bounded
since $\bm\Sigma_k=\sigma_0 \mathbf{I}_p$ and
$\lVert\bm\Sigma\rVert\leq2\pi\bar M_0$.
The proof then proceeds as for \eqref{t.T.1}.
\end{proof}

\begin{proof}[of \eqref{pr.B.1}]
The proof follows a three-step structure analogous to that of Theorem~\ref{th.B}. To avoid redundancy, we focus on the specific refinements required for the bias and variance bounds, with all notation remaining consistent with the proof of Theorem~\ref{th.B}.

\medskip
\noindent\underline{Step (1): Control of the estimation bias}. On the event $\{k^\star_n \notin \tilde{S}_n\} \cap D_{1n}$, in place of \eqref{pt.B.2}, the oracle criterion yields
\begin{equation}\label{pp.B.2}
\begin{split}
   c_B\frac{(k_{1,n}-k^\star_n)}{n}  & \geq \lVert\hat{\bm{\Sigma}}_{k^\star_n}-{\bm{\Sigma}}\rVert^2-\lVert\hat{\bm{\Sigma}}_{k_{1,n}}-{\bm{\Sigma}}\rVert^2 \\
     & \geq \frac{1}{2}\lVert\bm{\Sigma}-\bm{\Sigma}_{k^\star_n}\rVert^2-\lVert\hat{\bm{\Sigma}}_{k^\star_n}-\bm{\Sigma}_{k^\star_n}\rVert^2
     -2\lVert\bm{\Sigma}-\bm{\Sigma}_{k_{1,n}}\rVert^2-2\lVert\hat{\bm{\Sigma}}_{k_{1,n}}-\bm{\Sigma}_{k_{1,n}}\rVert^2\\
     & > \frac{1}{2}G_1b(n,p)-2M_1^2k_{1,n}^{-2\alpha}-{c_1^\star}^2\left(\frac{2k_{1,n}+k^\star_n+3+3\log p}{n}\right),
\end{split}
\end{equation}
resulting in a contradiction, as the approximation error $\lVert\bm{\Sigma}-\bm{\Sigma}_{k^\star_n}\rVert^2$ associated with an underfitted bandwidth dominates the penalty, the optimal-order bias, and the variance terms when $G_1$ is sufficiently large.

\medskip
\noindent\underline{Step (2): Control of the estimation variance}. Similarly, on $\{k^\star_n>k_{2,n}\}\cap D_{1n}$, \eqref{pt.B.6} is replaced by
\begin{equation}\label{pp.B.6}
\begin{split}
     c_B\frac{(k_{2,n}-k_{1,n})}{n}& < c_B\frac{(k^\star_n-k_{1,n})}{n} <\lVert\hat{\bm{\Sigma}}_{k_{1,n}}-{\bm{\Sigma}}\rVert^2-\lVert\hat{\bm{\Sigma}}_{k^\star_n}-{\bm{\Sigma}}\rVert^2 \\
     & \leq (1+\eta^{-1})\lVert\bm{\Sigma}_{k_{1,n}}-\bm{\Sigma}\rVert^2+(1+\eta)\lVert\hat{\bm{\Sigma}}_{k_{1,n}}-\bm{\Sigma}_{k_{1,n}}\rVert^2 \\
     & \leq (1+\eta^{-1})M_1^2k_{1,n}^{-2\alpha}+(1+\eta){c_1^\star}^2\left(\frac{k_{1,n}+1+\log p}{n}\right),
\end{split}
\end{equation}
for any $\eta>0$. 
Letting $\eta$ be small enough that $c_B>(1+\eta){c_1^\star}^2$, and letting the constant $c_{2L}$ defining $k_{2,n}$ be large enough, 
the above inequality leads to another contradiction, which precludes the over-selection of the bandwidth.

\medskip
\noindent\underline{Step (3): Combining Steps (1) and (2)}.
The rest follows as in Step~(3) of the proof of Theorem~\ref{th.B}, with one modification in Case~(ii): instead of \eqref{pt.B.part3.5}, comparing the criterion at $k^\star_n$ with that at $k=p-1$ for banding (and at $k=2(p-1)$ for tapering), where $\hat{\bm\Sigma}_k=\hat{\bm\Sigma}$, gives
\[
\lVert\hat{\bm{\Sigma}}_{k^\star_n}-\bm{\Sigma}\rVert^2\leq\lVert\hat{\bm{\Sigma}}-\bm{\Sigma}\rVert^2+2c_B\frac{p}{n},
\]
which can be used in place of \eqref{pt.B.part3.5} in the remaining arguments.
\end{proof}

\begin{proof}[of Theorem \ref{th.T.inv}]
It suffices to prove \eqref{t.T.inv.1}, as the argument for \eqref{t.T.inv.2} is analogous.  
For notational simplicity, we drop the subscripts $n,p$ in $\tilde{k}_{n,p}$ in the following.  
Given the adaptive result \eqref{t.T.1} for $\tilde{\bm{\Sigma}}_{\tilde{k}}$, the proof follows arguments similar to those used in the proof of Theorem 7 of \cite{Cai2013}.
In what follows, we may assume without loss of generality that $\delta<2$; otherwise, $\delta$ may be replaced by any $\delta^\prime<2$. 
First, observe that
\begin{equation}\label{pt.inv.1}
\lVert \bar{\bm{\Sigma}}^{-1}_{\tilde{k}} - \bm{\Sigma}^{-1} \rVert^2=\lVert \bar{\bm{\Sigma}}^{-1}_{\tilde{k}}(\bm{\Sigma}-\bar{\bm{\Sigma}}_{\tilde{k}} ) \bm{\Sigma}^{-1} \rVert^2\leq\lVert \bar{\bm{\Sigma}}^{-1}_{\tilde{k}}\rVert^2\lVert\bar{\bm{\Sigma}}_{\tilde{k}}-\bm{\Sigma}\rVert^2\lVert \bm{\Sigma}^{-1}\rVert^2.
\end{equation}
Since $\lambda_{\min}(\bm{\Sigma}) > \delta$ by assumption, it holds that
\begin{equation}\label{pt.inv.2}
\lVert \bm{\Sigma}^{-1}\rVert^2\leq \delta^{-2}.
\end{equation}
To bound the expectation $E \lVert \bar{\bm{\Sigma}}^{-1}_{\tilde{k}} \rVert^2 \lVert \bar{\bm{\Sigma}}_{\tilde{k}} - \bm{\Sigma} \rVert^2$, we write
\begin{equation}\label{pt.inv.3}
\begin{split}
    E\lVert \bar{\bm{\Sigma}}^{-1}_{\tilde{k}}\rVert^2\lVert\bar{\bm{\Sigma}}_{\tilde{k}}-\bm{\Sigma}\rVert^2=&E\lVert \bar{\bm{\Sigma}}^{-1}_{\tilde{k}}\rVert^2\lVert\bar{\bm{\Sigma}}_{\tilde{k}}-\bm{\Sigma}\rVert^2\mathbf{1}(\lambda_{\min}(\bar{\bm{\Sigma}}_{\tilde{k}})>\frac{\delta}{2})\\
    &+E\lVert \bar{\bm{\Sigma}}^{-1}_{\tilde{k}}\rVert^2\lVert\bar{\bm{\Sigma}}_{\tilde{k}}-\bm{\Sigma}\rVert^2\mathbf{1}(\lambda_{\min}(\bar{\bm{\Sigma}}_{\tilde{k}})\leq\frac{\delta}{2}).
\end{split}
\end{equation}
For the first term on the right-hand side of \eqref{pt.inv.3}, the condition $\lambda_{\min}(\bar{\bm{\Sigma}}_{\tilde{k}}) > \delta/2$ implies $\lVert \bar{\bm{\Sigma}}^{-1}_{\tilde{k}} \rVert^2 < 4\delta^{-2}$, hence
\begin{equation}\label{pt.inv.4}
E\lVert \bar{\bm{\Sigma}}^{-1}_{\tilde{k}}\rVert^2\lVert\bar{\bm{\Sigma}}_{\tilde{k}}-\bm{\Sigma}\rVert^2\mathbf{1}(\lambda_{\min}(\bar{\bm{\Sigma}}_{\tilde{k}})>\frac{\delta}{2})\leq CE\lVert\bar{\bm{\Sigma}}_{\tilde{k}}-\bm{\Sigma}\rVert^2.
\end{equation}
Furthermore, by the fact that $\lambda_{\min}(\bm{\Sigma}) > \delta$, we have
\begin{equation}\label{pt.inv.5}
\begin{split}
E\lVert\bar{\bm{\Sigma}}_{\tilde{k}}-\bm{\Sigma}\rVert^2\leq&E\lVert\tilde{\bm{\Sigma}}_{\tilde{k}}-\bm{\Sigma}\rVert^2+\mathrm{pr}(\lambda_{\min}(\tilde{\bm{\Sigma}}_{\tilde{k}})< \frac{1}{\log(np)})\lVert\mathbf{I}-\bm{\Sigma}\rVert^2\\
\leq& E\lVert\tilde{\bm{\Sigma}}_{\tilde{k}}-\bm{\Sigma}\rVert^2+C\mathrm{pr}(\lVert\tilde{\bm{\Sigma}}_{\tilde{k}}-\bm{\Sigma}\rVert> \delta-\frac{1}{\log(np)}).
\end{split}
\end{equation}
Similar to the decomposition arguments over an event and its 
complement as in \eqref{pt.B.9}--\eqref{pt.OH.12}, 
it can be shown that for sufficiently large $np$,
\begin{equation}\label{pt.inv.6}
\mathrm{pr}(\lVert\tilde{\bm{\Sigma}}_{\tilde{k}}-\bm{\Sigma}\rVert> \delta-\frac{1}{\log(np)}) \leq C\frac{1}{p(\log(np))^2}(\frac{\log (np)}{np})^{\frac{2\alpha}{2\alpha+1}}. 
\end{equation}
Combining \eqref{pt.inv.6} with \eqref{t.T.1} and \eqref{pt.inv.5} yields
\begin{equation}\label{pt.inv.7}
E\lVert\bar{\bm{\Sigma}}_{\tilde{k}}-\bm{\Sigma}\rVert^2\leq C(\frac{\log (np)}{np})^{\frac{2\alpha}{2\alpha+1}}.
\end{equation}
Next, we bound the second term on the right-hand side of \eqref{pt.inv.3}. By H\"{o}lder's inequality, we have for $\log(np)\geq1$,
\begin{equation}\label{pt.inv.8}
\begin{split}
    &E\lVert \bar{\bm{\Sigma}}^{-1}_{\tilde{k}}\rVert^2\lVert\bar{\bm{\Sigma}}_{\tilde{k}}-\bm{\Sigma}\rVert^2\mathbf{1}(\lambda_{\min}(\bar{\bm{\Sigma}}_{\tilde{k}})\leq\frac{\delta}{2})\\
    \leq& (E\lVert \bar{\bm{\Sigma}}^{-1}_{\tilde{k}}\rVert^{2q}\lVert\bar{\bm{\Sigma}}_{\tilde{k}}-\bm{\Sigma}\rVert^{2q})^{1/q}\{\mathrm{pr}(\lambda_{\min}(\bar{\bm{\Sigma}}_{\tilde{k}})\leq\frac{\delta}{2})\}^{1/q^\prime}\\
    \leq&(\log(np))^2(E\lVert\bar{\bm{\Sigma}}_{\tilde{k}}-\bm{\Sigma}\rVert^{2q})^{1/q}\{\mathrm{pr}(\lambda_{\min}(\tilde{\bm{\Sigma}}_{\tilde{k}})\leq\frac{\delta}{2})\}^{1/q^\prime},
\end{split}    
\end{equation}
where $1/q+1/q^\prime=1$, and the last inequality uses the definition of $\bar{\bm{\Sigma}}_k$ and the assumption that $\delta<2$. 
Similar to \eqref{pt.T.moment}, we have for any $q>1$,
\begin{equation}\label{pt.inv.9}
(E\lVert\bar{\bm{\Sigma}}_{\tilde{k}}-\bm{\Sigma}\rVert^{2q})^{1/q}\leq C(1+\frac{p}{n})\le  Cp.
\end{equation}
By the analysis used for \eqref{pt.inv.6} and letting $q^\prime$ sufficiently close to 1, one can obtain that for all large $np$,
\begin{equation}\label{pt.inv.10}
\{\mathrm{pr}(\lambda_{\min}(\tilde{\bm{\Sigma}}_{\tilde{k}})\leq\frac{\delta}{2})\}^{1/q^\prime}\leq C\frac{1}{p(\log(np))^2}(\frac{\log (np)}{np})^{\frac{2\alpha}{2\alpha+1}}.
\end{equation}
Substituting \eqref{pt.inv.9} and \eqref{pt.inv.10} into \eqref{pt.inv.8} confirms that the second term of \eqref{pt.inv.3} satisfies
\begin{equation}\label{pt.inv.11}
 E\lVert \bar{\bm{\Sigma}}^{-1}_{\tilde{k}}\rVert^2\lVert\bar{\bm{\Sigma}}_{\tilde{k}}-\bm{\Sigma}\rVert^2\mathbf{1}(\lambda_{\min}(\bar{\bm{\Sigma}}_{\tilde{k}})\leq  \frac{\delta}{2})\leq C(\frac{\log (np)}{np})^{\frac{2\alpha}{2\alpha+1}}.
\end{equation}
Consequently, \eqref{pt.inv.3}, \eqref{pt.inv.4}, \eqref{pt.inv.7}, and \eqref{pt.inv.11} together imply that, for all large $np$,
\begin{equation}\label{pt.inv.12}
 E\lVert \bar{\bm{\Sigma}}^{-1}_{\tilde{k}}\rVert^2\lVert\bar{\bm{\Sigma}}_{\tilde{k}}-\bm{\Sigma}\rVert^2\leq C   (\frac{\log (np)}{np})^{\frac{2\alpha}{2\alpha+1}}.
\end{equation}
The desired conclusion \eqref{t.T.inv.1} follows immediately from \eqref{pt.inv.1}, \eqref{pt.inv.2}, and \eqref{pt.inv.12}.
\end{proof}

\section{Further details on the constants in (A1)}\label{sec:S rm3.1}

In this section, we provide the values of $C_1$, $C_2$ and $\tilde C_2$ in (A1) under the linear spatiotemporal setting in Remark \ref{rm.3.1} and under the i.i.d.\ multivariate Gaussian setting. The corresponding results are given in Propositions \ref{prop.S4.2} and \ref{prop.S4.1}, from which the values of the constants under each setting can be directly read off. In both cases, the bound is of the form
\begin{equation}\label{S.A1form}
\mathrm{pr}\left(\left|\frac{1}{n}\sum_{t=1}^{n}\big[(\mathbf{x}_t-\bm\mu)^\T\mathbf{M}(\mathbf{x}_t-\bm\mu)-E\{(\mathbf{x}_t-\bm\mu)^\T\mathbf{M}(\mathbf{x}_t-\bm\mu)\}\big]\right|>s\right)\leq C_1\exp\Big[-n\min\Big\{\frac{C_2s^2}{\lVert\mathbf{M}\rVert_F^2},\frac{\tilde C_2\,s}{\lVert\mathbf{M}\rVert}\Big\}\Big]
\end{equation}
for every nonzero $\mathbf{M}$ and every $s>0$.

\begin{proposition}\label{prop.S4.2}Assume \eqref{shu and nan 0}--\eqref{shu and nan 2}. Then \eqref{S.A1form} holds with
$$C_1=2,\qquad C_2=\frac{1}{8000e^2C_3^4C_4^4},\qquad \tilde C_2=\frac{1}{240eC_3^2C_4^2}.$$
\end{proposition}

\begin{proof}[of Proposition \ref{prop.S4.2}]
We first show that \eqref{shu and nan 1} implies, for all $\lambda\in\mathbb{R}$,
\begin{equation}\label{prop.S4.2.mgf}
E\exp(\lambda e_i)\leq\exp(5eC_3^2\lambda^2),\qquad i=1,\ldots,m.
\end{equation}
By the standard moment-generating-function bound for sub-Gaussian moments [cf.\ Proposition 2.5.2 in \citealp{Vershynin2018}], \eqref{shu and nan 1} implies
\begin{equation}\label{p.prS2.1}
E\exp(\lambda^2e_i^2)\leq\exp(4eC_3^2\lambda^2),\qquad |\lambda|\leq\frac{1}{2C_3\sqrt{e}}.
\end{equation}
Combined with $e^x\leq x+e^{x^2}$, this gives \eqref{prop.S4.2.mgf} for $|\lambda|\leq1/(2C_3\sqrt{e})$. For $|\lambda|>1/(2C_3\sqrt{e})$, the elementary inequality $4C_3^2e\lambda x\leq4C_3^4e^2\lambda^2+x^2$ yields $\lambda e_i\leq C_3^2e\lambda^2+e_i^2/(4C_3^2e)$, so that
\begin{equation*}
E\exp(\lambda e_i)\leq\exp(C_3^2e\lambda^2)\,E\exp\Big(\frac{e_i^2}{4C_3^2e}\Big)\leq\exp(C_3^2e\lambda^2)\exp(1)\leq\exp(5eC_3^2\lambda^2),
\end{equation*}
where the second inequality uses $E\exp(e_i^2/(4C_3^2e))\leq\exp(1)$ from \eqref{p.prS2.1} evaluated at $|\lambda|=1/(2C_3\sqrt e)$, and the third inequality follows from $\lambda^2C_3^2e\geq1/4$ for $|\lambda|>1/(2C_3\sqrt e)$. This proves \eqref{prop.S4.2.mgf}.

Recall the $\mathbf{H}$ and $\mathbf{e}$ defined in \eqref{shu and nan 0}. We first consider the case that $m$ is finite. Let $\tilde{\mathbf{M}}=n^{-1}(\mathbf{I}_n\otimes\mathbf{M})$, where $\mathbf{I}_n$ is the $n\times n$ identity matrix and $\otimes$ denotes the Kronecker product, so that
\begin{equation*}
\frac{1}{n}\sum_{t=1}^n(\mathbf{x}_t-\bm\mu)^\T\mathbf{M}(\mathbf{x}_t-\bm\mu)=\mathbf{e}^\T\tilde{\mathbf{A}}\mathbf{e},\qquad\tilde{\mathbf{A}}:=\mathbf{H}^\T\tilde{\mathbf{M}}\mathbf{H}.
\end{equation*}
By $\lVert\mathbf{H}\rVert\leq C_4$,
\begin{equation}\label{prop.S4.2.Anorm}
\lVert\tilde{\mathbf{A}}\rVert_F\leq\lVert\mathbf{H}\rVert^2\lVert\tilde{\mathbf{M}}\rVert_F\leq\frac{C_4^2\lVert\mathbf{M}\rVert_F}{\sqrt{n}},\qquad\lVert\tilde{\mathbf{A}}\rVert\leq\lVert\mathbf{H}\rVert^2\lVert\tilde{\mathbf{M}}\rVert\leq\frac{C_4^2\lVert\mathbf{M}\rVert}{n}.
\end{equation}
By \eqref{prop.S4.2.mgf}, $e_1,\ldots,e_m$ are sub-Gaussian with parameter $\sigma^2=10eC_3^2$, in the sense that $E\exp(\lambda e_i)\leq\exp(\lambda^2\sigma^2/2)$, $\lambda\in\mathbb{R}$. It then follows from Theorem 1 of \citet{Ziemann2025} that, for any $s>0$,
\begin{equation}\label{Ziemann}
\mathrm{pr}(|\mathbf{e}^\T\tilde{\mathbf{A}}\mathbf{e}-E(\mathbf{e}^\T\tilde{\mathbf{A}}\mathbf{e})|>s)\leq2\exp\left(-\min\Big\{\frac{s^2}{80\sigma^4\lVert\tilde{\mathbf{A}}\rVert_F^2},\frac{s}{24\sigma^2\lVert\tilde{\mathbf{A}}\rVert}\Big\}\right).
\end{equation}
Substituting \eqref{prop.S4.2.Anorm} and $\sigma^2=10eC_3^2$ gives
$$\frac{s^2}{80\sigma^4\lVert\tilde{\mathbf{A}}\rVert_F^2}\geq\frac{ns^2}{8000e^2C_3^4C_4^4\lVert\mathbf{M}\rVert_F^2},\qquad \frac{s}{24\sigma^2\lVert\tilde{\mathbf{A}}\rVert}\geq\frac{ns}{240eC_3^2C_4^2\lVert\mathbf{M}\rVert},$$
which is \eqref{S.A1form} with the stated constants. When $m=\infty$, the same bound \eqref{Ziemann} holds with $\mathbf{e}$ replaced by the truncated vector $\mathbf{e}^{(L)}=(e_1,\ldots,e_L)^\T$ for any finite $L$, and with $\tilde{\mathbf{A}}$ replaced by its corresponding truncation; letting $L\to\infty$ and using an argument similar to that in the proof of Lemma A1(i) of \citet{Shu2019} to control the truncation error, we still have \eqref{S.A1form}.
\end{proof}

The next proposition is a modified version of Proposition 4 of \citet{Xiao2014}.

\begin{proposition}\label{prop.S4.1}
Assume $\{\mathbf{x}_t\}$ are i.i.d.\ $N(\mathbf{0},\bm{\Sigma})$. Then \eqref{S.A1form} holds with 
$$C_1=2,\qquad C_2=\frac{1}{(32\log2-16)\lVert\bm{\Sigma}\rVert^2},\qquad \tilde C_2=\frac{1}{8\lVert\bm{\Sigma}\rVert}.$$
\end{proposition}

\begin{proof}[of Proposition \ref{prop.S4.1}]

It can be verified that
\begin{equation}\label{prop.S4.1.lm2}
g(x)=\log(1+x)-x+c^\star x^2\geq0,\qquad x\in(-1/2,\infty),
\end{equation}
with $c^\star:=4\log2-2\approx0.7726$ the smallest value of $c$ for which $\log(1+x)-x+cx^2\geq0$ holds throughout $(-1/2,\infty)$. 
Then, using \eqref{prop.S4.1.lm2} to replace Lemma 2 used in the proof of Lemma 3 of \citet{Xiao2014}, we have for each $t$,
\begin{equation}\label{prop.S4.1.lm3}
    E\exp\{\lambda(\mathbf{Q}_t-E(\mathbf{Q}_t))\}\leq\exp(\frac{c^\star \lambda^2\operatorname{tr}(\mathbf{B}^2)}{2})
\end{equation}
for $|\lambda|<1/(2\lVert\mathbf{B}\rVert)$, where $\mathbf{Q}_t=(\mathbf{x}_t-\bm\mu)^\T\mathbf{M}(\mathbf{x}_t-\bm\mu)$ and 
$$\mathbf{B}=
\begin{pmatrix}
   \bm{\Sigma} & \bm{\Sigma}\\
   \bm{\Sigma}&\bm{\Sigma}
\end{pmatrix}^{1/2}
\begin{pmatrix}
   \mathbf{O} & \mathbf{M}\\
   \mathbf{M}^\T &  \mathbf{O} 
\end{pmatrix}
\begin{pmatrix}
   \bm{\Sigma} & \bm{\Sigma}\\
   \bm{\Sigma}&\bm{\Sigma}
\end{pmatrix}^{1/2},$$
recalling that $\mathbf{O}$ denotes the zero matrix. We consider only the case $\mathbf{B}\neq\mathbf{O}$; otherwise, the centred quadratic form vanishes and \eqref{S.A1form} holds trivially. 
Since
\begin{equation*}
    \begin{pmatrix}
   \bm{\Sigma} & \bm{\Sigma}\\
   \bm{\Sigma}&\bm{\Sigma}
\end{pmatrix}^{1/2}=\frac{1}{\sqrt{2}}\begin{pmatrix}
   \bm{\Sigma}^{1/2} & \bm{\Sigma}^{1/2}\\
   \bm{\Sigma}^{1/2}&\bm{\Sigma}^{1/2}
\end{pmatrix},
\end{equation*}
we have
\begin{equation}\label{prop.S4.1.lm4}
    \begin{split}
      \operatorname{tr}(\mathbf{B}^2) = & \frac{1}{4}\operatorname{tr}\!\left[\begin{pmatrix}
   \bm{\Sigma}^{1/2}(\mathbf{M}+\mathbf{M}^\T)\bm{\Sigma}^{1/2} & \bm{\Sigma}^{1/2}(\mathbf{M}+\mathbf{M}^\T)\bm{\Sigma}^{1/2}\\
   \bm{\Sigma}^{1/2}(\mathbf{M}+\mathbf{M}^\T)\bm{\Sigma}^{1/2}&\bm{\Sigma}^{1/2}(\mathbf{M}+\mathbf{M}^\T)\bm{\Sigma}^{1/2}
\end{pmatrix}^{\!2}\right]\\
=&\operatorname{tr}\{(\bm{\Sigma}^{1/2}(\mathbf{M}+\mathbf{M}^\T)\bm{\Sigma}^{1/2})^2\}\\
=&\|\bm{\Sigma}^{1/2}(\mathbf{M}+\mathbf{M}^\T)\bm{\Sigma}^{1/2}\|^2_F\\
\leq &\|\bm{\Sigma}^{1/2}\|^4\|\mathbf{M}+\mathbf{M}^\T\|^2_F\\
\leq &4\|\bm{\Sigma}\|^2\|\mathbf{M}\|_F^2,
    \end{split}
\end{equation}
where the first inequality uses $\|\mathbf{A}\mathbf{C}\|_F\leq \|\mathbf{A}\|\|\mathbf{C}\|_F$ for any real matrices $\mathbf{A}$ and $\mathbf{C}$, and the last inequality uses $\|\mathbf{M}+\mathbf{M}^\T\|_F\leq2\|\mathbf{M}\|_F$ and $\|\bm{\Sigma}^{1/2}\|^2=\|\bm{\Sigma}\|$. Moreover, since $\|(\begin{smallmatrix}\bm\Sigma&\bm\Sigma\\\bm\Sigma&\bm\Sigma\end{smallmatrix})^{1/2}\|^2=2\|\bm\Sigma\|$ and $\|(\begin{smallmatrix}\mathbf{O}&\mathbf{M}\\\mathbf{M}^\T&\mathbf{O}\end{smallmatrix})\|=\|\mathbf{M}\|$,
\begin{equation}\label{prop.S4.1.Bnorm}
\|\mathbf{B}\|\leq2\|\bm\Sigma\|\|\mathbf{M}\|.
\end{equation}
Let $\bar{\mathbf{Q}}=n^{-1}\sum_{t=1}^n\mathbf{Q}_t$. By independence, \eqref{prop.S4.1.lm3} (which also holds at $\lambda=1/(2\|\mathbf{B}\|)$ by continuity) and Markov's inequality, for $0<\lambda\leq1/(2\|\mathbf{B}\|)$ and $s>0$,
$$\mathrm{pr}(\bar{\mathbf{Q}}-E(\bar{\mathbf{Q}})>s)\leq\exp\Big\{-n\Big(\lambda s-\frac{c^\star \lambda^2\operatorname{tr}(\mathbf{B}^2)}{2}\Big)\Big\}.$$
If $s\leq c^\star\operatorname{tr}(\mathbf{B}^2)/(2\|\mathbf{B}\|)$, take $\lambda=s/\{c^\star\operatorname{tr}(\mathbf{B}^2)\}$; the exponent is $ns^2/\{2c^\star\operatorname{tr}(\mathbf{B}^2)\}$, which is at least $ns^2/\{(32\log2-16)\|\bm\Sigma\|^2\|\mathbf{M}\|_F^2\}$ by \eqref{prop.S4.1.lm4}. Otherwise, take $\lambda=1/(2\|\mathbf{B}\|)$; then $c^\star \lambda^2\operatorname{tr}(\mathbf{B}^2)/2<s/(4\|\mathbf{B}\|)$, so the exponent is at least $ns/(4\|\mathbf{B}\|)\geq ns/(8\|\bm\Sigma\|\|\mathbf{M}\|)$ by \eqref{prop.S4.1.Bnorm}. Hence the upper tail is bounded by the right-hand side of \eqref{S.A1form} with $C_1=1$ and with $C_2$ and $\tilde C_2$ as stated in the proposition; applying the same argument to $-\mathbf{M}$ (which has the same $\|\mathbf{M}\|_F$ and $\|\mathbf{M}\|$) bounds the lower tail, which gives $C_1=2$.
\end{proof}

\section{Additional simulation results}\label{sec:S add sim}
\subsection{Bandable estimation under VARMA dependence}\label{sec:S add sim 1}

To assess the performance of the proposed estimators under more complex temporal dependence, we 
further consider the following vector autoregressive moving average (VARMA) model:
\begin{equation}\label{sim model 2}
\mathbf{x}_t-\mathbf{A}\mathbf{x}_{t-1}=\bm{\varepsilon}_t-\mathbf{B}\bm{\varepsilon}_{t-1},
\end{equation}
where the coefficient matrices $\mathbf{A}$ and $\mathbf{B}$ are tridiagonal, with diagonal elements $0.4$ and $0.2$, and off-diagonal elements $0.2$ and $0.1$, respectively. The innovations $\{\bm{\varepsilon}_t\}$ are i.i.d. $N(0, \bm{\Sigma}_{\varepsilon})$, where $\bm{\Sigma}_{\varepsilon} = (\rho^{|i-j|})_{p\times p}$ with $\rho \in \{0.1, 0.5, 0.9\}$, as in Case 1. 
Since $\mathbf{A}$ and $\mathbf{B}$ are banded, $\lVert\mathbf{A}\rVert_1=\lVert\mathbf{A}\rVert_\infty=0.8<1$, and the entries of $\bm{\Sigma}_\varepsilon$ decay geometrically, the covariance matrix $\bm{\Sigma}$ of $\mathbf{x}_t$ remains bandable. 

Under the same settings for $n$ and $p$ as in $\S$\,\ref{sec:5.1}, Table~\ref{tab:4.1.4} shows higher mean losses for all five estimators than in the corresponding settings of Table~\ref{tab:4.1.1}. 
Nevertheless, the overall conclusions from Tables~\ref{tab:4.1.1}--\ref{tab:4.1.3} remain valid, with the TiC and BiC estimators continuing to yield the lowest and second-lowest operator norm losses in nearly all settings.


\begin{table}
\tbl{Means and standard errors (in parentheses) of operator norm losses for five estimators in the VARMA(1,1) case ($n=100$)}
{\small
\begin{tabular*}{\textwidth}{@{\extracolsep{\fill}} lcccccc}
 \hline
 $p$ & $\rho$ & S & B$_{BL}$ & BT & BiC & TiC \\ 
 \hline
 100 & 0.1 & 4.71 & 0.83 & 0.87 & {\color{blue}0.80} & {\color{red}0.79} \\
     &     & (0.46) & (0.19) & (0.16) & (0.14) & (0.12) \\
     & 0.5 & 7.12 & 1.99 & 2.20 & {\color{blue}1.91} & {\color{red}1.87}\\
     &     & (0.98) & (0.61) & (0.19) & (0.38) & (0.31)\\
     & 0.9 & 12.73 & {\color{red}9.29} & 21.16 & 9.57 & {\color{blue}9.49} \\
     &     & (3.68) & (2.52) & (0.36) & (2.45) & (2.36) \\
 200 & 0.1 & 8.42 & 0.89 & 1.02 & {\color{blue}0.85} & {\color{red}0.84}\\
     &     & (0.67) & (0.27) & (0.19) & (0.17) & (0.15)\\
     & 0.5 & 12.81 & 2.39 & 2.31 & {\color{blue}2.07} & {\color{red}2.02}\\
     &     & (1.44) & (0.78) & (0.30) & (0.47) & (0.36)\\
     & 0.9 & 22.34 & 10.64 & 21.37 & {\color{blue}10.59} & {\color{red}10.50}\\
     &     & (5.51) & (2.55) & (0.33) & (2.23) & (1.94)\\
 500 & 0.1 & 18.82 & 1.26 & 1.22 & {\color{blue}0.91} & {\color{red}0.90}\\
     &     & (1.10) & (0.39) & (0.20) & (0.17) & (0.15)\\
     & 0.5 & 28.56 & 3.14 & 2.55 & {\color{blue}2.26} & {\color{red}2.21}\\
     &     & (2.26) & (1.14) & (0.36) & (0.49) & (0.42)\\
     & 0.9 & 49.12 & 12.62 & 21.10 & {\color{blue}11.87} & {\color{red}11.74}\\
     &     & (7.34) & (3.05) & (0.25) & (2.19) & (1.78) \\
 \hline
\end{tabular*}}
\begin{tabnote}
S, sample covariance matrix; B$_{BL}$, banding estimator \citep{Bickel2008}; BT, block thresholding estimator \citep{TonyCai2012}; BiC and TiC, the proposed banding and tapering estimators. Smallest and second-smallest mean losses are highlighted in red and blue, respectively. Results are based on 500 simulations.
\end{tabnote}
\label{tab:4.1.4}
\end{table}

\subsection{Toeplitz estimation under slow polynomial decay}\label{sec:S add sim 2}

The following case examines how estimation performance is affected when the covariance decay rate is slower than assumed, with particular focus on the sensitivity of spectral density-based methods to the choice of parameters.

\begin{description}
\item[Case T5 (Slow polynomial decay):] Identical to Case T3 but with $\alpha = 0.25$. 
\end{description}

According to Theorem 1 of \cite{Klockmann2024}, their estimators attain the optimal rate when $v \in (1-\min\{1,\alpha\}/3, 1)$ and $q = \max\{1, \bar{\alpha}\}$, where $\bar{\alpha}$ is the smoothness parameter defined in \eqref{Toeplitz class 2}. For Case~T5 ($\alpha=0.25, \bar{\alpha}=0$), these 
requirements yield $v \in (0.917, 1)$ and $q=1$. We retain $v=0.8$ and $q=2$ from $\S$\,\ref{sec:5.2}, which lie outside the choices specified by their theorem. In three of the four settings with $n>1$ in Table~\ref{tab:4.2.5}, both KK estimators have higher mean losses than the unregularized Toeplitz estimator T; in the remaining setting, $(\phi,n,p)=(0.5,100,500)$, KK-GCV has a slightly lower mean loss than T (1.45 versus 1.47). 
In contrast, BiC$_t$ and TiC$_t$ select their bandwidths from the data without requiring knowledge of $\alpha$, and BiC$_t$ attains the smallest mean loss in all four settings with $n>1$.

\begin{table}
\tbl{Means and standard errors (in parentheses) of operator norm losses for six estimators in Case T5}
{\small
\begin{tabular*}{\textwidth}{@{\extracolsep{\fill}} lcccccccc}
 \hline
 $\phi$ & $n$ & $p$ & T & KK-ML & KK-GCV & B$_{WP}$ & BiC$_t$ & TiC$_t$ \\ 
 \hline
 --- & 1 & 500 & 15.03 & {\color{red}2.25} & {\color{blue}2.30} & 2.36 & 2.35 & 2.47 \\
     &   &     & (6.10) & (0.56) & (0.63) & (0.57) & (0.86) & (0.78) \\[2pt]
 \hline
 0 & 50 & 100 & 1.21 & 1.44 & 1.42 & --- & {\color{red}1.01} & {\color{blue}1.14} \\
   &    &     & (0.34) & (0.23) & (0.32) & & (0.38) & (0.39) \\[2pt]
   & 100 & 500 & {\color{blue}1.16} & 1.44 & 1.34 & --- & {\color{red}1.08} & 1.23 \\
   &     &     & (0.25) & (0.14) & (0.21) & & (0.22) & (0.17) \\
 \hline
 0.5 & 50 & 100 & 1.49 & 1.52 & 1.50 & --- & {\color{red}1.21} & {\color{blue}1.35} \\
     &    &     & (0.43) & (0.27) & (0.37) & & (0.46) & (0.45) \\[2pt]
     & 100 & 500 & 1.47 & 1.54 & 1.45 & --- & {\color{red}1.21} & {\color{blue}1.34} \\
     &     &     & (0.33) & (0.16) & (0.24) & & (0.27) & (0.23) \\
 \hline
\end{tabular*}}
\begin{tabnote}
T, Toeplitz covariance estimator $\tilde{\bm{\Sigma}}$; KK-ML and KK-GCV, spectral density-based estimators \citep{Klockmann2024} with smoothing parameters selected by maximum likelihood and generalized cross-validation, respectively; B$_{WP}$, banding estimator \citep{Wu2009} designed for $n=1$; BiC$_t$ and TiC$_t$, the proposed banding and tapering estimators. Dashes indicate that the method or setting is not applicable. Smallest and second-smallest mean losses are highlighted in red and blue, respectively. Results are based on 500 simulations.
\end{tabnote}
\label{tab:4.2.5}
\end{table}

\section{Properties of banded and tapered predictors}\label{sec:S band taper predictor}
This section examines the properties of the banded and tapered predictors introduced in $\S$\,\ref{sec:6.1} and $\S$\,\ref{sec:6.2}. For ease of exposition, we assume that the covariance matrices within the classes $\mathcal{F}_{\alpha}$, $\mathcal{G}_{1,\alpha}$, and $\mathcal{G}_{2,\alpha}$ (defined in \eqref{bandable}, \eqref{Toeplitz class 1}, and \eqref{Toeplitz class 2}) are uniformly positive definite, in the sense that $\lambda_{\min}(\bm{\Sigma}) > \varepsilon_0$ for some fixed constant $\varepsilon_0 > 0$.


The following corollary establishes the convergence rate for the coefficient matrices associated with the banded and tapered VAR(1) predictors.

\begin{corollary}\label{cr.finite predictor 1}
Consider a stationary VAR(1) process $\mathbf{x}_{t} = \mathbf{A}\mathbf{x}_{t-1} + \bm{\varepsilon}_t$, where $\{\bm{\varepsilon}_t\}$ is an innovation sequence satisfying $\bm{\varepsilon}_t=\bm{\Sigma}_{\varepsilon}^{1/2}\mathbf{z}_t$, with $\bm{\Sigma}_{\varepsilon}$ being a constant matrix such that
\begin{equation}\label{c.finite.0}
    c_\varepsilon<\lambda_{\min}(\bm{\Sigma}_{\varepsilon})\leq\lambda_{\max}(\bm{\Sigma}_{\varepsilon})<C_\varepsilon,
\end{equation}
for some fixed constants $c_\varepsilon,C_\varepsilon>0$ not depending on $n$ and $p$, and $\{\mathbf{z}_t\}$ is an i.i.d.\ sequence of random vectors with i.i.d.\ mean-zero, unit-variance sub-Gaussian components.  
The coefficient matrix $\mathbf{A}=(a_{ij})$ is assumed to satisfy 
\begin{equation}\label{Aj delta}
\max\{\|\mathbf{A}^j\|_{1},\|\mathbf{A}^j\|_{\infty}\} \leq M_A \delta^j
\end{equation}
for some constants $\delta \in (0, 1)$ and $M_A > 0$, for all $j\geq1$. Furthermore, assume that $\mathbf{A}$ and $\bm{\Sigma}_{\varepsilon} = (\sigma_{\varepsilon,ij})$ exhibit the following polynomial decay in their row and column sums for some positive constants $\tilde{M}_1, \tilde{M}_2$, and $\alpha$:
\begin{equation}\label{A decay}
\max \left\{ \max_i \sum_{|i-j|>k} |a_{ij}|, \ \max_j \sum_{|i-j|>k} |a_{ij}| \right\} \leq \tilde{M}_1 k^{-\alpha}
\end{equation}
and
\begin{equation}\label{Sigma varepsilon decay}
\max_i \sum_{j: |i-j|>k} |\sigma_{\varepsilon,ij}| \leq \tilde{M}_2 k^{-\alpha}
\end{equation}
for all $k \geq 1$. Let $\bm{\Gamma}_1 = \mathrm{cov}(\mathbf{x}_{t+1}, \mathbf{x}_t)$ denote the lag-1 autocovariance matrix, so that $\mathbf{A} = \bm{\Gamma}_1\bm{\Sigma}^{-1}$, and let $\bm{\Gamma}_{1,k}$ denote its banded or tapered version with bandwidth $k$, defined analogously to $\bm{\Sigma}_k$. Let $\hat{\mathbf{A}}_{\hat{k}_n} = \hat{\bm{\Gamma}}_{1, \hat{k}_n}\hat{\bm{\Sigma}}_{\hat{k}_n}^{-1}$ be the estimator of $\mathbf{A}$, where $\hat{\bm{\Sigma}}_{\hat{k}_n}$ and $\hat{\bm{\Gamma}}_{1, \hat{k}_n}$ are the lag-0 and lag-1 sample autocovariance matrices regularized via banding or tapering with the data-driven bandwidth $\hat{k}_n$. If there exists a constant $C_0 > 0$ such that the following structural coherence holds for all $0 \le k \le K_n$: 
\begin{equation}\label{Gamma 1 coherenece}
\lVert \bm{\Gamma}_{1,k} - \bm{\Gamma}_1 \rVert \leq C_0 \lVert \bm{\Sigma}_k - \bm{\Sigma} \rVert,
\end{equation}
then under conditions \eqref{np}, \eqref{Kn}, and \eqref{c B}, we have
\begin{equation}\label{c.A hat}
\lVert \hat{\mathbf{A}}_{\hat{k}_n} - \mathbf{A} \rVert^2 = O_p \left( n^{-2\alpha/(2\alpha+1)} + \frac{\log p}{n} \right).
\end{equation}
\end{corollary}

\begin{proof}[of Corollary \ref{cr.finite predictor 1}]
First, it can be verified that \eqref{shu and nan 0} and \eqref{shu and nan 1} hold with $\mathbf{e}=(\ldots,\mathbf{z}_{n-1}^\T,\mathbf{z}_n^\T)^\T$ and $\mathbf{H}$ whose $(t,s)$-th block, for $t=1,\ldots,n$, is $\mathbf{A}^{t-s}\bm{\Sigma}_\varepsilon^{1/2}$ if $s\leq t$, and $\mathbf{O}$ otherwise. 
Moreover, let $\mathcal{A}(z)=\mathbf{I}-\mathbf{A}z$. By \eqref{Aj delta} and a standard argument using the Neumann series $\mathcal{A}(z)^{-1}=\sum_{j\geq0}\mathbf{A}^jz^j$, one can show that 
\begin{equation}\label{p.c.finite1.1}
    \mu_{\min}(\mathcal{A})=\frac{1}{\Big(\max_{|z|=1}\lVert\mathcal{A}(z)^{-1}\rVert\Big)^{2}}\geq \bar{c},
\end{equation}
for some constant $\bar{c}>0$ not depending on $n$ and $p$, where 
\begin{equation*}
\mu_{\min}(\mathcal{A}):=\min_{|z|=1}\lambda_{\min}\{\mathcal{A}^*(z)\mathcal{A}(z)\}
\end{equation*}
is the quantity introduced in (2.6) of \citet{Basu2015}. Equation \eqref{p.c.finite1.1}, together with \eqref{c.finite.0} and Proposition 2.3 of \citet{Basu2015}, gives \eqref{shu and nan 2}. By Remark \ref{rm.3.1}, (A1) and (A2) hold. Furthermore, \eqref{Aj delta} together with the decay conditions \eqref{A decay} and \eqref{Sigma varepsilon decay} ensures $\bm{\Sigma} \in \mathcal{F}_\alpha$, so Theorem~\ref{th.B} yields 
\begin{equation}\label{p.c.S1.1}
\lVert \hat{\bm{\Sigma}}_{\hat{k}_n} - \bm{\Sigma} \rVert^2=O_p \left( n^{-2\alpha/(2\alpha+1)} + \frac{\log p}{n} \right).
\end{equation}
To extend the concentration inequality in (A1) to the lag-1 covariance, consider the augmented process $\mathbf{u}_t = (\mathbf{x}_t^\T, \mathbf{x}_{t+1}^\T)^\T$. For any matrix $\mathbf{M}$ with $\lVert\mathbf{M}\rVert_F \leq 1$, define the symmetric block matrix
$$\tilde{\mathbf{M}} = \frac{1}{2} \begin{pmatrix} \mathbf{O} & \mathbf{M} \\ \mathbf{M}^\T & \mathbf{O} \end{pmatrix},$$
which satisfies $\lVert\tilde{\mathbf{M}}\rVert_F=2^{-1/2}\lVert\mathbf{M}\rVert_F\leq1$ and yields the quadratic form $\mathbf{u}_t^\T \tilde{\mathbf{M}} \mathbf{u}_t = \mathbf{x}_t^\T \mathbf{M} \mathbf{x}_{t+1}$. Since each $\mathbf{x}_s$ appears in at most two of $\mathbf{u}_1,\ldots,\mathbf{u}_{n-1}$, the vector $(\mathbf{u}_1^\T,\ldots,\mathbf{u}_{n-1}^\T)^\T$ is obtained from $\mathbf{x}_{pn}$ by a linear map with operator norm at most $\sqrt{2}$. Hence the argument above showing (A1) for $\{\mathbf{x}_t\}$ also applies to $\{\mathbf{u}_t\}$. 
Applying (A1) to $\{\mathbf{u}_t\}$ with $\tilde{\mathbf{M}}$ in place of $\mathbf{M}$, the concentration inequality extends to the cross term
\begin{equation*}
\frac1{n-1}\sum_{t=1}^{n-1}\{(\mathbf{x}_t-\bm\mu)^\T\mathbf{M}(\mathbf{x}_{t+1}-\bm\mu)-E[(\mathbf{x}_t-\bm\mu)^\T\mathbf{M}(\mathbf{x}_{t+1}-\bm\mu)]\}.
\end{equation*}
Meanwhile, (A2) applies directly to $(n-1)^{-1}\sum_{t=1}^{n-1}(\mathbf{x}_t-\bm\mu)$ and $(n-1)^{-1}\sum_{t=1}^{n-1}(\mathbf{x}_{t+1}-\bm\mu)$, which together handle the cross term
\begin{equation*}
\Big\{\frac1{n-1}\sum_{t=1}^{n-1}(\mathbf{x}_t-\bm\mu)\Big\}^\T\mathbf{M}\Big\{\frac1{n-1}\sum_{t=1}^{n-1}(\mathbf{x}_{t+1}-\bm\mu)\Big\}.
\end{equation*}
Consequently, by an argument analogous to the proof of Lemma~\ref{lm.3.1}, a union deviation bound with the same rate as \eqref{l.3.1.1} also applies to $\hat{\bm{\Gamma}}_{1,k_2}-\hat{\bm{\Gamma}}_{1,k_1}$. On the other hand, the structural coherence condition \eqref{Gamma 1 coherenece} ensures that the bias of $\hat{\bm{\Gamma}}_{1,\hat{k}_n}$ satisfies $\lVert\bm{\Gamma}_{1,\hat{k}_n}-\bm{\Gamma}_1\rVert\leq C_0\lVert\bm{\Sigma}_{\hat{k}_n}-\bm{\Sigma}\rVert$, so that $\hat{k}_n$ also controls this bias at the same rate as for $\hat{\bm{\Sigma}}_{\hat{k}_n}$. 
Combining these two results, similarly to \eqref{p.c.S1.1}, one can obtain that
\begin{equation}\label{p.c.S1.2}
\lVert \hat{\bm{\Gamma}}_{1,\hat{k}_n} - \bm{\Gamma}_1 \rVert^2=O_p \left( n^{-2\alpha/(2\alpha+1)} + \frac{\log p}{n} \right).
\end{equation}

To derive the convergence rate for $\hat{\mathbf{A}}_{\hat{k}_n}$, write
\begin{equation}\label{p.c.S1.3}
\hat{\mathbf{A}}_{\hat{k}_n} - \mathbf{A} = \hat{\bm{\Gamma}}_{1,\hat{k}_n} \hat{\bm{\Sigma}}_{\hat{k}_n}^{-1} - \bm{\Gamma}_1 \bm{\Sigma}^{-1} = (\hat{\bm{\Gamma}}_{1,\hat{k}_n} - \bm{\Gamma}_1) \hat{\bm{\Sigma}}_{\hat{k}_n}^{-1} + \bm{\Gamma}_1 (\hat{\bm{\Sigma}}_{\hat{k}_n}^{-1} - \bm{\Sigma}^{-1}).
\end{equation}
Since $\lambda_{\min}(\bm{\Sigma}) > \varepsilon_0$ and \eqref{p.c.S1.1} holds, $\lVert \hat{\bm{\Sigma}}_{\hat{k}_n}^{-1} \rVert = O_p(1)$. Thus, the first term on the right-hand side of \eqref{p.c.S1.3} is $O_p(\{n^{-2\alpha/(2\alpha+1)} +(\log p/n)\}^{1/2})$ by \eqref{p.c.S1.2}. For the second term, the Yule--Walker relation $\bm{\Gamma}_1 = \mathbf{A} \bm{\Sigma}$ and the boundedness of $\mathbf{A}$ and $\bm{\Sigma}$ give $\lVert \bm{\Gamma}_1 \rVert = O(1)$. Using the identity $\hat{\bm{\Sigma}}_{\hat{k}_n}^{-1} - \bm{\Sigma}^{-1} = \hat{\bm{\Sigma}}_{\hat{k}_n}^{-1} (\bm{\Sigma} - \hat{\bm{\Sigma}}_{\hat{k}_n}) \bm{\Sigma}^{-1}$ and the minimum eigenvalue assumption, it follows that $\lVert \hat{\bm{\Sigma}}_{\hat{k}_n}^{-1} - \bm{\Sigma}^{-1} \rVert = O_p(\lVert \hat{\bm{\Sigma}}_{\hat{k}_n} - \bm{\Sigma} \rVert)$. Therefore, the second term in \eqref{p.c.S1.3} is also $O_p(\{n^{-2\alpha/(2\alpha+1)} +(\log p/n)\}^{1/2})$ by \eqref{p.c.S1.1}. 
Combining these bounds completes the proof.
\end{proof}

Assumption \eqref{Aj delta} is slightly stronger than assuming $\mathbf{A}$ is stable (the spectral radius $\rho(\mathbf{A})<1$) in the bandable setting of \eqref{A decay} and \eqref{Sigma varepsilon decay}. 
It parallels Condition 1$^\prime$ of \citet{Guo2016}, specialized to $d=1$ in their setting. 
Assumption~\eqref{Gamma 1 coherenece} 
stipulates that $\bm{\Sigma}$ and $\bm{\Gamma}_1$ share compatible decay structures, ensuring that simultaneous banding or tapering yields comparable approximation biases. While \eqref{Gamma 1 coherenece} could in principle be derived from more primitive conditions on $\mathbf{A}$ and $\bm{\Sigma}_{\varepsilon}$, we omit such derivations here. As illustrated in $\S$\,\ref{sec:6.1}, Fig.~\ref{fig6.1.3} provides empirical evidence for the plausibility of this structural coherence in practical applications. This formulation is further lent support by 
the theoretical results of \citet{Guo2016}; specifically, their Theorem~3 demonstrates that $\bm{\Sigma}$ and $\bm{\Gamma}_1$ exhibit similar decay patterns within banded VAR models, while Theorem~4 
justifies the regularization of $\hat{\bm{\Gamma}}_1$ via banding.

For notational simplicity, we drop the subscripts $n,p$ in $\tilde{k}_{n,p}$ in the following. The next corollary extends the analysis to finite predictors within the Toeplitz framework.

\begin{corollary}\label{cr.finite predictor 2}
Assume the conditions of Theorem \ref{th.T}(ii) hold and $n=1$. Let $\mathbf{a}_p = \bm{\Sigma}^{-1} \bm{\gamma}_p$ denote the true finite predictor coefficients, where $\bm{\gamma}_p$ is the vector of autocovariances, and let $\hat{\mathbf{a}}_{\tilde{k}} = \tilde{\bm{\Sigma}}_{\tilde{k}}^{-1} \tilde{\bm{\gamma}}_{\tilde{k}}$ be the adaptive estimator, where $\tilde{\bm{\Sigma}}_{\tilde{k}}$ is the banded or tapered Toeplitz estimator with bandwidth $\tilde{k}$ and $\tilde{\bm{\gamma}}_{\tilde{k}}$ is the correspondingly regularized autocovariance vector. Then, for $\tilde{\bm{\Sigma}}_{\tilde{k}}=B_{\tilde{k}}(\tilde{\bm{\Sigma}})$ or $T_{\tilde{k}}(\tilde{\bm{\Sigma}})$ and $\bm{\Sigma}\in\mathcal{G}_{1,\alpha}$,
\begin{equation}\label{c.a tilde 1}
\lVert\hat{\mathbf{a}}_{\tilde{k}}-\mathbf{a}_p\rVert^2=O_p\left(\left(\frac{\log p}{p}\right)^{2\alpha/(2\alpha+1)}\right).
\end{equation}
Moreover, when $\tilde{\bm{\Sigma}}_{\tilde{k}}=T_{\tilde{k}}(\tilde{\bm{\Sigma}})$ and $\bm{\Sigma}\in\mathcal{G}_{2,\alpha}$, the same rate holds. 
\end{corollary}

\begin{proof}[of Corollary~\ref{cr.finite predictor 2}]
We present the proof for $\bm{\Sigma} \in {\mathcal{G}}_{1,\alpha}$, as the argument for $\bm{\Sigma} \in {\mathcal{G}}_{2,\alpha}$ follows similarly. 
The error decomposition
\begin{equation}\label{p.c.S2.0}
\hat{\mathbf{a}}_{\tilde{k}} - \mathbf{a}_p = (\tilde{\bm{\Sigma}}_{\tilde{k}}^{-1} - \bm{\Sigma}^{-1}) \tilde{\bm{\gamma}}_{\tilde{k}} + \bm{\Sigma}^{-1} (\tilde{\bm{\gamma}}_{\tilde{k}} - \bm{\gamma}_p)
\end{equation}
proceeds as in the proof of Corollary~\ref{cr.finite predictor 1}.

Recall that $\bm{\gamma}_p=(\sigma_1,\ldots,\sigma_p)^\T$ and $\tilde{\bm{\gamma}}_{\tilde{k}}=(\omega_1\tilde{\sigma}_1,\ldots,\omega_{p-1}\tilde{\sigma}_{p-1},0)^\T$, where $\omega_m=\mathbf{1}(m\le\tilde{k})$ if $\tilde{\bm{\Sigma}}_{\tilde{k}}=B_{\tilde{k}}(\tilde{\bm{\Sigma}})$ and $\omega_m=w^{(\tilde{k})}_{1,m+1}$ if $\tilde{\bm{\Sigma}}_{\tilde{k}}=T_{\tilde{k}}(\tilde{\bm{\Sigma}})$. 
Let $\mathbf{e}_1=(1,0,\ldots,0)^\T\in\mathbb{R}^p$. Since $\tilde{\bm{\Sigma}}_{\tilde{k}}$ and $\bm{\Sigma}$ are symmetric Toeplitz matrices, their first columns are $\tilde{\bm{\Sigma}}_{\tilde{k}}\mathbf{e}_1=(\omega_0\tilde{\sigma}_0,\omega_1\tilde{\sigma}_1,\ldots,\omega_{p-1}\tilde{\sigma}_{p-1})^\T$ and $\bm{\Sigma}\mathbf{e}_1=(\sigma_0,\sigma_1,\ldots,\sigma_{p-1})^\T$. Hence the first $p-1$ entries of $\tilde{\bm{\gamma}}_{\tilde{k}}-\bm{\gamma}_p$ are the entries $2,\ldots,p$ of $(\tilde{\bm{\Sigma}}_{\tilde{k}}-\bm{\Sigma})\mathbf{e}_1$, 
while the last entry of $\tilde{\bm{\gamma}}_{\tilde{k}}-\bm{\gamma}_p$ is $-\sigma_p$. Since $\bm{\Sigma}\in{\mathcal{G}}_{1,\alpha}$ implies $|\sigma_p|\le\bar{M}(p+1)^{-\alpha-1}$ by \eqref{Toeplitz class 1}, Theorem~\ref{th.T}, together with Markov's inequality, yields
\begin{equation}\label{p.c.S2.1}
\lVert \tilde{\bm{\gamma}}_{\tilde{k}} - \bm{\gamma}_p \rVert^2 \leq \lVert \tilde{\bm{\Sigma}}_{\tilde{k}} - \bm{\Sigma} \rVert^2+\sigma_p^2 = O_p\left( \left( \frac{\log p}{p} \right)^{2\alpha/(2\alpha+1)} \right),
\end{equation}
where we used $n=1$ and $\sigma_p^2\le\bar{M}^2p^{-2\alpha-2}\le(\log p/p)^{2\alpha/(2\alpha+1)}$ for large $p$.
Moreover, since $\bm{\Sigma}\in{\mathcal{G}}_{1,\alpha}$ implies $|\sigma_m|\le\bar{M}(m+1)^{-\alpha-1}$, we have $\lVert\bm{\gamma}_p\rVert^2=\sum_{m=1}^p\sigma_m^2\le\bar{M}^2\sum_{m\ge1}(m+1)^{-2\alpha-2}=O(1)$, and therefore $\lVert\tilde{\bm{\gamma}}_{\tilde{k}}\rVert\le\lVert\bm{\gamma}_p\rVert+\lVert\tilde{\bm{\gamma}}_{\tilde{k}}-\bm{\gamma}_p\rVert=O_p(1)$ by \eqref{p.c.S2.1}.

Since $\lambda_{\min}(\bm{\Sigma})>\varepsilon_0$ (assumed at the beginning of this section), $\lVert\bm{\Sigma}^{-1}\rVert<\varepsilon_0^{-1}$, and by Theorem~\ref{th.T}, $\lambda_{\min}(\tilde{\bm{\Sigma}}_{\tilde{k}})\ge\varepsilon_0-\lVert\tilde{\bm{\Sigma}}_{\tilde{k}}-\bm{\Sigma}\rVert\ge\varepsilon_0/2$ with probability tending to one, so that $\lVert \tilde{\bm{\Sigma}}_{\tilde{k}}^{-1} \rVert = O_p(1)$. Using $\tilde{\bm{\Sigma}}_{\tilde{k}}^{-1}-\bm{\Sigma}^{-1}=\tilde{\bm{\Sigma}}_{\tilde{k}}^{-1}(\bm{\Sigma}-\tilde{\bm{\Sigma}}_{\tilde{k}})\bm{\Sigma}^{-1}$, the first term in \eqref{p.c.S2.0} satisfies
\begin{equation*}
\lVert(\tilde{\bm{\Sigma}}_{\tilde{k}}^{-1} - \bm{\Sigma}^{-1}) \tilde{\bm{\gamma}}_{\tilde{k}}\rVert
\le\lVert\tilde{\bm{\Sigma}}_{\tilde{k}}^{-1}\rVert\,\lVert\bm{\Sigma}^{-1}\rVert\,\lVert\tilde{\bm{\Sigma}}_{\tilde{k}}-\bm{\Sigma}\rVert\,\lVert\tilde{\bm{\gamma}}_{\tilde{k}}\rVert
=O_p\left(\left(\frac{\log p}{p}\right)^{\alpha/(2\alpha+1)}\right).
\end{equation*}
The second term in \eqref{p.c.S2.0} is bounded by $\lVert\bm{\Sigma}^{-1}\rVert\,\lVert\tilde{\bm{\gamma}}_{\tilde{k}}-\bm{\gamma}_p\rVert$, which is of the same order by \eqref{p.c.S2.1}. Combining these bounds completes the proof.
\end{proof}

Under a fourth-moment condition, \citet[Corollary~2]{Wu2009} implies a convergence rate of $p^{-2\alpha/(2\alpha+2)}$ for the finite predictor coefficients. This rate is slower than that in \eqref{c.a tilde 1}, but is obtained under weaker conditions than the exponential moment conditions imposed in this work.  However, the variance analysis in the proof of \citet[Theorem~2]{Wu2009} relies on bounding the operator norm by the $\ell_1$-norm, an argument that typically yields a loose bound for covariance matrices with an ordering structure \citep{Cai2010, Cai2013}. Consequently, even under exponential moment conditions, such an approach to bounding the variance would not yield the minimax optimal rate for covariance matrices, which in turn would affect the convergence rate of the resulting predictor coefficients.

\section{Additional results for Section \ref{sec:6.1}}\label{sec:S7}
\subsection{Other latitudinal bands}\label{sec:S7.1}
\begin{figure}
  \centering
  \subfloat{\includegraphics[scale=0.25]{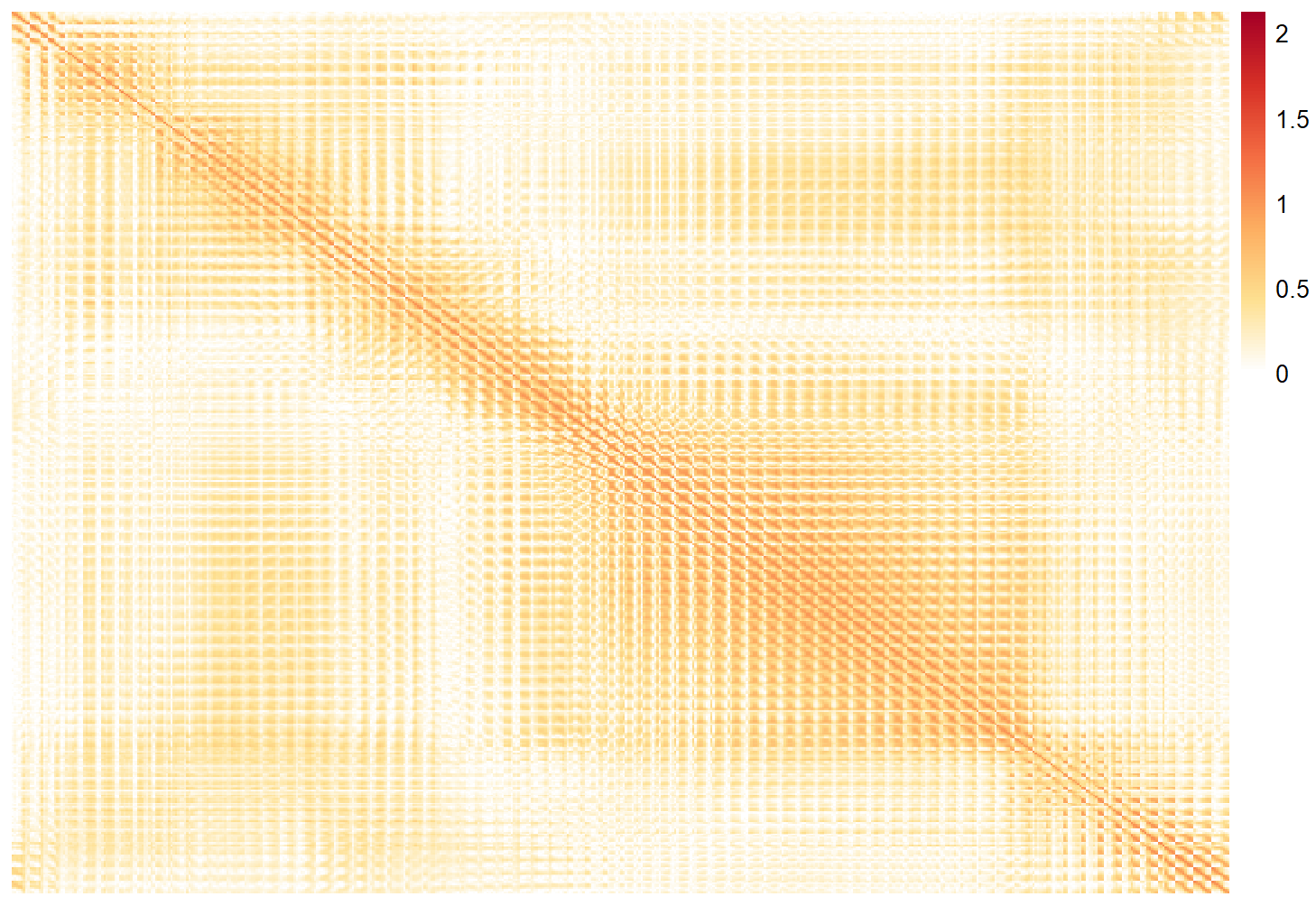}}
  \hspace{0.5cm}
  \subfloat{\includegraphics[scale=0.25]{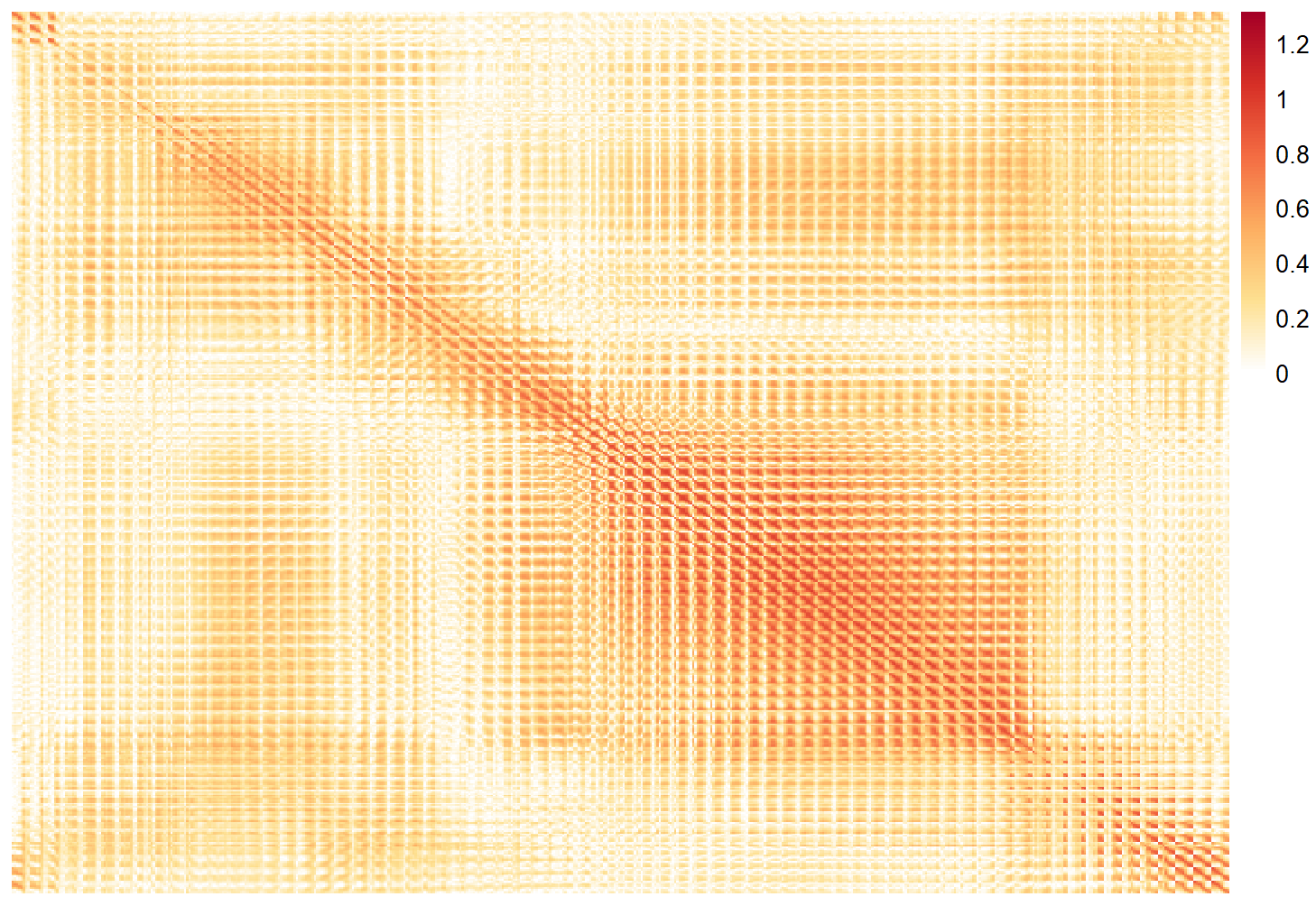}}\\
  \subfloat{\includegraphics[scale=0.25]{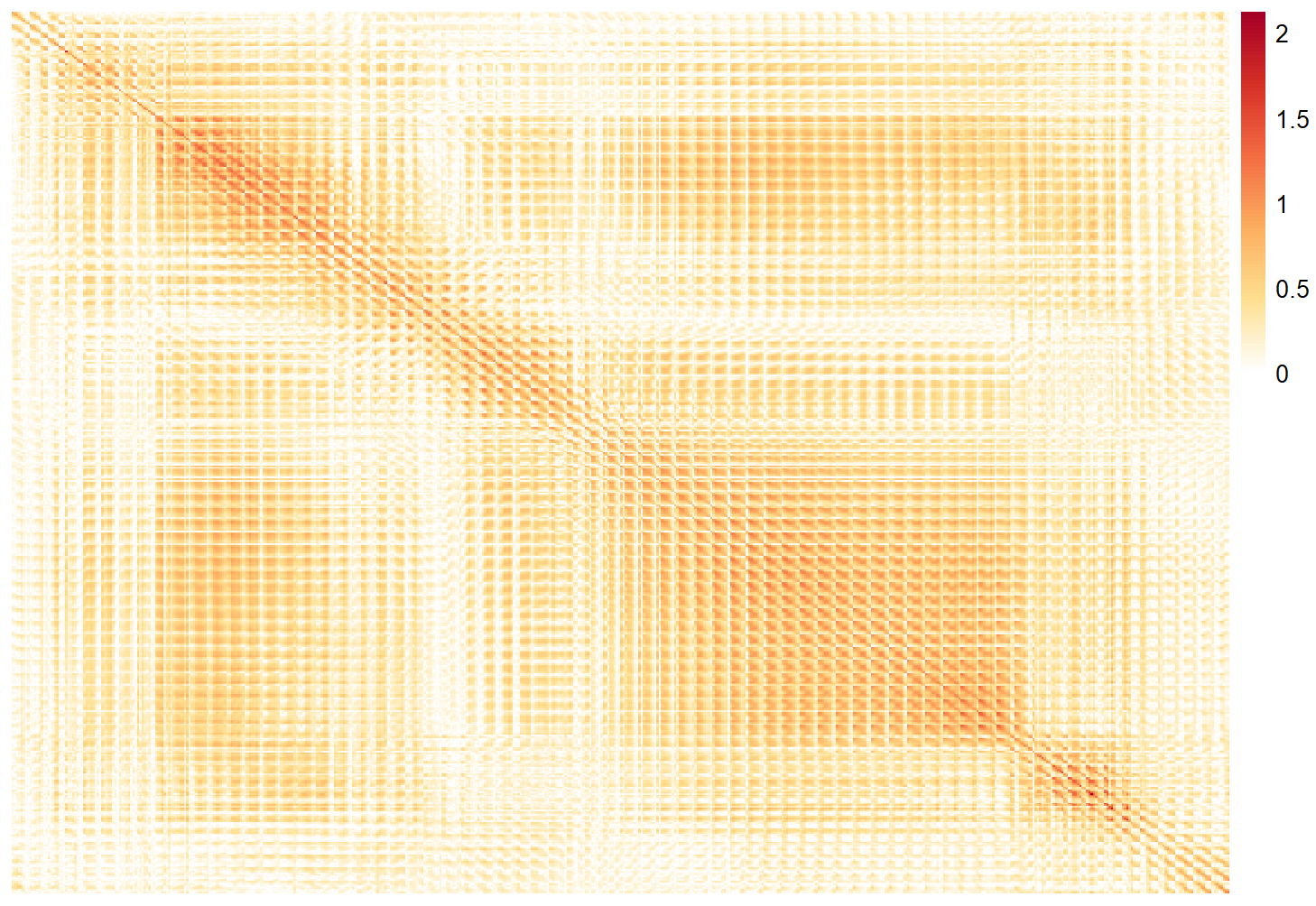}}
  \hspace{0.5cm}
  \subfloat{\includegraphics[scale=0.25]{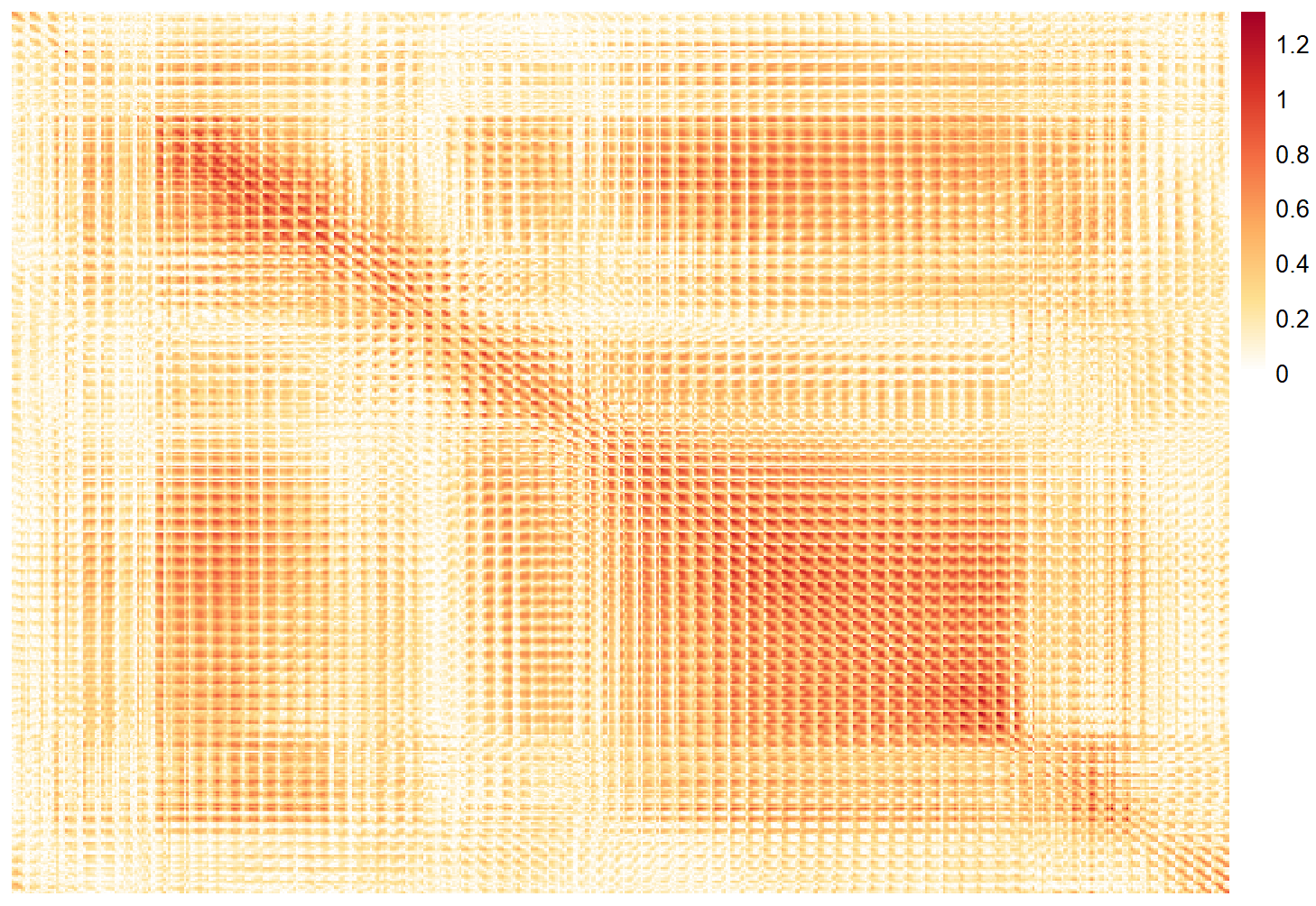}}
  \caption{Heat maps of absolute values of the sample covariance matrices (left) and the lag-1 sample autocovariance matrices 
   (right) for the $20^\circ$S--$20^\circ$N band; top and bottom rows represent the training and testing sets, respectively.\label{figS7.1.1}}
\end{figure}

\begin{figure}
  \centering
  \subfloat{\includegraphics[scale=0.25]{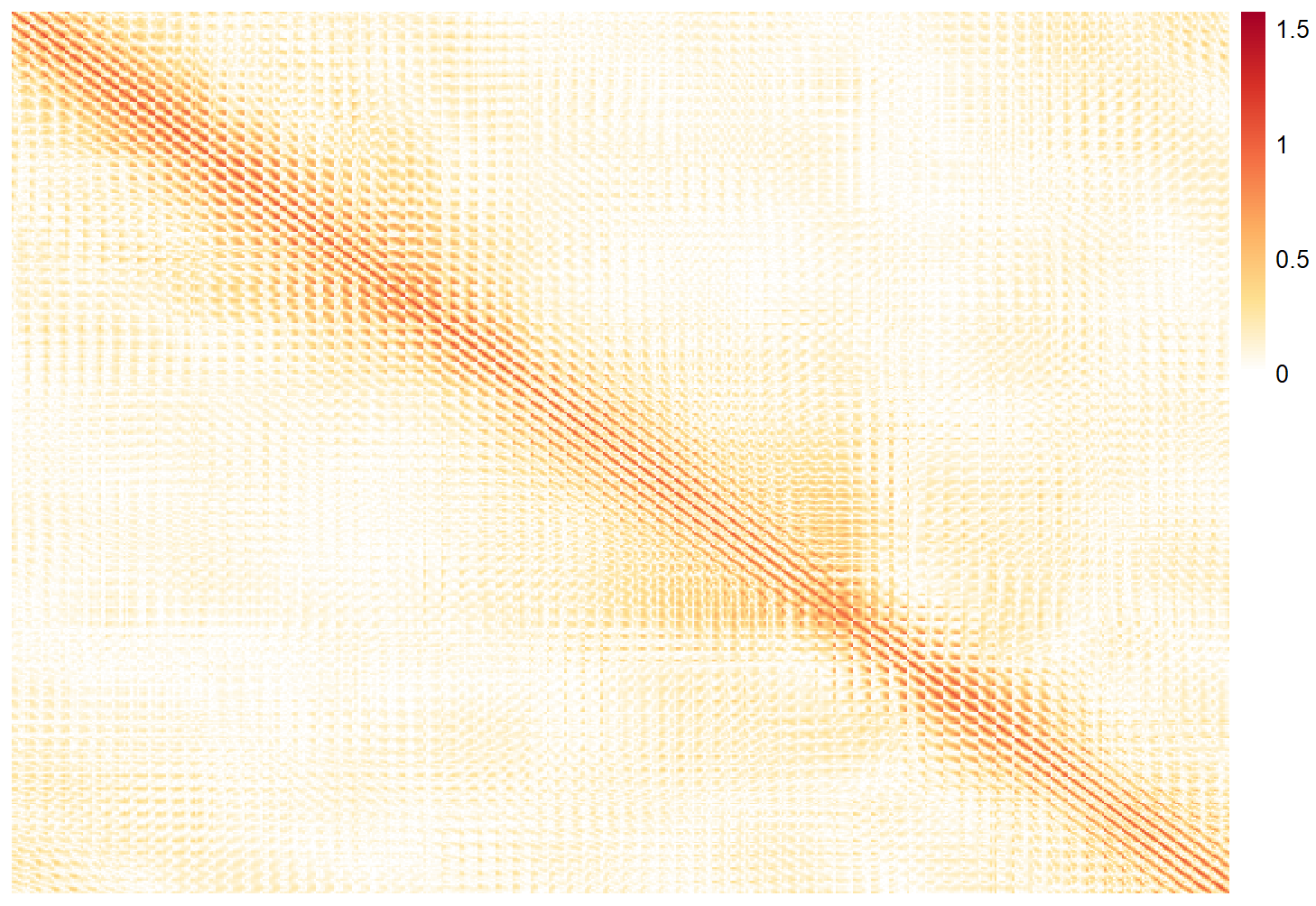}}
  \hspace{0.5cm}
  \subfloat{\includegraphics[scale=0.25]{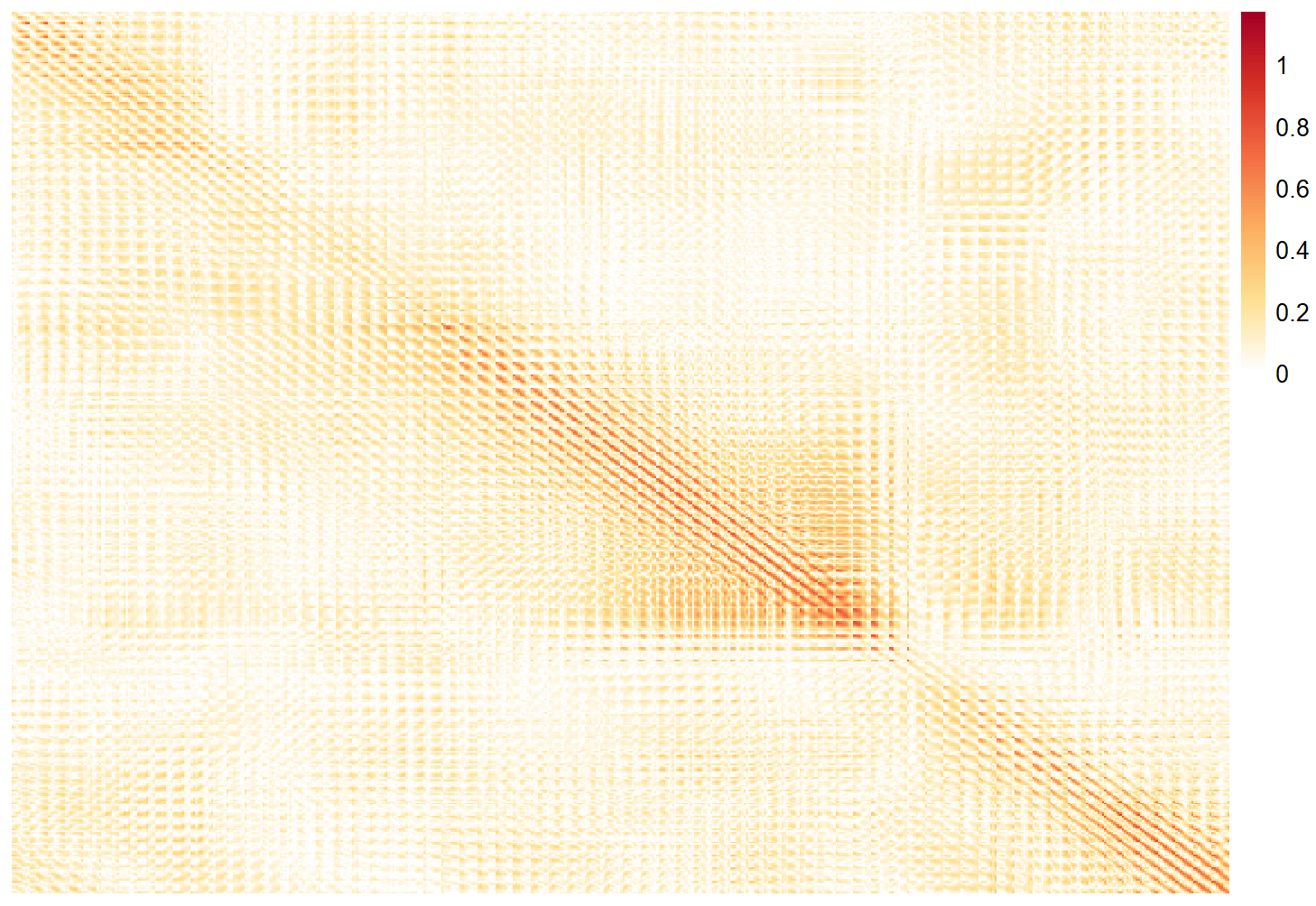}}\\
  \subfloat{\includegraphics[scale=0.25]{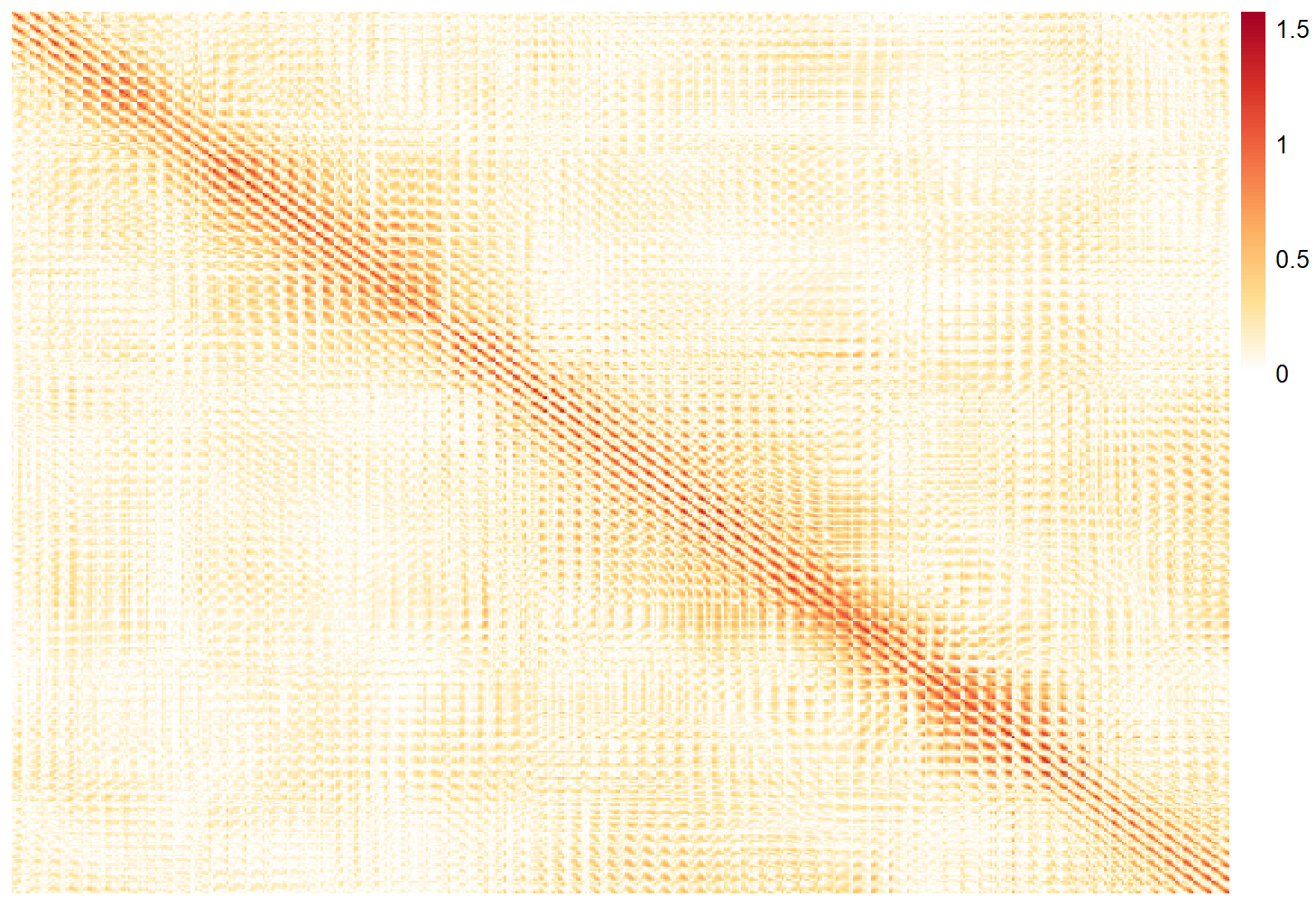}}
  \hspace{0.5cm}
  \subfloat{\includegraphics[scale=0.25]{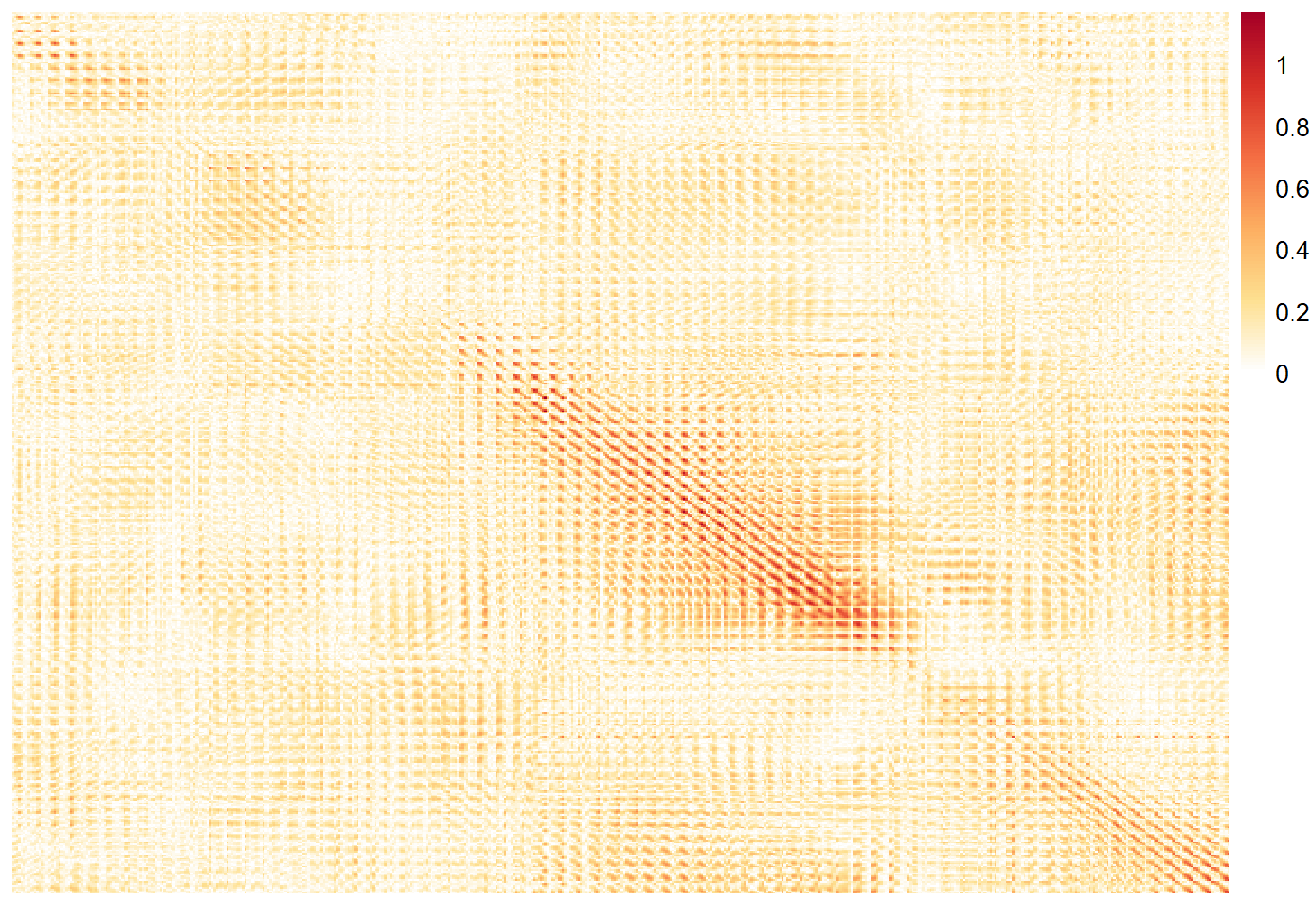}}
  \caption{Heat maps of absolute values of the sample covariance matrices (left) and the lag-1 sample autocovariance matrices 
   (right) for the $20^\circ$N--$60^\circ$N band; top and bottom rows represent the training and testing sets, respectively.\label{figS7.1.2}}
\end{figure}

In this section, we report the prediction results for the other two latitudinal bands, $20^\circ$S--$20^\circ$N and $20^\circ$N--$60^\circ$N, each spanning $0^\circ$--$340^\circ$E. The RMSPE values are given in Table~\ref{tab:S7.1.1}, and heat maps of the sample covariance and lag-1 sample autocovariance matrices for these two bands are shown in Figs.~\ref{figS7.1.1} and~\ref{figS7.1.2}.

According to Table \ref{tab:S7.1.1}, B$_{BL}$ and BiC attain the smallest RMSPE in the $20^\circ$S--$20^\circ$N band, whereas BT attains the smallest in the $20^\circ$N--$60^\circ$N band. Together with Figs.~\ref{figS7.1.1} and~\ref{figS7.1.2}, these results suggest that when the lag-1 sample autocovariance is irregular and less bandable, the best-performing method varies across regions, and some regularized methods may even perform worse than S.

\begin{table}
\tbl{RMSPE for temperature anomaly forecasts over the $20^\circ$S--$20^\circ$N and $20^\circ$N--$60^\circ$N bands}
{\small
\begin{tabular*}{\textwidth}{@{\extracolsep{\fill}} lccccc}
 \hline
  & S & B$_{BL}$ & BT & BiC & TiC \\ 
 \hline
 $20^\circ$S--$20^\circ$N       & {\color{blue}6.62} & {\color{red}1.86} & 6.96 & {\color{red}1.86} & 8.25  \\[2pt]
 $20^\circ$N--$60^\circ$N & 7.78 & 3.51 & {\color{red}0.94} & {\color{blue}3.20}  & 4.26  \\
 \hline
\end{tabular*}}
\begin{tabnote}
Each column gives the RMSPE of the predictor constructed from the corresponding estimator: S, sample covariance matrix; B$_{BL}$, banding estimator \citep{Bickel2008}; BT, block thresholding estimator \citep{TonyCai2012}; BiC and TiC, the proposed banding and tapering estimators. Smallest and second-smallest RMSPE values are highlighted in red and blue, respectively.
\end{tabnote}
\label{tab:S7.1.1}
\end{table}

\subsection{Alternative forecasting via direct precision matrix estimation}\label{sec:S alter precision}

In the VAR(1) framework described in $\S$\,\ref{sec:6.1}, the predictor $\hat{\mathbf{x}}_{t+1} = \hat{\bm{\Gamma}}_1\hat{\bm{\Sigma}}^{-1}\mathbf{x}_t$ requires the inversion of the covariance matrix. A natural alternative is to directly estimate the precision matrix $\bm{\Omega} = \bm{\Sigma}^{-1}$ to circumvent potential numerical instability associated with inverting a high-dimensional covariance estimator. To investigate this, we consider three precision matrix estimation methods: the banding Cholesky method \citep{Bickel2008}, the adaptive constrained $\ell_1$-minimization estimator \citep[ACLIME;][]{TonyACLIME2016}, and the local cropping estimator \citep{Liu2020}.

To ensure a consistent comparison, we retain the regularization procedure for the lag-1 autocovariance matrix $\hat{\bm{\Gamma}}_1$ as described for $\text{B}_{BL}$, $\text{BT}$, $\text{BiC}$, and $\text{TiC}$. Specifically, $\hat{\bm{\Gamma}}_1$ is regularized using the tuning parameters obtained from the respective covariance estimation procedures, while $\hat{\bm{\Sigma}}^{-1}$ is replaced by the precision estimators of \citet{Bickel2008}, \citet{TonyACLIME2016}, and \citet{Liu2020}.

Table~\ref{tab:S.4.1} compares the RMSPE obtained using the inverse of each covariance estimator with that obtained using the banding Cholesky precision estimator of \citet{Bickel2008}. 
The bandwidth $k$ of the banding Cholesky precision estimator is determined via the resampling scheme in (24) of \citet{Bickel2008}, with the cross-validation criterion therein modified to $\lVert \mathbf{I} - \hat{\bm{\Omega}}^{(\nu)}_{1,k} \hat{\bm{\Sigma}}_2^{(\nu)} \rVert_{1,1}$ to accommodate the precision matrix. Here, for the $\nu$th random split of the training data into two subsamples, $\hat{\bm{\Omega}}^{(\nu)}_{1,k}$ is the banding Cholesky precision estimator with bandwidth $k$ computed from the first subsample, $\hat{\bm{\Sigma}}_2^{(\nu)}$ is the sample covariance matrix of the second subsample, and $\lVert\cdot\rVert_{1,1} $ denotes the matrix $\ell_1$ norm. 
Table~\ref{tab:S.4.1} shows that direct precision matrix estimation generally does not improve predictive accuracy over the covariance-based approach, the only exception being BT in the $20^\circ$S--$20^\circ$N band. As the ACLIME and local cropping estimators do not outperform the banding Cholesky method, their results are omitted here.



This suggests that direct precision matrix estimation offers no clear advantage over inverting a regularized covariance estimator in this application.

\begin{table}
\tbl{RMSPE for temperature anomaly forecasts over the $20^\circ$S--$60^\circ$S, $20^\circ$S--$20^\circ$N and $20^\circ$N--$60^\circ$N bands: inverse of the covariance estimator versus the banding Cholesky precision estimator}
{\small
\begin{tabular*}{\textwidth}{@{\extracolsep{\fill}} llccccc}
 \hline
  & & S & B$_{BL}$ & BT & BiC & TiC \\
 \hline
 $20^\circ$S--$60^\circ$S & Inverse  & \textbf{2.49} & \textbf{2.34} & \textbf{1.38} & \textbf{0.85} & \textbf{1.26} \\
                          & Cholesky & 22.25 & 15.55 & 1.47 & 13.07 & 13.10 \\[2pt]
 $20^\circ$S--$20^\circ$N & Inverse  & \textbf{6.62} & \textbf{1.86} & 6.96 & \textbf{1.86} & \textbf{8.25} \\
                          & Cholesky & 26.93 & 15.94 & \textbf{2.34} & 15.94 & 13.01 \\[2pt]
 $20^\circ$N--$60^\circ$N & Inverse  & \textbf{7.78} & \textbf{3.51} & \textbf{0.94} & \textbf{3.20} & \textbf{4.26} \\
                          & Cholesky & 10.30 & 8.09 & 1.20 & 8.43 & 7.63 \\
 \hline
\end{tabular*}}
\begin{tabnote}
For each band, Inverse uses the inverse, or the Moore--Penrose inverse if singular, of the covariance estimator indicated in the column heading, as in Tables~\ref{tab:6.1.1} and~\ref{tab:S7.1.1}; Cholesky replaces it with the banding Cholesky precision matrix estimator of \citet{Bickel2008}. In both rows, $\hat{\bm{\Gamma}}_1$ is obtained by the method indicated in the column heading. S, sample matrices; B$_{BL}$, banding estimator \citep{Bickel2008}; BT, block thresholding estimator \citep{TonyCai2012}; BiC and TiC, the proposed banding and tapering estimators. For each band and method, the smaller of the two RMSPE values (Inverse versus Cholesky) is shown in bold.
\end{tabnote}
\label{tab:S.4.1}
\end{table}

\end{document}